\PassOptionsToPackage{pagebackref,breaklinks}{hyperref}
\documentclass[10pt,twocolumn,letterpaper]{article}

\usepackage[pagenumbers]{cvpr}

\usepackage{amsmath}
\usepackage{makecell}
\RequirePackage{iftex}
\ifPDFTeX\else
  \newcount\pdfcompresslevel
  \newcount\pdfoptionpdfminorversion
  \newcount\pdfgentounicode
  \providecommand{\pdfcatalog}[1]{}
  \providecommand{\pdfglyphtounicode}[2]{}
\fi

\usepackage{xcolor}
\definecolor{cmlabPrefix}{HTML}{0D207F}  
\definecolor{cmlabNumber}{HTML}{0D207F}  
\definecolor{cmlabCite}{HTML}{0D207F}    
\definecolor{cmlabURL}{HTML}{0D207F}     

\usepackage{hyperref}
\hypersetup{
  colorlinks=true,
  linkcolor=cmlabNumber,    
  citecolor=cmlabCite,      
  urlcolor=cmlabURL,        
  filecolor=cmlabURL,
  pdfborder={0 0 0},
}

\usepackage[capitalize,noabbrev]{cleveref}

\newcommand{\cmlabRef}[4]{%
  {\color{cmlabPrefix}#1}~#3{\color{cmlabNumber}#2}#4%
}
\newcommand{\cmlabRefParen}[4]{
  {\color{cmlabPrefix}#1}~#3{\color{cmlabNumber}(#2)}#4%
}

\crefformat{figure}     {\cmlabRef{Fig.}{#1}{#2}{#3}}
\Crefformat{figure}     {\cmlabRef{Figure}{#1}{#2}{#3}}
\crefrangeformat{figure}%
  {{\color{cmlabPrefix}Figs.}~#3{\color{cmlabNumber}#1}#4--#5{\color{cmlabNumber}#2}#6}
\crefmultiformat{figure}%
  {\cmlabRef{Figs.}{#1}{#2}{#3}}%
  {, #2{\color{cmlabNumber}#1}#3}%
  {, #2{\color{cmlabNumber}#1}#3}%
  {, and #2{\color{cmlabNumber}#1}#3}

\crefformat{table}      {\cmlabRef{Tab.}{#1}{#2}{#3}}
\Crefformat{table}      {\cmlabRef{Table}{#1}{#2}{#3}}
\crefrangeformat{table}%
  {{\color{cmlabPrefix}Tabs.}~#3{\color{cmlabNumber}#1}#4--#5{\color{cmlabNumber}#2}#6}
\crefmultiformat{table}%
  {\cmlabRef{Tabs.}{#1}{#2}{#3}}%
  {, #2{\color{cmlabNumber}#1}#3}%
  {, #2{\color{cmlabNumber}#1}#3}%
  {, and #2{\color{cmlabNumber}#1}#3}

\crefformat{section}    {\cmlabRef{Sec.}{#1}{#2}{#3}}
\Crefformat{section}    {\cmlabRef{Section}{#1}{#2}{#3}}
\crefformat{subsection} {\cmlabRef{Sec.}{#1}{#2}{#3}}
\Crefformat{subsection} {\cmlabRef{Section}{#1}{#2}{#3}}
\crefformat{subsubsection}{\cmlabRef{Sec.}{#1}{#2}{#3}}
\Crefformat{subsubsection}{\cmlabRef{Section}{#1}{#2}{#3}}
\crefrangeformat{section}%
  {{\color{cmlabPrefix}Secs.}~#3{\color{cmlabNumber}#1}#4--#5{\color{cmlabNumber}#2}#6}
\crefmultiformat{section}%
  {\cmlabRef{Secs.}{#1}{#2}{#3}}%
  {, #2{\color{cmlabNumber}#1}#3}%
  {, #2{\color{cmlabNumber}#1}#3}%
  {, and #2{\color{cmlabNumber}#1}#3}

\crefformat{equation}   {\cmlabRefParen{Eq.}{#1}{#2}{#3}}
\Crefformat{equation}   {\cmlabRefParen{Equation}{#1}{#2}{#3}}
\crefrangeformat{equation}%
  {{\color{cmlabPrefix}Eqs.}~#3{\color{cmlabNumber}(#1)}#4--#5{\color{cmlabNumber}(#2)}#6}
\crefmultiformat{equation}%
  {\cmlabRefParen{Eqs.}{#1}{#2}{#3}}%
  {, #2{\color{cmlabNumber}(#1)}#3}%
  {, #2{\color{cmlabNumber}(#1)}#3}%
  {, and #2{\color{cmlabNumber}(#1)}#3}

\crefname{algorithm}{Algo.}{Algos.}
\Crefname{algorithm}{Algorithm}{Algorithms}
\crefformat{algorithm}  {\cmlabRef{Algo.}{#1}{#2}{#3}}
\Crefformat{algorithm}  {\cmlabRef{Algorithm}{#1}{#2}{#3}}
\crefrangeformat{algorithm}%
  {{\color{cmlabPrefix}Algos.}~#3{\color{cmlabNumber}#1}#4--#5{\color{cmlabNumber}#2}#6}
\crefmultiformat{algorithm}%
  {\cmlabRef{Algos.}{#1}{#2}{#3}}%
  {, #2{\color{cmlabNumber}#1}#3}%
  {, #2{\color{cmlabNumber}#1}#3}%
  {, and #2{\color{cmlabNumber}#1}#3}

\usepackage[
  enable,
  labname={CMLab},
  leftlogo={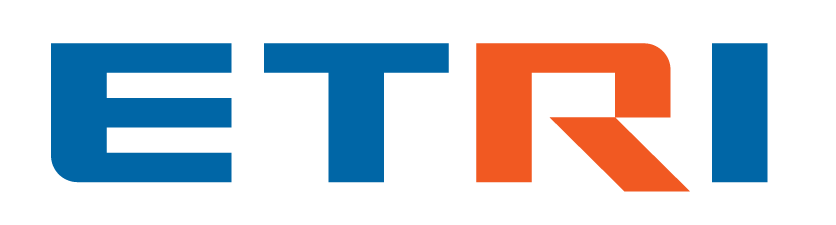},
  logo={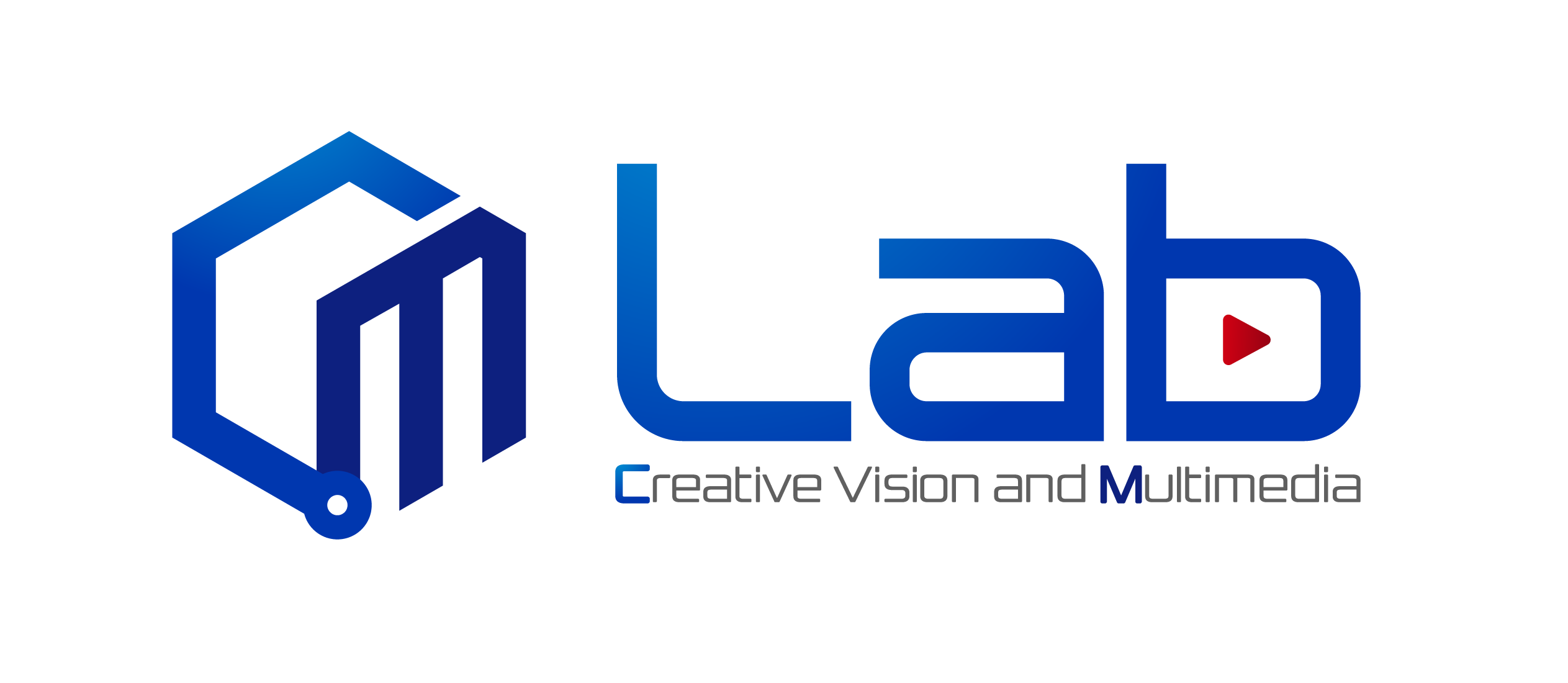},
  titleicon={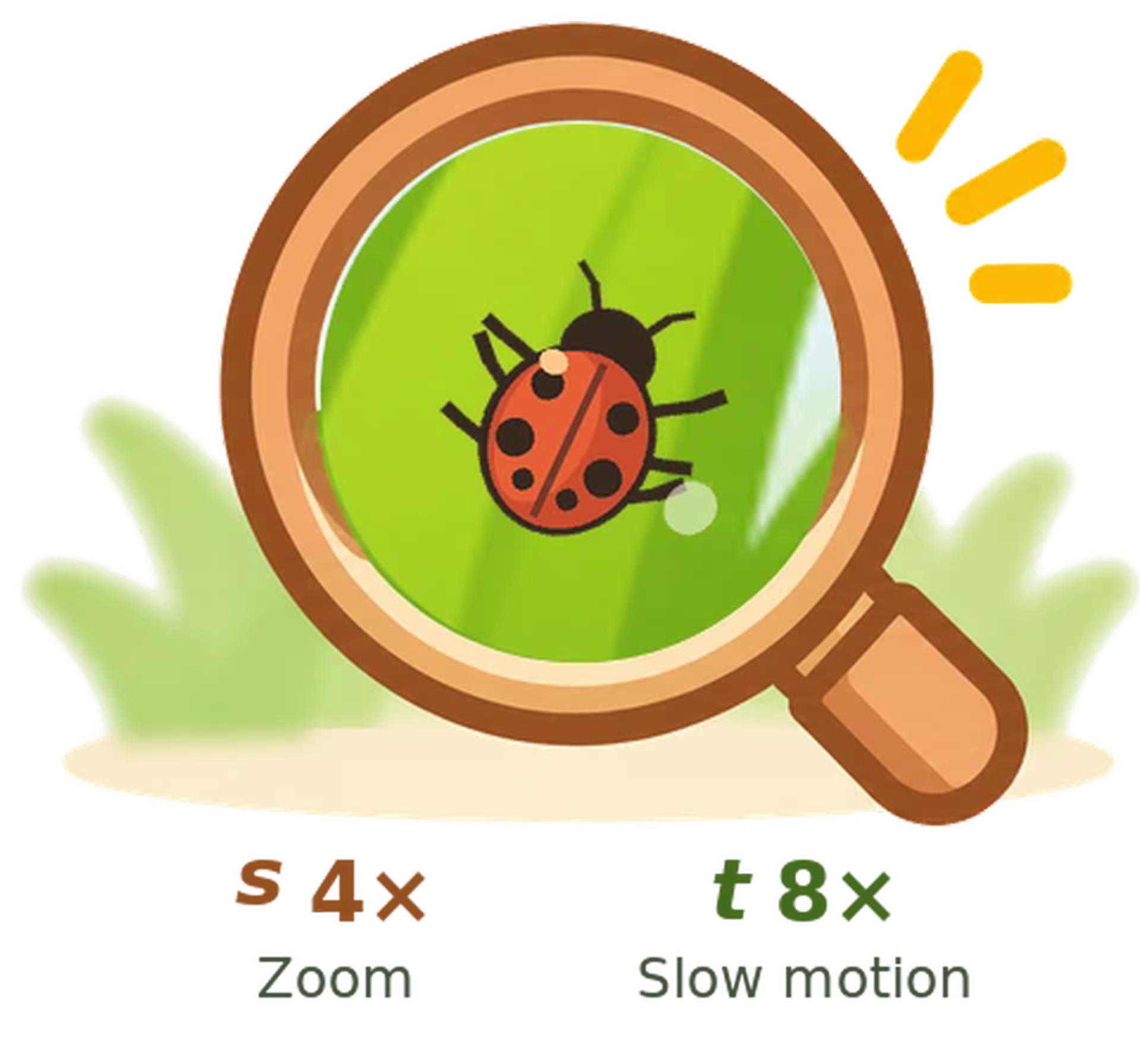},
  logowidth={22mm},
  projectpage={https://cmlab-korea.github.io/STLoD-GS/}
]{cmlab_1}

\usepackage{graphicx}
\usepackage{amssymb}
\usepackage{amsfonts}
\usepackage{bm}
\usepackage{multirow}
\usepackage{booktabs}
\usepackage{cuted}
\usepackage{capt-of}
\usepackage{pifont}
\usepackage{colortbl}

\definecolor{darkgreen}{rgb}{0,0.5,0.7}
\definecolor{lightgreen}{rgb}{0.4,0.8,0.4}
\definecolor{lightorange}{rgb}{0.9,0.6,0.1}

\newcommand{\draft}[2]{\textcolor{#1}{#2}}

\definecolor{skwakpink}{RGB}{232,84,140}
\definecolor{johteal}{RGB}{0,150,150}
\definecolor{wkownnavy}{RGB}{20,40,120}

\newcommand{\best}[1]{\textbf{\draft{red}{#1}}}
\newcommand{\second}[1]{\underline{\draft{blue}{#1}}}

\usepackage{xspace}
\newcommand{\ours}{STLoD-GS\xspace}

\newcommand{\venue}[1]{{\tiny[#1]}}

\usepackage{tikz}
\usepackage{etoolbox}
\newcommand{\scenfrac}[1]{\ifstrequal{#1}{1}{1}{\tfrac{1}{#1}}}
\NewDocumentCommand{\scen}{O{1} O{1} m m}{\tikz[baseline=(c.base)]\node[rounded corners=2pt,draw,line width=0.4pt,inner sep=1pt,font=\footnotesize](c){$s{:}\scenfrac{#3}{\to}#1,\,t{:}\scenfrac{#4}{\to}#2$};}

\usepackage{algorithm}
\usepackage{algpseudocode}

\def\confName{CVPR}
\def\confYear{2027}

\makeatletter
\newcommand{\STLoDTitleBox}{\cmlab@renderbox}
\makeatother

\title{STLoD-GS: Spatio-Temporal Level-of-Detail 4D Gaussian Splatting\\
via On-Demand Test-Time Densification}

\author{%
  Sangwoon Kwak$^{*,1}$ \quad
  Weeyoung Kwon$^{*,2}$ \quad
  Jun Young Jeong$^{1}$\\
  Won-Sik Cheong$^{1}$ \quad
  Hyon-Gon Choo$^{1}$ \quad
  Jihyong Oh$^{\dagger,2}$\\[0.4em]
  $^{1}$Electronics and Telecommunications Research Institute\\
  $^{2}$CMLab, Chung-Ang University%
}

\cmlabAuthors{%
  Sangwoon Kwak$^{*,1}$ \qquad
  Weeyoung Kwon$^{*,2}$ \qquad
  Jun Young Jeong$^{1}$\\
  Won-Sik Cheong$^{1}$ \qquad
  Hyon-Gon Choo$^{1}$ \qquad
  Jihyong Oh$^{\dagger,2}$%
}

\cmlabAffiliations{%
  $^{1}$Electronics and Telecommunications Research Institute \qquad
  $^{2}$CMLab, Chung-Ang University%
}

\cmlabAuthorEmail{$\{$s.kwak, jyj0120, wscheong, hyongonchoo$\}$@etri.re.kr, $\{$weeyoungkwon, jihyongoh$\}$@cau.ac.kr}
\cmlabProjectPage{}  

\begin{document}

\twocolumn[{%
  \STLoDTitleBox

  \begin{center}
    \vspace{-6mm}
    \includegraphics[width=\textwidth]{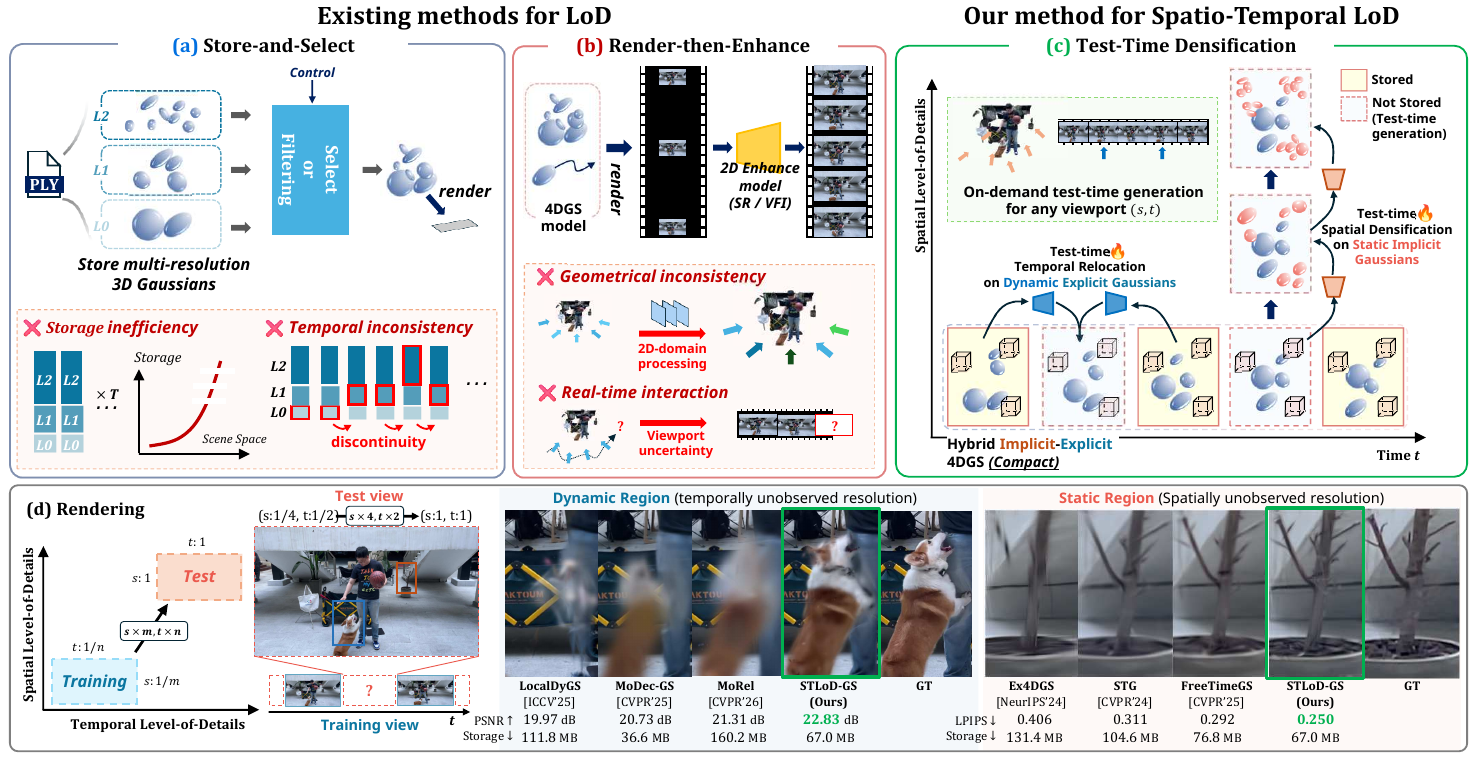}
    \vspace{-5mm}

    \captionof{figure}{%
      \textbf{Spatio-temporal Level-of-Detail without storing the details.}
      (a) \emph{Store-and-Select} methods pre-store Gaussians of different
      resolutions and select one level at render time, so storage grows with
      levels and switching can cause temporal inconsistency.
      (b) \emph{Render-then-Enhance} methods enhance rendered 4DGS frames
      with 2D super-resolution or frame interpolation, which lacks geometric
      consistency and requires future frames along an unpredictable viewpoint,
      preventing real-time interaction.
      (c) \ours{} stores only a compact hybrid implicit-explicit 4DGS and
      densifies it at test time only when a view is magnified in space or
      time. Lightweight networks split static implicit Gaussians into finer
      children and relocate dynamic explicit Gaussians to unobserved times,
      \textbf{rather than storing them in advance}.
      (d) Under \scen{4}{2}, \ours{} faithfully reconstructs the unobserved
      novel view with TTD in dynamic (blue) and static (orange) regions.
      Additional results for continuous zoom and slow motion are available on our
      \href{https://cmlab-korea.github.io/STLoD-GS/\#demos}{project page}.%
    }
    \label{fig:teaser}
  \end{center}
}]

{%
  \renewcommand{\thefootnote}{}%
  \footnotetext{$^{*}$Equal contribution.}%
  \footnotetext{$^{\dagger}$Corresponding author.}%
}

\begin{abstract}
4D Gaussian Splatting (4DGS) synthesizes novel views of dynamic scenes in real time, but the Level-of-Detail (LoD) of its renderings is fixed to the spatio-temporal resolution of the training videos. In practice, however, users demand more than novel view synthesis, such as zooming into regions of interest or slowing playback down, which requires rendering views at spatio-temporal resolutions beyond those observed in training, without compromising the compact storage and real-time interactivity of 4DGS.
Existing LoD-controllable GS methods address only the spatial axis of static scenes. They either filter detail away for distant views or store several pre-built levels, which increases storage and causes visible discontinuities between levels.
To overcome these limitations, we propose \ours{}, a spatio-temporal LoD framework for 4DGS based on Test-Time Densification (TTD), which generates finer detail at test time instead of storing it.
\ours{} builds on a hybrid 4DGS of implicit anchors and explicit Gaussians, which serve as its spatially and temporally extensible parts, respectively.
Whenever a view is spatio-temporally magnified, a compact generator splits implicit Gaussians into finer children for spatial LoD, and a lightweight network predicts the position and velocity of each explicit Gaussian at unobserved times for temporal LoD.
This Gaussian-wise TTD enables continuous spatio-temporal resolution control without heavy pre-cached detail or separately stored levels, and it also extrapolates robustly beyond the observed resolution.
Experiments on five dynamic scene datasets show that \ours{} not only outperforms SOTA 4DGS methods but also provides spatio-temporal LoD when zooming in space and time with almost no extra storage. 
The code and project page: \url{https://cmlab-korea.github.io/STLoD-GS/}.
\end{abstract}
\vspace{-4mm}

\section{Introduction}
\label{sec:Introduction}


3D Gaussian Splatting (3DGS)~\cite{kerbl20233d} is a standard approach to novel view synthesis that enables real-time photorealistic rendering through explicit Gaussian primitives and GPU-parallel splatting.
4D Gaussian Splatting (4DGS)~\cite{wu20244d, yang2023gs4d, wang2025freetimegs, kwak2026morel} extends real-time rendering to dynamic scenes and supports free-viewpoint volumetric video for streaming, telepresence, and XR.
In these applications, viewers can change their viewpoint, zoom in to inspect fine structures, or slow down playback to follow an object's motion.
Spatial magnification calls for a finer spatial level-of-detail (LoD)~\cite{takikawa2021nglod} to resolve small structures in the magnified region.
Slow-motion or high-frame-rate playback requires denser sampling between captured frames. We call this increase in sampling density temporal magnification, which calls for finer temporal LoD to resolve motion.
Intuitively, spatial and temporal magnification can be understood as the 4D counterparts of super-resolution (SR)~\cite{wang2021srsurvey, liu2022vsrsurvey} and video frame interpolation (VFI)~\cite{dong2023vfisurvey, kye2026acevfi}, respectively, posed on a dynamic 3D scene rather than on 2D frames~\cite{kwon2025r3evision}.

A 4DGS model learns scene geometry and motion from images captured at a fixed spatio-temporal resolution.
Zooming in or rendering above the training resolution enlarges the projected footprints of individual Gaussians, blurring edges and obscuring fine structures~\cite{asthana2026splatsure}.
Temporal magnification exposes a corresponding limitation in motion accuracy. A motion model can match an object's position in two observed frames yet place it incorrectly at intermediate times~\cite{wang2026retimegs}. These limitations motivate a \emph{spatio-temporal LoD} that refines spatial detail under spatial magnification and motion trajectories under temporal magnification.

\emph{Store-and-Select} methods (Fig.~\ref{fig:teaser}(a)) store multiple Gaussian levels for a static scene and select a level per region at render time~\cite{kerbl2024hierarchical, ren2024octree, seo2024flod, kulhanek2025lodge, liu2024citygaussian}. Storing fine levels even when unused introduces \emph{storage inefficiency}, while the finest stored level limits detail under spatial magnification~\cite{cheng2026clodgs}. Switching levels can introduce visible discontinuities~\cite{kulhanek2025lodge}, and extending this design to dynamic scenes also risks \emph{temporal inconsistency}, since different Gaussian sets must reproduce the same object's motion across levels. \emph{Render-then-Enhance} methods (Fig.~\ref{fig:teaser}(b)) enhance rendered frames with 2D SR or synthesize intermediate frames with VFI. Independent processing can cause geometric inconsistencies across views~\cite{kwon2025r3evision}. More fundamentally, they conflict with the primary goal of 4DGS, real-time novel view synthesis. Under free viewpoint motion, video SR and VFI lack the future frames they rely on, and each view needs a heavy 2D network, breaking real-time interaction.

3DGS-based SR mitigates this inconsistency by encoding fine detail in a shared 3D representation~\cite{feng2024srgs, yu2024gaussiansr, asthana2026splatsure}, but a framewise extension to dynamic scenes requires optimizing a separate representation for each video frame. Existing 4DGS methods learn continuous motion and support rendering at intermediate times~\cite{wu20244d, li2024spacetime, wang2025freetimegs, kwak2025modec}, but sampling a learned trajectory more densely does not refine the trajectory itself, leaving intermediate motion errors unresolved.

\textit{``Can a single 4DGS model render the full sequence at its base level and generate finer spatial or temporal detail only when the viewing conditions require it?''}. To answer this challenging and practically important question, we \textit{first} propose \ours{}, a novel \emph{Spatio-Temporal LoD} framework that uses \emph{Test-Time Densification} (TTD) for on-demand generation of finer detail (Fig.~\ref{fig:teaser}(c)). Since the base level can render the full sequence on its own, \ours{} applies refinement selectively. Under spatial magnification, \ours{} adds finer Gaussians to magnified regions through \emph{spatial densification}, while under temporal magnification, it applies \emph{temporal relocation} to selected dynamic Gaussians at unobserved times between frames.

To support these refinements within the storage budget of a single explicit 4DGS model, \ours{} uses a compact hybrid representation. Implicit anchors~\cite{lu2024scaffold} encode static geometry and appearance, while explicit 4D Gaussians~\cite{wang2025freetimegs} represent moving content, reserving motion parameters for dynamic regions. Static-anchor Gaussians and dynamic Gaussians provide the parents for spatial and temporal refinement, respectively. For each requested viewpoint and time, the renderer combines the base Gaussians and active refinements in a single rendering pass (Fig.~\ref{fig:teaser}(d)). Our contributions are as follows:
\begin{itemize}
\item We propose \ours{}, the \textit{first} spatio-temporal LoD framework for 4DGS, which generates finer spatial and temporal detail at test time with almost no extra storage.
\item For spatial magnification, a lightweight child generator splits static Gaussians in magnified regions into finer children on demand and blends them across levels.
\item For temporal magnification, a temporal relocator moves dynamic Gaussians bidirectionally to unobserved times, reducing ghosting between training frames.
\item On five multi-view video datasets, \ours{} outperforms recent 4DGS methods in spatial quality and temporal consistency at spatio-temporally unobserved views, and remains robust beyond the observed resolution.
\end{itemize}
\vspace{-2mm}
\section{Related Works}
\label{sec:RelatedWorks}

\subsection{4D Gaussian Splatting}

Dynamic Gaussian representations broadly follow two approaches. The first deforms canonical Gaussians over time~\cite{wu20244d, yang2024deformable, huang2023sc, kwak2026morel}. Sharing scene content across frames~\cite{wu2025swift4d, li2025gifstream} or transformations among Gaussians with similar motion~\cite{tu2026speede3dgs} reduces the cost of representing deformation. To capture complex motion, decomposition methods combine deformations at different scales~\cite{kwak2025modec, chen2026haif} or allocate them to motion-dependent time intervals~\cite{kwak2025modec, jiao2026mapo}. These methods cannot selectively activate finer deformation when playback requires denser temporal sampling. Progressive representations support bandwidth-dependent quality~\cite{zheng20264dgcpro, li2026pd4dgs}. PD-4DGS~\cite{li2026pd4dgs}, in particular, renders with global deformation alone and adds local refinement as bandwidth permits, but its transmission layers do not refine trajectories over shorter intervals for slower playback.

The second approach models Gaussian position and visibility directly as functions of time~\cite{li2024spacetime, yang2023gs4d, duan20244d, wang2025freetimegs}. Grouping Gaussians by temporal support allows primitives to be reused across intervals~\cite{xu2024longvolcap}. FreeTimeGS~\cite{wang2025freetimegs} learns a motion function and lifespan for each Gaussian, but overlapping lifespans of different Gaussians representing the same object in successive frames can make it visible at two positions at an intermediate time~\cite{wang2026retimegs}. To reduce these intermediate-time artifacts, as temporal magnification increases, \ours{} relocates vanishing dynamic Gaussians forward from the earlier frame and appearing dynamic Gaussians backward from the later frame, gradually adjusting the opacities of the two sets for a smooth transition.


\subsection{Level-of-Detail for Gaussian Splatting}
Level-of-Detail (LoD) adjusts the detail of a scene representation to the current viewing conditions. One approach controls the contribution of trained Gaussians to rendering based on viewing conditions~\cite{cheng2026clodgs, jeong2026arca} or the available rendering budget~\cite{milef2025clod, guo2026matryoshka}. This reduces rendering cost, but the trained representation limits the detail available under spatial magnification. A second approach organizes Gaussians or anchors into multiple levels of detail and selects an appropriate level for each region at render time~\cite{kerbl2024hierarchical, ren2024octree, seo2024flod, pan2026diffhier}. Such hierarchies support large-scale rendering~\cite{kulhanek2025lodge, liu2024citygaussian} and progressive streaming~\cite{shi2025lapisgs, liu2026lodstream, li2026pd4dgs}, but finer levels occupy storage even when unused. Switching between discrete levels can also introduce visible discontinuities~\cite{kulhanek2025lodge}. GaussianZoom~\cite{shi2026gaussianzoom} smooths these transitions under spatial magnification by continuously blending finer Gaussian levels, but it still constructs these levels in advance through multi-view SR and stores them for rendering. Our \ours{} learns scale relationships from captured images and generates child Gaussians at test time as spatial magnification increases. It continuously blends parents and children without storing additional Gaussians for finer levels.

\section{Preliminary}
\label{sec:Preliminary}

\noindent\textbf{Explicit 4D Gaussians.}
Let $\mathcal{G}_i$ denote the $i$th Gaussian primitive, with subscripts $x$ and $t$ denoting 3D space and time, respectively.
FreeTimeGS~\cite{wang2025freetimegs} represents $\mathcal{G}_i$ with a reference time $\mu_{t,i}\in\mathbb{R}$, a spatial center $\bm{\mu}_{x,i}\in\mathbb{R}^3$ at that time, a velocity $\mathbf{v}_i\in\mathbb{R}^3$, and a temporal standard deviation $\sigma_i>0$.
At rendering time $t$, let $\Delta t_i=t-\mu_{t,i}$ denote the time offset from the Gaussian's reference time.
Its spatial center $\bm{\mu}_{x,i}(t)$ and temporal opacity weight $\omega_i(t)$ are
\begin{equation}
\bm{\mu}_{x,i}(t) = \bm{\mu}_{x,i}+\mathbf{v}_i\Delta t_i,\;\;
\omega_i(t) = \exp\bigl(-\tfrac{\Delta t_i^2}{2\sigma_i^2}\bigr).
\label{eq:ftgs}
\end{equation}
The opacity at time $t$ is $\alpha_i(t)=\alpha_i\omega_i(t)$, where $\alpha_i$ is the base opacity.
Each primitive stores spatial scale, rotation, and spherical harmonics coefficients for view-dependent color. 
It represents dynamic regions effectively and expressively, even under fast and complex motion~\cite{wang2025freetimegs}.

\noindent\textbf{Implicit anchor-based 3D Gaussians.}
Scaffold-GS~\cite{lu2024scaffold} stores a sparse set of anchors indexed by $a$, each with a position $\mathbf{x}_a$, a feature $\mathbf{f}_a$, and $N_g$ learned offsets that determine the centers of its $N_g$ neural Gaussians.
For each visible anchor, shared MLPs decode the Gaussian attributes as
\vspace{-1mm}
\begin{equation}
    \bigl(\mathrm{attr}_{a,n_g}\bigr)_{n_g=0}^{N_g-1}
    = F_{\mathrm{attr}}\bigl(\hat{\mathbf{f}}_a,
      \delta_{a,\mathrm{cam}}, \mathbf{d}_{a,\mathrm{cam}}\bigr),
    \label{eq:anchor}
\end{equation}
where \(\mathrm{attr}_{a,n_g}\) contains the opacity, color, rotation, and scale of Gaussian \(n_g\) at anchor \(a\).
Here, $\hat{\mathbf{f}}_a$ is the view-adaptive feature derived from $\mathbf{f}_a$, and $\delta_{a,\mathrm{cam}}$ and $\mathbf{d}_{a,\mathrm{cam}}$ denote the camera-to-anchor distance and direction.
This per-view decoding yields a compact representation with rendering quality comparable to 3DGS~\cite{lu2024scaffold}.

\begin{figure*}[!t]
\centering
\includegraphics[width=\textwidth]{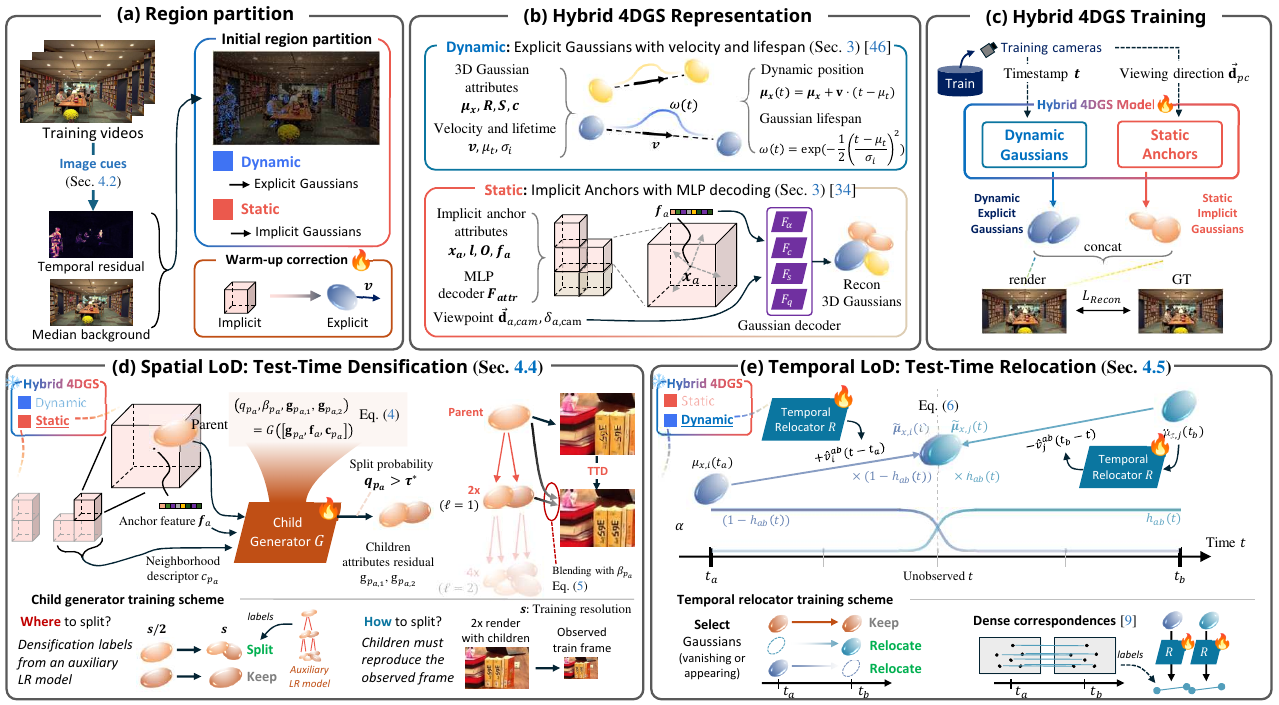} 
\vspace{-5mm}
\caption{\textbf{Overview of \ours{}.} (a) Initial points are labeled dynamic or static from image cues, and slowly moving static points are corrected to dynamic in warm-up. (b) Dynamic regions are explicit Gaussians with velocity and lifespan~\cite{wang2025freetimegs}, and static regions are implicit anchors decoded per view~\cite{lu2024scaffold}. (c) Both are rendered and trained jointly. (d) On the frozen model, a child generator $G$, one MLP shared by all parents, splits static parents into finer children only in magnified views. It learns where to split from a lower-resolution auxiliary model and how to split by reproducing the training frames. (e) A temporal relocator $R$, likewise shared and trained on displacements from dense correspondences~\cite{edstedt2024roma}, moves dynamic Gaussians to unobserved times and hands them over between consecutive observations. Children and relocated Gaussians are computed at test time and never stored, so storage holds only the base model and the two shared MLPs.}
\label{fig:main_figure}
\vspace{-3mm}
\end{figure*}

\section{Proposed Method}
\label{sec:Method}

\subsection{Overview of \ours{}}
\label{sec:overview}
Given training videos, the goal of \ours{} is to reconstruct a dynamic scene and render an image $\hat{I}(v,t)$ at an arbitrary view $v$ and time $t$ with spatio-temporal LoD. \ours{} first separates dynamic and static regions using cues from the training videos (Fig.~\ref{fig:main_figure}(a)) and builds an implicit-explicit hybrid 4DGS on this partition (Fig.~\ref{fig:main_figure}(b), Sec.~\ref{sec:hybrid}). The hybrid model is trained with a reconstruction loss and then frozen (Fig.~\ref{fig:main_figure}(c)). On top of the model, we then train modules for spatial LoD (Sec.~\ref{sec:spatial_lod}) and temporal LoD (Sec.~\ref{sec:temporal_lod}).
Spatial LoD applies only to the static implicit Gaussians. According to the spatial magnification defined in Eq.~\eqref{eq:magnification}, it splits the static Gaussians that are magnified in the target view to recover finer structures (Fig.~\ref{fig:main_figure}(d)). This is achieved by a child generator $G$. Temporal LoD applies only to the dynamic explicit Gaussians. To reach a higher temporal resolution, it predicts the positions and motion of Gaussians at unobserved times and thereby refines the motion (Fig.~\ref{fig:main_figure}(e)). This is obtained by a temporal relocator $R$ trained on dense correspondences~\cite{edstedt2024roma}. Both modules run on demand at test time (Sec.~\ref{sec:Spatio-Temporal LoD Control}).

\subsection{Hybrid 4DGS Representation}
\label{sec:hybrid}

\ours{} is built on an implicit-explicit hybrid 4DGS model. It represents dynamic regions with explicit 4D Gaussians~\cite{wang2025freetimegs} and static regions with implicit anchor-based 3D Gaussians~\cite{lu2024scaffold}. This design not only combines the expressive motion modeling of explicit Gaussians with the compactness of anchors (Sec.~\ref{sec:Preliminary}), but also assigns spatial and temporal magnification to separate parts of the model. Spatial LoD acts only on the static anchors and temporal LoD only on the dynamic Gaussians, so that each axis can be controlled \textit{independently} of the other.

\noindent\textbf{Region partition.}
We partition the initial points~\cite{edstedt2024roma} of the training views into dynamic and static sets (Fig.~\ref{fig:main_figure}(a)). For each training camera, we estimate a temporal-median background~\cite{laugraud2015simple} and compute the color residual at each point's projection~\cite{cucchiara2003detecting}. Points with high residuals aggregated across visible views are labeled dynamic, and the rest form the static branch. Since slowly moving points leave small residuals, we re-examine the static points after a short warm-up using the Gaussian lifetimes and opacity of the current model, and move those that still behave as moving content to the dynamic branch. Details are in \textit{Suppl.}~\ref{sec:supp_hybrid representation}.

\noindent\textbf{Hybrid representation.}
Each dynamic point initializes an explicit 4D Gaussian whose center and opacity follow the linear motion and the temporal opacity in Eq.~\eqref{eq:ftgs} (Fig.~\ref{fig:main_figure}(b)). For the static branch, we voxelize the static points to initialize anchors, from which implicit Gaussian attributes are decoded per view as in Eq.~\eqref{eq:anchor}.
We render both branches in a single rasterization pass and train them jointly with a reconstruction loss~\cite{kerbl20233d} (Fig.~\ref{fig:main_figure}(c)).

\begin{figure*}[!t]
\centering
\includegraphics[width=\textwidth]{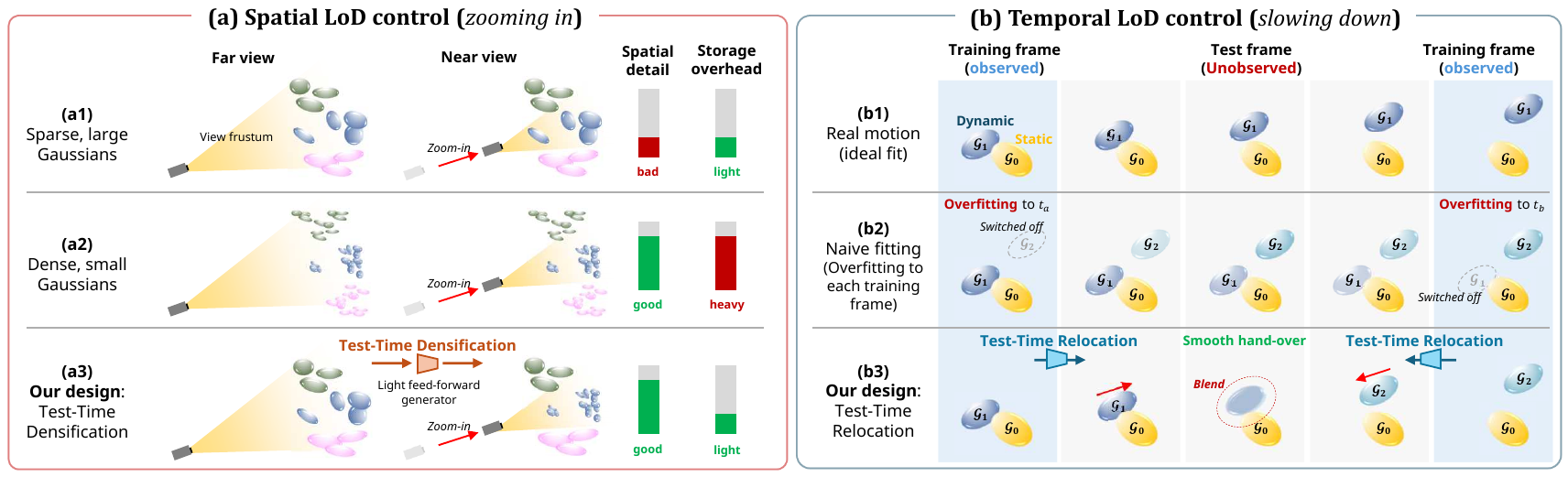} 
\vspace{-5mm}
\caption{\textbf{Design considerations.} \textbf{(a) Spatial LoD control}. (a1) Large, sparse Gaussians keep the storage light but lose detail at close range. (a2) Small, dense Gaussians keep detail but make storage heavy. (a3) Our proposed test-time densification adds finer Gaussians only when the camera zooms in, giving good detail with light storage.
\textbf{(b) Temporal LoD control} for $\mathcal{G}_1$ observed at $t_a$ and $t_b$. (b1) Ideal fit: $\mathcal{G}_1$ alone moves between observations. (b2) Overfitting: $\mathcal{G}_1$ is switched off and another Gaussian $\mathcal{G}_2$ on, leaving ghosting artifacts at unobserved times. (b3) Our proposed test-time relocation moves $\mathcal{G}_1$ forward and $\mathcal{G}_2$ backward and hands them over smoothly.}
\label{fig:design}
\vspace{-3mm}
\end{figure*}
\subsection{Design Considerations: Spatio-Temporal LoD}
\label{sec:design considerations}
Based on this hybrid representation, we aim at a 4DGS framework that freely controls LoD in both space and time. As shown in \cref{fig:teaser}, our goal is not merely to offer control over multiple spatio-temporal resolutions stored in the model. We address the more challenging problem of synthesizing novel views at spatio-temporal resolutions never observed during training while keeping the storage overhead of the model minimal.
\cref{fig:design} shows the two observations behind our TTD-based design.

\noindent\textbf{Spatial LoD.}
Consider a model whose Gaussians are large and sparse enough for a far view (\cref{fig:design}(a1)).
As the camera zooms in, only a few of them stay inside the view frustum and each spans a larger part of the image, so fine structures disappear although the storage stays light.
Training small, dense Gaussians in advance retains such structures at close range (\cref{fig:design}(a2)), but the model then has to keep every fine Gaussian regardless of the view region, and the storage becomes heavy.
Our design therefore stores only the sparse model and generates finer Gaussians \textit{at test time}, only when the camera zooms in (\cref{fig:design}(a3), \cref{sec:spatial_lod}).
This recovers the detail at close range while the storage remains light.

\noindent\textbf{Temporal LoD.}
Consider a dynamic Gaussian $\mathcal{G}_1$ observed at two consecutive training times $t_a$ and $t_b$.
The desired model represents this motion with $\mathcal{G}_1$ alone, carrying it from its observed position at $t_a$ to that at $t_b$ (\cref{fig:design}(b1)).
In practice, however, optimization tends to fit each training frame on its own. It turns $\mathcal{G}_1$ off toward $t_b$ and turns on a different Gaussian $\mathcal{G}_2$ to take its place (\cref{fig:design}(b2)).
Such a solution matches the training frames well, yet under slowed-down playback the two Gaussians are both partly visible at the unobserved times and form ghosting artifacts.
To avoid this, we relocate them at test time following the motion learned during training. $\mathcal{G}_1$ is carried forward from $t_a$, $\mathcal{G}_2$ is carried backward from $t_b$, and the two are handed over smoothly in between (\cref{fig:design}(b3), \cref{sec:temporal_lod}).

\subsection{Spatial LoD: Test-Time Densification}
\label{sec:spatial_lod}
To achieve spatial LoD, our TTD generates finer child Gaussians from static implicit Gaussians in magnified regions at test time (Fig.~\ref{fig:main_figure}(d)). Dynamic Gaussians are untouched, so spatial LoD stays \textit{independent} of temporal LoD.

\noindent\textbf{Spatial magnification.}
A Gaussian needs refinement when its projected size grows, whether by a higher rendering resolution, a narrower field of view, or a closer camera. With the focal length $f$ in pixels and the camera-space depth $z_{\mathcal{G}}$ of the Gaussian center, the local projection scale $\rho_{\mathcal{G}}=f/z_{\mathcal{G}}$ captures all three and varies with depth across the scene. We define the spatial magnification relative to the training reference scale (\textit{Suppl.}~\ref{sec:supp_blend}) as
\begin{equation}
m_{\mathcal{G}} = \rho_{\mathcal{G}}^{\mathrm{view}} / \rho_{\mathcal{G}}^{\mathrm{train}}.
\label{eq:magnification}
\end{equation}

\noindent\textbf{Child generation.}
The static implicit Gaussians decoded from each anchor $a$ serve as candidate parents, indexed by $p_a$. For each parent, the child generator $G$, a lightweight MLP, takes its attributes $\mathbf{g}_{p_a}$, the anchor feature $\mathbf{f}_a$, and a descriptor $\mathbf{c}_{p_a}$ of its neighborhood (\textit{Suppl.}~\ref{sec:supp_descriptor}), and predicts a split probability $q_{p_a}$, a parent retention weight $\beta_{p_a}$, and the attributes of two children $u\in\{1,2\}$:
\begin{equation}
\bigl(q_{p_a},\beta_{p_a},\mathbf{g}_{p_{a,1}},\mathbf{g}_{p_{a,2}}\bigr)
= G\bigl([\mathbf{g}_{p_a},\mathbf{f}_a,\mathbf{c}_{p_a}]\bigr).
\label{eq:child_generator}
\end{equation}
$G$ learns \textit{where} to split from densification labels. These labels come from the densification pattern of an auxiliary model trained one octave below the training resolution, and are transferred to the frozen model (\textit{Suppl.}~\ref{sec:supp_label_transfer}). $G$ learns \textit{how} to split by reproducing the training frames. A parent is split when $q_{p_a}>\tau^*$, where $\tau^*$ matches the split ratio on the training views to the label ratio (\textit{Suppl.}~\ref{sec:supp_tcal}).

\begin{figure}[t]
\centering
\includegraphics[width=\linewidth]{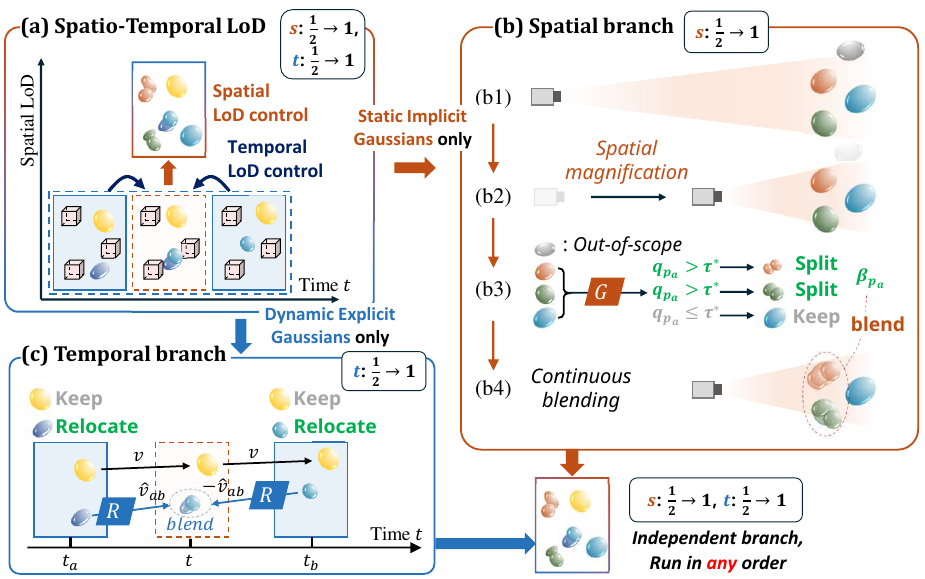} 
\vspace{-5mm}
\caption{\textbf{Test-time spatio-temporal LoD control} under \scen{2}{2}. (a) Spatial and temporal LoD act \textit{independently} on disjoint parts of the frozen model. (b) $G$ splits only static implicit Gaussians magnified in the view and blends the children with their parents. (c) $R$ relocates only dynamic explicit Gaussians that vanish or appear between captured frames and blends them.}
\label{fig:control}
\vspace{-3mm}
\end{figure}

\noindent\textbf{Recursive densification and continuous blending.}
Let $\ell$ be the densification level, with $\ell=0$ for the frozen base. Children appear at $\ell=1$ around $2\times$ magnification, and at $\ell=2$ around $4\times$ the same $G$ is applied to them recursively. For continuous zooming without flickering, a weight $w_\ell(m_{p_a})$ of the parent magnification $m_{p_a}$ (Eq.~\eqref{eq:magnification}) rises smoothly from zero to one over the transition to level $\ell$ (\textit{Suppl.}~\ref{sec:supp_blend}). With the indicator $\mathbf{1}\{\cdot\}$ and $\lambda_{p_a}=\mathbf{1}\{q_{p_a}>\tau^*\}\,w_\ell(m_{p_a})$, the parent and child opacities $\alpha_{p_a}$ and $\alpha_{p_{a,u}}$ become the rendering opacities $\hat{\alpha}$ as
\begin{equation}
\hat{\alpha}_{p_a}\!=\!(1-\lambda_{p_a}(1-\beta_{p_a}))\alpha_{p_a},\;
\hat{\alpha}_{p_{a,u}}\!=\!\lambda_{p_a}\alpha_{p_{a,u}}.
\label{eq:spatial_blending}
\end{equation}
Selected parents thus fade out as their children fade in. Children are generated on demand and never stored, so the storage stays fixed except for the small MLP $G$.

\begin{table*}[t]
\centering
\scriptsize
\setlength{\tabcolsep}{3.0pt}
\renewcommand{\arraystretch}{0.95}
\resizebox{\textwidth}{!}{
\begin{tabular}{ll ccccc!{\vrule width 0.3pt}c c}
\toprule
 & Method & SelfCap (4) & DyNeRF (6) & NVIDIA (8) & VRU (2) & Custom (4) & All (24) & MB \\
\midrule
\multirow{4}{*}{(a)} & 4DGS~\cite{wu20244d}\,\venue{CVPR'24} & 22.17/.828/.309/.0468 & 28.08/.874/.241/.0211 & 24.98/.758/.327/.0334 & 24.89/.857/.333/.0249 & 19.83/.629/.429/.0141 & 24.42/.785/.320/.0286 & 33.2 \\
  & MoDec-GS~\cite{kwak2025modec}\,\venue{CVPR'25} & 21.13/.821/.350/.0570 & 24.85/.841/.333/.0224 & 24.84/.759/.335/.0397 & 24.71/.853/.322/.0271 & 19.26/.633/.408/.0146 & 23.28/.777/.348/.0330 & 31.4 \\
  & LocalDyGS~\cite{wu2025localdygs}\,\venue{ICCV'25} & 21.93/.825/.300/.0399 & 28.79/.875/.239/\best{.0155} & 24.91/.752/.315/.0542 & 25.64/.868/.270/.0166 & 19.89/.627/.406/.0105 & 24.61/.784/.305/.0317 & 80.8 \\
  & MoRel~\cite{kwak2026morel}\,\venue{CVPR'26} & 22.56/.824/.330/.0563 & 27.13/.870/\best{.209}/.0208 & 24.76/.763/.320/.0403 & 24.09/.865/.283/.0252 & 20.07/.644/.411/.0143 & 24.15/.789/.306/.0325 & 131.9 \\
\midrule
\multirow{3}{*}{(b)} & STG~\cite{li2024spacetime}\,\venue{CVPR'24} & 23.27/.836/.277/.0416 & 29.22/\best{.880}/.243/.0209 & 24.53/.760/.330/.0368 & 27.02/.874/.304/.0169 & 19.67/.627/.417/.0127 & 24.89/.790/.311/.0280 & 68.3 \\
  & Ex4DGS~\cite{lee2024ex4dgs}\,\venue{NeurIPS'24} & 18.45/.775/.472/.0442 & 27.30/.823/.283/\second{.0182} & 22.59/.632/.415/.0346 & 23.97/.820/.372/.0115 & 18.25/.528/.471/.0103 & 22.47/.702/.397/.0261 & 88.5 \\
  & FreeTimeGS~\cite{wang2025freetimegs}\,\venue{CVPR'25} & 23.42/.839/.281/.0334 & 28.92/.878/.244/.0203 & \second{25.71}/\best{.772}/.290/.0204 & 26.75/.885/.259/.0058 & 19.89/.629/.433/\second{.0100} & 25.25/\second{.795}/.298/.0196 & 60.8 \\
\midrule
\multirow{2}{*}{(c)} & \ours{} w/o TTD & \second{23.58}/\best{.849}/\second{.246}/\best{.0276} & \second{29.28}/\second{.879}/.233/.0205 & 25.60/.768/\second{.287}/\second{.0201} & \best{28.81}/\best{.891}/\second{.256}/\best{.0048} & \second{20.58}/\best{.655}/\second{.390}/\best{.0099} & \second{25.61}/\best{.801}/\second{.281}/\second{.0185} & 52.4 \\
  & \ours{} (Ours) & \best{23.87}/\second{.847}/\best{.236}/\second{.0280} & \best{29.35}/\best{.880}/\second{.219}/.0205 & \best{25.75}/\second{.771}/\best{.284}/\best{.0185} & \second{28.64}/\second{.888}/\best{.246}/\second{.0055} & \best{20.73}/\second{.654}/\best{.350}/.0101 & \best{25.74}/\best{.801}/\best{.268}/\best{.0181} & 53.2 \\
\bottomrule
\end{tabular}}
\vspace{-2mm}
\caption{\textbf{Spatio-temporal LoD} under \scen{4}{2}, comparing (a) implicit, (b) explicit, and (c) hybrid 4DGS. Every frame of the test view is rendered at $4\times$ zoom, including unobserved ones. Each cell gives PSNR$\uparrow$/SSIM$\uparrow$/LPIPS$\downarrow$/tLP$\downarrow$ averaged over the scenes of a dataset (number of scenes in parentheses), and MB is the model storage averaged over all scenes. \best{Red}: best, \second{blue}: second best.}
\label{table:main_st}
\vspace{-4mm}
\end{table*}
\begin{table}[t]
\centering
\scriptsize
\setlength{\tabcolsep}{2.5pt}
\renewcommand{\arraystretch}{0.95}
\resizebox{\columnwidth}{!}{
\begin{tabular}{ll cccccc}
\toprule
 & Method & PSNR$\uparrow$ & SSIM$\uparrow$ & LPIPS$\downarrow$ & tOF$\downarrow$ & tLP$\downarrow$ & MB \\
\midrule
\multirow{2}{*}{(a)} & Octree-GS~\cite{ren2024octree}$^\dagger$ & 17.42 & .646 & .476 & 34.83 & .1833 & 567.9 \\
 & CLoD-GS~\cite{cheng2026clodgs}$^\dagger$ & 20.49 & .783 & \best{.251} & 13.76 & .0680 & 1793.5 \\
\midrule
\multirow{6}{*}{(b)} & FreeTimeGS~\cite{wang2025freetimegs} + SwinIR~\cite{liang2021swinir} & 22.29 & \best{.825} & .306 & 5.86 & \second{.0534} & 110.0 \\
 & FreeTimeGS~\cite{wang2025freetimegs} + BasicVSR++~\cite{chan2022basicvsr++} & 22.31 & \second{.824} & .307 & 5.87 & .0548 & 91.4 \\
 & FreeTimeGS~\cite{wang2025freetimegs} + TMP~\cite{zhang2024tmp} & \second{22.32} & .823 & .304 & \second{5.83} & .0543 & 82.9 \\
 & MoRel~\cite{kwak2026morel} + SwinIR~\cite{liang2021swinir} & 21.21 & .815 & .325 & 7.54 & .0887 & 220.8 \\
 & MoRel~\cite{kwak2026morel} + BasicVSR++~\cite{chan2022basicvsr++} & 21.21 & .814 & .324 & 7.40 & .0901 & 202.2 \\
 & MoRel~\cite{kwak2026morel} + TMP~\cite{zhang2024tmp} & 21.20 & .813 & .322 & 7.49 & .0896 & 193.7 \\
\midrule
(c) & \ours{} (Ours) & \best{22.33} & .821 & \second{.273} & \best{5.18} & \best{.0442} & 67.8 \\
\bottomrule
\end{tabular}}
\vspace{-2mm}
\caption{\textbf{Spatial LoD} under \scen{4}{1} on SelfCap (4 scenes, 10 frames). (a) Store-and-Select, (b) Render-then-Enhance, and (c) Test-Time Densification (\cref{fig:teaser}). $^\dagger$Trained per frame.}
\label{table:spatial}
\vspace{-3mm}
\end{table}
\begin{table}[t]
\centering
\scriptsize
\setlength{\tabcolsep}{3.5pt}
\renewcommand{\arraystretch}{0.95}
\resizebox{\columnwidth}{!}{
\begin{tabular}{ll cccccc}
\toprule
 & Method & PSNR$\uparrow$ & SSIM$\uparrow$ & LPIPS$\downarrow$ & tOF$\downarrow$ & tLP$\downarrow$ & MB \\
\midrule
\multirow{5}{*}{(a)} & 4DGS~\cite{wu20244d}\,\venue{CVPR'24} & 27.26 & .893 & .066 & .191 & .0058 & 27.1 \\
 & MoDec-GS~\cite{kwak2025modec}\,\venue{CVPR'25} & 27.41 & \second{.898} & .063 & \second{.165} & .0079 & 29.4 \\
 & LocalDyGS~\cite{wu2025localdygs}\,\venue{ICCV'25} & 25.38 & .859 & .085 & .346 & .0347 & 72.6 \\
 & MoRel~\cite{kwak2026morel}\,\venue{CVPR'26} & 26.80 & .893 & .064 & .173 & .0080 & 101.5 \\
 & ClipGStream~\cite{liang2026clipgstream}\,\venue{CVPR'26} & 20.18 & .737 & .188 & 2.544 & .1379 & 2170.7 \\
\midrule
\multirow{2}{*}{(b)} & STG~\cite{li2024spacetime}\,\venue{CVPR'24} & 26.28 & .883 & .077 & .283 & .0063 & 40.2 \\
 & FreeTimeGS~\cite{wang2025freetimegs}\,\venue{CVPR'25} & 27.46 & .897 & .051 & .176 & \best{.0035} & 49.4 \\
\midrule
\multirow{2}{*}{(c)} & \ours{} w/o TTD & \second{27.93} & .897 & \second{.046} & .176 & \best{.0035} & 39.8 \\
 & \ours{} (Ours) & \best{28.28} & \best{.901} & \best{.045} & \best{.132} & \second{.0038} & 40.7 \\
\bottomrule
\end{tabular}}
\vspace{-3mm}
\caption{\textbf{Temporal LoD} under \scen{1}{2} on NVIDIA (8 scenes) for (a) implicit, (b) explicit, and (c) hybrid 4DGS, measured on the unobserved frames of the test view.}
\label{table:temporal}
\vspace{-3mm}
\end{table}

\subsection{Temporal LoD: Test-Time Relocation}
\label{sec:temporal_lod}
To achieve temporal LoD, our TTD densifies time by relocating dynamic explicit Gaussians to unobserved times between two consecutive training frames at $t_a<t_b$ (Fig.~\ref{fig:main_figure}(e)). Note that it still operates \textit{independently} of spatial LoD.

\noindent\textbf{Gaussian selection.}
For each frame interval \((t_a,t_b)\), we select the Gaussians that cause ghosting artifacts in Fig.~\ref{fig:design}(b2). Vanishing Gaussians $i$ fade out toward $t_b$, and appearing Gaussians $j$ fade in after $t_a$. Such Gaussians live shorter than the interval or move noticeably within it, so we identify them from their stored lifetime, temporal opacity, and projected displacement (\textit{Suppl.}~\ref{sec:supp_tlod_select}).

\noindent\textbf{Temporal relocation.}
Given the attributes $\mathbf{g}_i$ of a selected Gaussian and its relocation direction $d_i\in\{+1,-1\}$ (forward for $i$, backward for $j$), the relocator MLP $R$ predicts its displacement from $t_a$ to $t_b$ regardless of $d_i$, giving the velocity $\hat{\mathbf{v}}_i^{ab}=R(\mathbf{g}_i,d_i)/(t_b-t_a)$. $R$ is trained on displacements obtained by minimizing the multi-view reprojection error of dense correspondences~\cite{edstedt2024roma} between the training frames (\textit{Suppl.}~\ref{sec:supp_tlod_reloc}).

\noindent\textbf{Bidirectional temporal relocation.}
At an intermediate time $t\in(t_a,t_b)$, each vanishing Gaussian $i$ moves forward from its center at $t_a$, and each appearing Gaussian $j$ moves backward from its center at $t_b$, giving
\begin{equation}
\begin{aligned}
\widetilde{\bm{\mu}}_{x,i}(t)
&= \bm{\mu}_{x,i}(t_a)+\hat{\mathbf{v}}_i^{ab}(t-t_a), \\
\widetilde{\bm{\mu}}_{x,j}(t)
&= \bm{\mu}_{x,j}(t_b)-\hat{\mathbf{v}}_j^{ab}(t_b-t).
\end{aligned}
\label{eq:temporal_transport}
\end{equation}
$R$ learns the same scene motion in both directions, which encourages a vanishing Gaussian and its appearing replacement to meet without explicit pairing. To hand them over smoothly as in Fig.~\ref{fig:design}(b3), the two sets keep their opacities at $t_a$ and $t_b$, scaled by $1-h_{ab}(t)$ and $h_{ab}(t)$, where $h_{ab}(t)$ rises from zero to one around mid-interval (\textit{Suppl.}~\ref{sec:supp_tlod_handover}).

\subsection{Test-Time Spatio-Temporal LoD Control}
\label{sec:Spatio-Temporal LoD Control}
We denote by \scen[r_s][r_t]{m}{n} the setting in which a model is trained at the left of each arrow and rendered at the right, where 1 denotes the captured resolution and frame rate and $r_s,r_t$ default to 1 (\textit{Suppl.}~\ref{sec:supp_notation}). Rendering thus magnifies space by $M_s=m\,r_s$ and time by $M_t=n\,r_t$. Alg.~\ref{alg:render} summarizes the rendering of a view $v$ at time $t$. The spatial branch acts only on static parents whose magnification exceeds one, and the temporal branch acts only when $t$ falls between training frames, so $M_s=M_t=1$ reproduces the frozen base model exactly. Under \scen{4}{2}, for example, static parents are refined up to $\ell=2$, and every second output frame is relocated. The two branches act on disjoint sets of Gaussians and can run in \textit{any order} (Fig.~\ref{fig:control}).

\begin{algorithm}[t]
\caption{Rendering under \scen[r_s][r_t]{m}{n}}
\label{alg:render}
\small
\begin{algorithmic}[1]
\Require base hybrid GS model, $G$, $R$, view $v$, time $t$
\Statex \textit{Static branch} (Sec.~\ref{sec:spatial_lod})
\State Decode static implicit Gaussians for $v$ \Comment{Eq.~\eqref{eq:anchor}}
\For{$\ell=1,2$}
  \For{level-$(\ell{-}1)$ parents $p_a$ with $w_\ell(m_{p_a})>0$}
    \State $(q_{p_a},\beta_{p_a},\mathbf{g}_{p_{a,1}},\mathbf{g}_{p_{a,2}})\gets G(\cdot)$ \Comment{Eq.~\eqref{eq:child_generator}}
    \State Blend $p_a$ and its children \Comment{Eq.~\eqref{eq:spatial_blending}}
  \EndFor
\EndFor
\Statex \textit{Dynamic branch} (Sec.~\ref{sec:temporal_lod})
\State Evaluate dynamic Gaussians at $t$ \Comment{Eq.~\eqref{eq:ftgs}}
\If{$t_a<t<t_b$ for consecutive training times}
  \State Select vanishing $i$ and appearing $j$ \Comment{Suppl.~\ref{sec:supp_tlod_select}}
  \State $\hat{\mathbf{v}}^{ab}\gets R(\mathbf{g},d)/(t_b-t_a)$ and relocate \Comment{Eq.~\eqref{eq:temporal_transport}}
  \State Scale opacities by $1-h_{ab}(t)$ and $h_{ab}(t)$
\EndIf
\State Rasterize both branches in a single pass \Comment{\cite{kerbl20233d}}
\end{algorithmic}
\makeatletter\gdef\@fs@post{\kern2pt\hrule\relax\kern-3mm}\makeatother 
\end{algorithm}

\vspace{-1mm}
\section{Experiments}
\label{sec:Experiments}

\begin{figure}[t]
\centering
\setlength{\tabcolsep}{0pt}
\renewcommand{\arraystretch}{0}
\begin{tabular}{@{}c@{\hspace{2pt}}c@{}}
\rotatebox{90}{\makebox[\dimexpr(\linewidth-10pt)*728/2584\relax]{\tiny Skating (NVIDIA)}} & \includegraphics[width=\dimexpr\linewidth-10pt\relax]{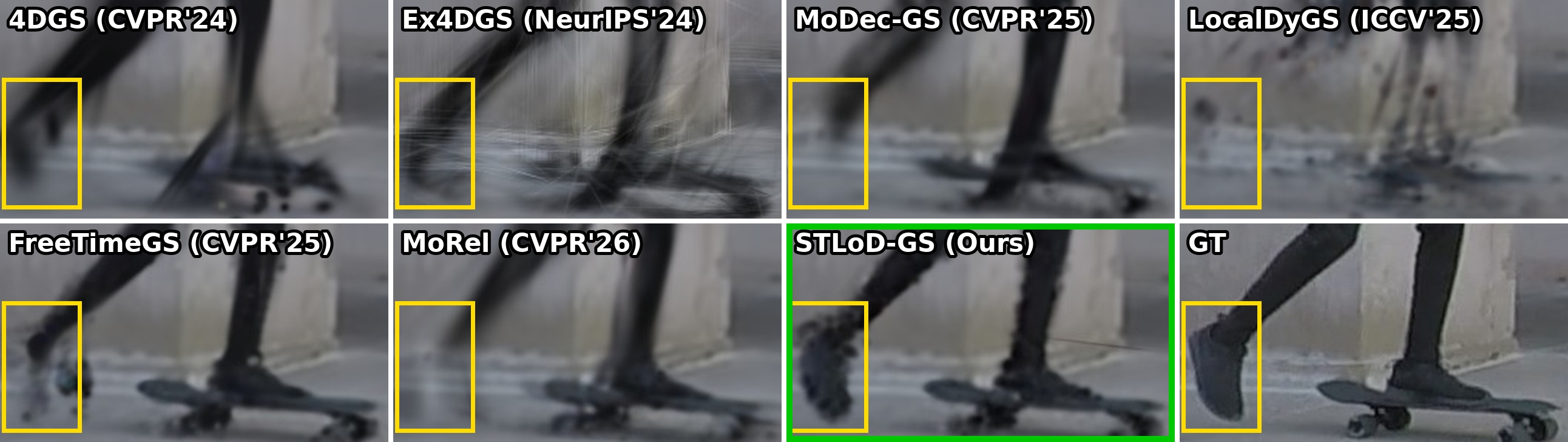}\\[1.5pt]
\rotatebox{90}{\makebox[\dimexpr(\linewidth-10pt)*728/2584\relax]{\tiny Yoga (SelfCap)}} & \includegraphics[width=\dimexpr\linewidth-10pt\relax]{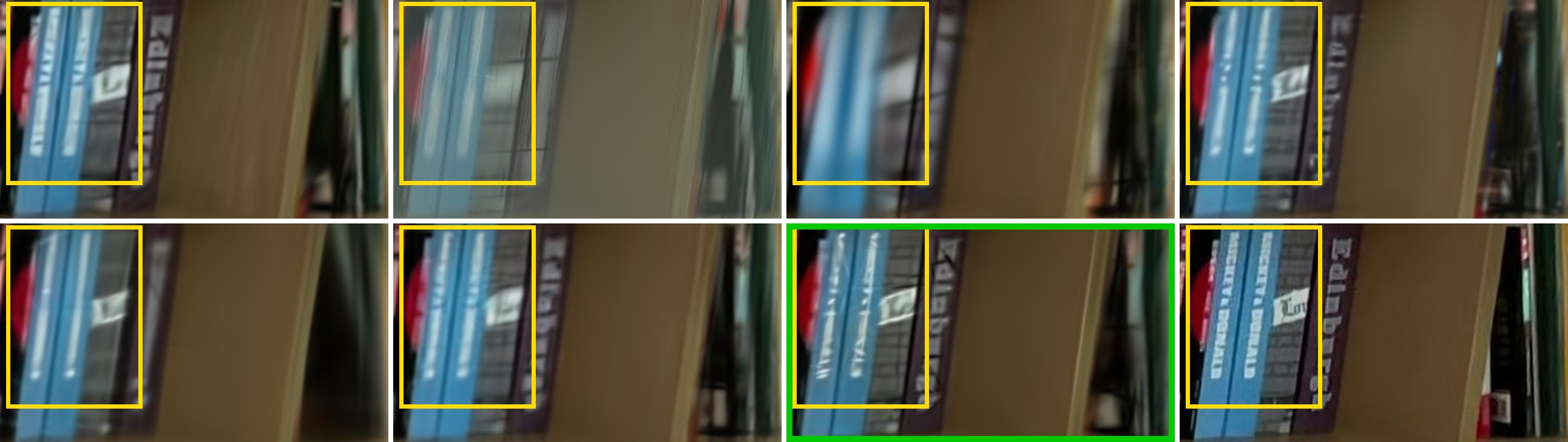}\\[1.5pt]
\rotatebox{90}{\makebox[\dimexpr(\linewidth-10pt)*728/2584\relax]{\tiny Broom (Custom)}} & \includegraphics[width=\dimexpr\linewidth-10pt\relax]{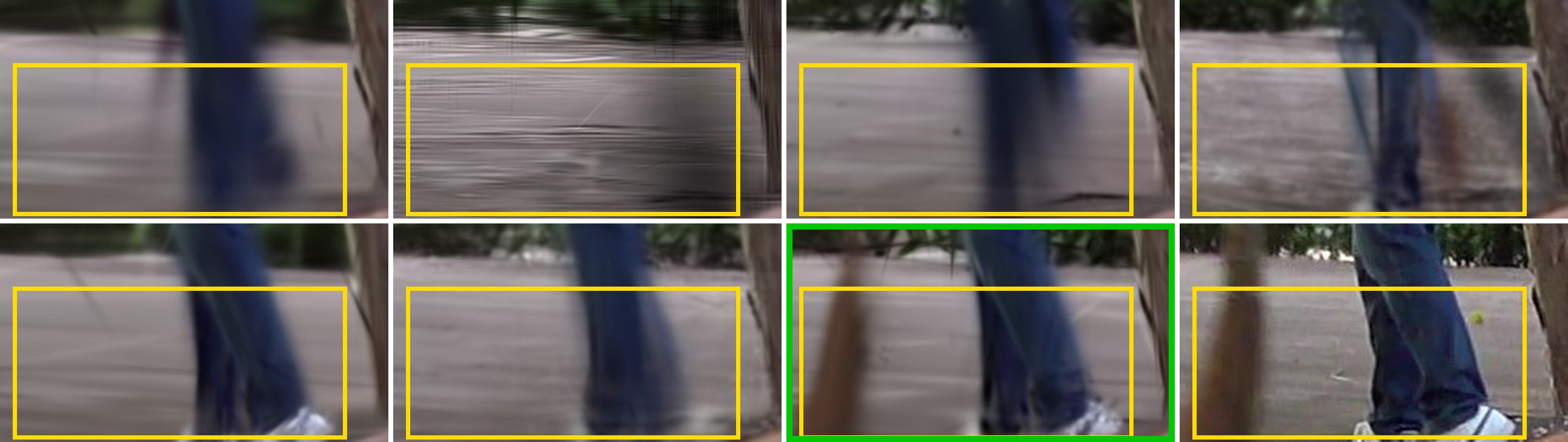}\\
\end{tabular}
\vspace{-3.5mm}
\caption{\textbf{Qualitative comparison of spatio-temporal LoD} on spatio-temporally unobserved views under \scen{4}{2}. To our knowledge, this is the first work to address this setting for real-time novel view synthesis. See supplementary videos (\textit{Suppl.}~\ref{sec:supp_demo_video}).}
\label{fig:qualitative}
\vspace{-3mm}
\end{figure}

\subsection{Experimental Setup}
\label{sec:setup}

\noindent\textbf{Datasets.}
We evaluate on four widely used multi-view video datasets, SelfCap~\cite{wang2025freetimegs} (4 scenes), DyNeRF~\cite{li2022neural} (6 scenes), NVIDIA Dynamic Scenes~\cite{yoon2020novel} (8 scenes), and VRU~\cite{wu2025swift4d,wu2025localdygs} (2 scenes), and on our custom dataset (4 scenes) captured with high-frequency textures to stress spatial magnification (\textit{Suppl.}~\ref{sec:supp_custom}). Scene lists and capture specifications of all datasets are given in \textit{Suppl.}~\ref{sec:supp_dataset_specs}. For every scene, one camera is held out as the test view and is never used for training, initialization, or partition.

\noindent\textbf{Spatio-temporal magnification protocol.}
Every method observes the training cameras at $s{:}1/m$ and every $n$-th frame under \scen{m}{n} (Sec.~\ref{sec:Spatio-Temporal LoD Control}). The test view is rendered over the central $1/m$ of its field of view and compared with the original frames, including unobserved ones. We use \scen{4}{2} on all datasets, \scen{4}{1} for spatial LoD, and \scen{1}{2} for temporal LoD.

\noindent\textbf{Evaluation metrics.}
We evaluate PSNR, SSIM~\cite{wang2004image}, LPIPS~\cite{zhang2018unreasonable}, tOF and tLP~\cite{chu2020learning}, model storage, and the no-reference MUSIQ~\cite{ke2021musiq} and NIQE~\cite{mittal2013making} when no GT exists.

\noindent\textbf{Implementation details.}
\ours{} is built on a reproduced FreeTimeGS~\cite{wang2025freetimegs} and Scaffold-GS~\cite{lu2024scaffold} and rendered with gsplat~\cite{ye2025gsplat}. Initial points are triangulated from dense correspondences~\cite{edstedt2024roma} of training cameras. The child generator $G$ and temporal relocator $R$ are lightweight shared MLPs trained per scene on the frozen base. Further details are provided in \textit{Suppl.}~\ref{sec:supp_impl}.

\subsection{Comparisons}
\label{sec:comparisons}
\noindent\textbf{Comparison methods.}
To validate our hybrid representation, we compare with implicit 4DGS methods, 4DGS~\cite{wu20244d}, MoDec-GS~\cite{kwak2025modec}, LocalDyGS~\cite{wu2025localdygs}, and MoRel~\cite{kwak2026morel}, and with explicit ones, STG~\cite{li2024spacetime}, Ex4DGS~\cite{lee2024ex4dgs}, and FreeTimeGS~\cite{wang2025freetimegs}. For spatial LoD, we compare with the two approaches in \cref{fig:teaser}. (a) \textit{Store-and-Select} methods, Octree-GS~\cite{ren2024octree} and CLoD-GS~\cite{cheng2026clodgs}, support spatial LoD only, so we train them per frame on 10 frames. (b) For \textit{Render-then-Enhance}, we apply widely used SR models to FreeTimeGS and MoRel under the real-time rendering constraint of novel view synthesis, namely per-frame SwinIR~\cite{liang2021swinir}, 
pseudo-online BasicVSR++~\cite{chan2022basicvsr++}, and the SOTA online (streamable) 2D VSR model TMP~\cite{zhang2024tmp}. For temporal LoD, we additionally consider ClipGStream~\cite{liang2026clipgstream}. 2D VFI methods are not considered for the same real-time constraint. Further details are provided in \textit{Suppl.}~\ref{sec:supp_impl}.

\noindent\textbf{Spatio-temporal LoD.}
\cref{table:main_st} reports the results under \scen{4}{2}, in which the test view is unobserved in both space and time. Over all 24 scenes, \ours{} achieves the best performance in every metric. Compared with the strongest baseline, FreeTimeGS~\cite{wang2025freetimegs}, it improves every metric, while requiring even less storage. \ours{} w/o TTD already outperforms most baselines, and applying TTD further improves the performance, in particular lowering LPIPS on every dataset. LocalDyGS~\cite{wu2025localdygs} obtains the lowest tLP on DyNeRF only because its flicker happens to match the noisy LPIPS of the GT (\textit{Suppl.}~\ref{sec:supp_tlp_dynerf}), and this advantage does not carry over to the other datasets. \cref{fig:qualitative} shows the subjective quality comparison for this experiment, and detailed results are provided in \textit{Suppl.}~\ref{sec:supp_main_detail}.

\noindent\textbf{Spatial LoD.}
\cref{table:spatial} compares the three approaches to spatial LoD under \scen{4}{1} on SelfCap. Store-and-Select methods, trained per frame, break temporal consistency and require up to $26\times$ more storage than ours. Render-then-Enhance methods are hard to reconcile with real-time interaction, and no enhancement model improves LPIPS meaningfully. \ours{} achieves the best PSNR, tOF, and tLP with the smallest storage. Further results are in \textit{Suppl.}~\ref{sec:supp_main_spatial}.

\noindent\textbf{Temporal LoD.}
\cref{table:temporal} isolates the temporal axis under \scen{1}{2} on NVIDIA. \ours{} achieves the best results in all metrics except tLP, where it is on par with FreeTimeGS, and temporal TTD adds 0.35\,dB and lowers tOF from .176 to .132. ClipGStream~\cite{liang2026clipgstream} collapses at the unobserved frames, as discussed in \textit{Suppl.}~\ref{sec:supp_clipgstream}. Temporal LoD on further datasets is reported in \textit{Suppl.}~\ref{sec:supp_main_temporal}.


\subsection{Ablation Studies}
\label{sec:ablation}
\cref{table:ablation} ablates the components of \ours{} under \scen{4}{2} on SelfCap and NVIDIA. Further ablations that isolate each axis on all datasets are in \textit{Suppl.}~\ref{sec:supp_ablation}.

\begin{table}[t]
\centering
\scriptsize
\definecolor{abhl}{RGB}{255,243,160}
\newcommand{\dd}[1]{\,{\color{gray}\tiny#1}}
\setlength{\tabcolsep}{2.4pt}
\resizebox{\columnwidth}{!}{\begin{tabular}{l ccccc c}
\toprule
Variant & PSNR$\uparrow$ & SSIM$\uparrow$ & LPIPS$\downarrow$ & tOF$\downarrow$ & tLP$\downarrow$ & MB \\
\midrule
\multicolumn{7}{l}{\textit{(a) Representation}} \\
(a1) Explicit-only~\cite{wang2025freetimegs} & 24.17 & .798 & .291 & 3.386 & .0269 & 63.1 \\
(a2) Hybrid base w/o TTD & 24.19 & .801 & \cellcolor{abhl}.273 & 3.315 & .0238 & \cellcolor{abhl}53.9 \\
\textbf{(a3) Hybrid base w/ TTD (ours)} & \cellcolor{abhl}\textbf{24.48} & \textbf{.803} & \cellcolor{abhl}\textbf{.266} & \textbf{2.923} & \textbf{.0233} & \textbf{54.7} \\
\midrule
\multicolumn{7}{l}{\textit{(b) Spatial LoD}} \\
(b1) w/o spatial TTD & 24.34 & .803 & .271 & 2.930 & .0232 & 54.3 \\
(b2) Level 1 only & 24.48 & .804 & .267 & 2.926 & .0233 & 54.7 \\
\textbf{(b3) Two children per split (ours)} & \textbf{24.48} & \textbf{.803} & \cellcolor{abhl}\textbf{.266} & \cellcolor{abhl}\textbf{2.923} & \textbf{.0233} & \textbf{54.7} \\
(b4) Four children per split & 24.49 & .803 & .266 & 2.928 & .0233 & 54.7 \\
(b5) Eight children per split & 24.51 & .803 & .265 & 2.922 & .0233 & 54.8 \\
\midrule
\multicolumn{7}{l}{\textit{(c) Temporal LoD}} \\
(c1) w/o temporal TTD & 24.33 & .800 & .267 & 3.310 & .0238 & 54.3 \\
(c2) Forward relocation only & 24.37 & .801 & .266 & 2.998 & .0234 & 54.7 \\
(c3) Backward relocation only & 24.32 & .801 & .267 & 2.998 & .0233 & 54.7 \\
\textbf{(c4) Bidirectional relocation (ours)} & \cellcolor{abhl}\textbf{24.48} & \textbf{.803} & \textbf{.266} & \cellcolor{abhl}\textbf{2.923} & \textbf{.0233} & \textbf{54.7} \\
\bottomrule
\end{tabular}}
\vspace{-2mm}
\caption{\textbf{Ablation studies} under \scen{4}{2}, on the unobserved frames at $4\times$ zoom, averaged per dataset over SelfCap and NVIDIA. Yellow cells mark notable gains.}
\label{table:ablation}
\vspace{-4mm} 
\end{table}
\noindent\textbf{Hybrid representation.} The explicit-only base (a1) is essentially FreeTimeGS~\cite{wang2025freetimegs}. The hybrid base (a2) keeps its PSNR while lowering LPIPS and tLP with 15\% less storage, and it provides the anchors from which spatial TTD decodes children. TTD on top of it (a3) improves every quality metric with almost no storage increase.

\noindent\textbf{Spatial LoD components.} Without spatial TTD (b1), LPIPS rises from .266 to .271. Varying the maximum level and the number of children (b2, b4, b5) changes the performance only marginally. We choose level 2 with two children (b3), which keeps LPIPS and lowers tOF compared with more children, without drawing excessively many Gaussians. Further results are in \textit{Suppl.}~\ref{sec:supp_recursive}.

\noindent\textbf{Temporal LoD components.} Without temporal TTD (c1), both PSNR and tOF degrade clearly. Relocating in one direction only (c2, c3) already lowers tOF and tLP, but its PSNR is unstable. Our bidirectional design (c4) obtains both the temporal and the PSNR gains.

\begin{figure}[t]
\centering
\setlength{\tabcolsep}{0pt}
\renewcommand{\arraystretch}{0}
\newlength{\bw}\setlength{\bw}{\dimexpr(\linewidth-10pt)*808/3232\relax}
\begin{tabular}{@{}c@{\hspace{2pt}}c@{}}
 & {\scriptsize\setlength{\tabcolsep}{0pt}\begin{tabular}{@{}cccc@{}}\makebox[\bw]{FreeTimeGS} & \makebox[\bw]{MoRel} & \makebox[\bw]{\ours{}} & \makebox[\bw]{GT bicubic}\end{tabular}}\\[2pt]
\rotatebox{90}{\makebox[\dimexpr(\linewidth-10pt)*451/3232\relax]{\tiny Corgi}} & \includegraphics[width=\dimexpr\linewidth-10pt\relax]{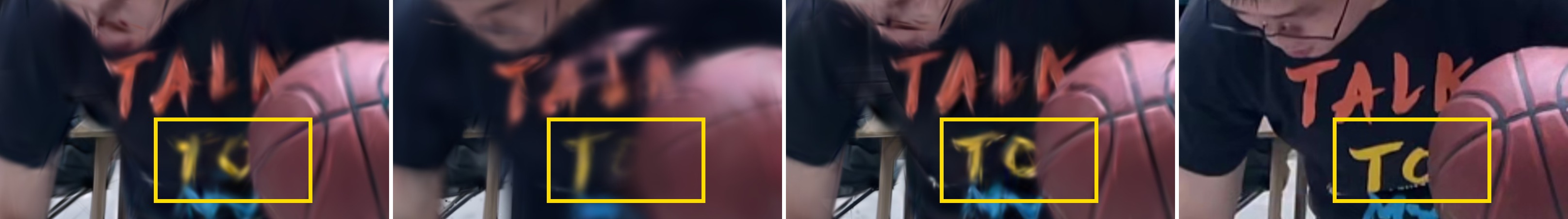}\\[0.5pt]
\rotatebox{90}{\makebox[\dimexpr(\linewidth-10pt)*451/3232\relax]{\tiny Broom}} & \includegraphics[width=\dimexpr\linewidth-10pt\relax]{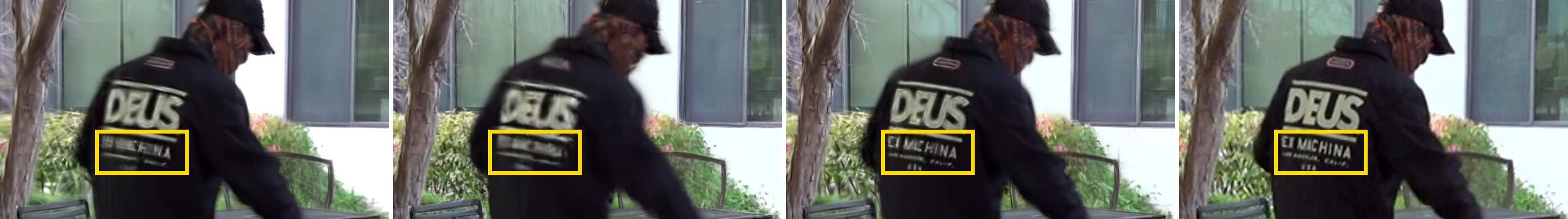}\\[0.5pt]
\rotatebox{90}{\makebox[\dimexpr(\linewidth-10pt)*451/3232\relax]{\tiny VRU-GZ}} & \includegraphics[width=\dimexpr\linewidth-10pt\relax]{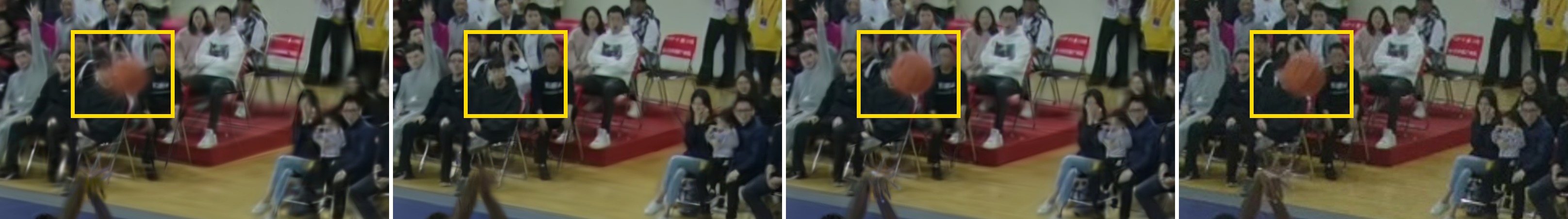}\\[0.5pt]
\rotatebox{90}{\makebox[\dimexpr(\linewidth-10pt)*451/3232\relax]{\tiny VRU-DG}} & \includegraphics[width=\dimexpr\linewidth-10pt\relax]{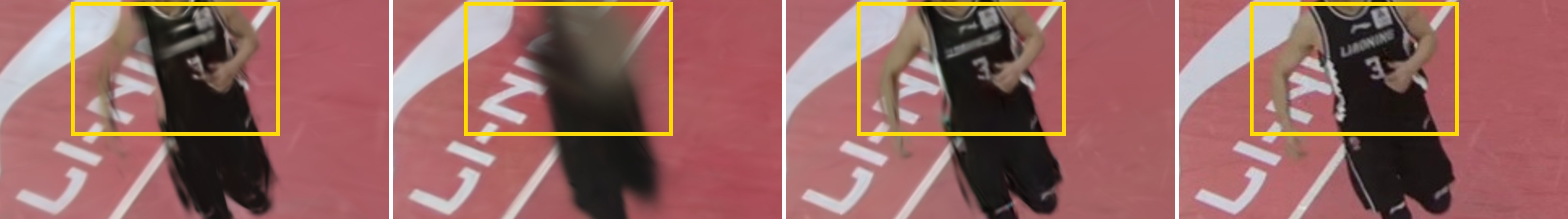}\\[0.5pt]
\end{tabular}
\vspace{-3.5mm}
\caption{\textbf{Beyond the observed resolution.} All methods are trained at the observed resolution and rendered at \scen[4]{1}{1}.}
\label{fig:beyond}
\vspace{-3mm}
\end{figure}
\begin{table}[t]
\centering
\scriptsize
\setlength{\tabcolsep}{4pt}
\begin{tabular}{l cc cc}
\toprule
 & \multicolumn{2}{c}{\scen[2]{1}{1}} & \multicolumn{2}{c}{\scen[4]{1}{1}} \\
\cmidrule(lr){2-3}\cmidrule(lr){4-5}
Method & MUSIQ~\cite{ke2021musiq}$\uparrow$ & NIQE~\cite{mittal2013making}$\downarrow$ & MUSIQ$\uparrow$ & NIQE$\downarrow$ \\
\midrule
FreeTimeGS~\cite{wang2025freetimegs} & 44.78 & 5.41 & 28.96 & 7.55 \\
MoRel~\cite{kwak2026morel} & 40.58 & 5.41 & 26.46 & 7.70 \\
\midrule
\ours{} w/o TTD & \second{45.92} & \second{5.08} & \second{29.34} & \second{7.49} \\
\ours{} (Ours) & \best{47.62} & \best{4.96} & \best{31.49} & \best{7.09} \\
\bottomrule
\end{tabular}
\vspace{-2mm}
\caption{\textbf{No-reference quality beyond the observed resolution}, where no GT exists, averaged over six scenes.}
\label{table:beyond}
\vspace{-4mm} 
\end{table}
\noindent\textbf{Beyond the observed resolution.} In practice, a model is trained at the highest available resolution and frame rate, yet users still zoom in further, which is challenging without any finer observation. We train every method at \scen{1}{1} on six scenes (\textit{Suppl.}~\ref{sec:supp_beyond}) and render it at \scen[2]{1}{1} and \scen[4]{1}{1}. Since no GT exists at these zooms, we report the no-reference MUSIQ~\cite{ke2021musiq} and NIQE~\cite{mittal2013making} (\cref{table:beyond}). \ours{} is the best in every column. Note that TTD improves every column over \ours{} w/o TTD, and the gain grows with the zoom factor with almost no storage increase. \cref{fig:beyond} compares the zoomed views at $4\times$. The further detailed results are provided in \textit{Suppl.}~\ref{sec:supp_beyond}.

\section{Conclusion}
\label{sec:Conclusion}
We present \ours{}, the first spatio-temporal LoD 4DGS framework that generates finer levels at test time instead of storing them. A hybrid base represents dynamic regions with explicit 4D Gaussians and static regions with implicit anchors, within the storage of a single explicit 4DGS. TTD then splits magnified static Gaussians into children and relocates dynamic Gaussians to unobserved times, both on demand and independently. On five multi-view video datasets, \ours{} achieves the best spatio-temporal LoD in every metric with less storage than the strongest baseline, and it extends beyond the observed resolution.

\noindent\textbf{LLM Usage Statement.} We used Claude (Anthropic), through the Claude Code tool, and Codex (OpenAI). The authors set the research direction, made every design decision, and checked every claim, number, figure and citation in the paper.
\par\noindent \textit{Writing and citations.} Claude edited and refined text written by the authors. The authors wrote the BibTeX file themselves, approved the final text, and verified every citation.
\par\noindent \textit{Code and experiments.} Claude generated code for the method, evaluation and analysis, and helped run the experiments. Codex was used for data processing and for running experiments. The authors designed the experiments and reviewed the code and results.
\par\noindent \textit{Figures.} The authors fully generated the method figures (Figs.~\ref{fig:teaser}--\ref{fig:control}). Claude generated the scripts that crop and arrange the rendered results in the qualitative figures, which the authors reviewed and adjusted.
\par\noindent \textit{Ideas and claims.} Claude helped refine the authors' analysis and the wording of results. The authors developed the method, the analysis, and the conclusions.

{%
  \small
  \bibliographystyle{ieeenat_fullname}
  \bibliography{main}
}

\clearpage
\maketitlesupplementary

\noindent\textbf{Overview of the supplementary material.} This document complements the main paper and is organized as follows.
\begin{itemize}
    \item \cref{sec:supp_notation} (Notation) summarizes the symbols of the main paper and of this document.
    \item \cref{sec:supp_demo_video} (Project Page) describes the video comparisons and interactive demonstrations available on our \href{https://cmlab-korea.github.io/STLoD-GS/}{project page}.
    \item \cref{sec:supp_impl} (Implementation Details) covers the hybrid base, the test-time densification modules, the comparison methods, and the training and rendering time.
    \item \cref{sec:supp_method} (Detailed Method Descriptions) details the region partition, spatial TTD, and temporal TTD.
    \item \cref{sec:supp_datasets} (Dataset Specifications) introduces our custom dataset and lists the capture specifications.
    \item \cref{sec:supp_further} (Further Results) reports per-dataset results, spatial-only and temporal-only LoD, qualitative comparisons, generalization to Panoptic Sports and DyCheck, and LoD control at arbitrary spatial and temporal scales.
    \item \cref{sec:supp_ablation} (Further Ablation Studies) analyzes the recursive generator, the spatial and temporal TTD, and rendering beyond the observed resolution.
    \item \cref{sec:supp_temporal_metrics} (Observations on Temporal Metrics) discusses cases in which tOF or tLP alone misjudges temporal quality.
    \item \cref{sec:supp_limitations} (Limitations) discusses fully dynamic objects.
\end{itemize}

\section{Notation}
\label{sec:supp_notation}
We use the following notation throughout the paper.
Fig.~\ref{fig:main_figure} shows how the hybrid representation,
spatial densification, and temporal relocation relate to one another.

\begin{itemize}

\item \textbf{Spatio-temporal magnification setting.}
\begin{itemize}
    \item \scen[r_s][r_t]{m}{n}: The left of each arrow is the
    resolution observed in training, and the right is the resolution
    rendered at test time (\cref{sec:Spatio-Temporal LoD Control} and Alg.~\ref{alg:render}). Both are relative to the captured resolution and
    frame rate, which we denote by 1. The model is trained at $(s{:}1/m,\ t{:}1/n)$
    and rendered at $(s{:}\,r_s,\ t{:}\,r_t)$, and $r_s$ and $r_t$ are omitted
    when they equal 1. Rendering thus magnifies space by $M_s=m\,r_s$ per image
    axis and time by $M_t=n\,r_t$ in frame rate. When only the image
    resolution changes, $M_s$ equals the per-Gaussian magnification
    $m_{\mathcal G}$ of Eq.~\eqref{eq:magnification}.
    For example, \scen{4}{2} denotes a model trained at $(s{:}1/4,\ t{:}1/2)$
    and rendered at the captured resolution and frame rate ($M_s{=}4$, $M_t{=}2$),
    \scen{4}{1} magnifies space only, and \scen[4]{1}{1} renders $4\times$
    beyond the captured resolution. Settings with $r_s>1$ have no captured
    ground truth, and \cref{fig:beyond} shows the held-out frame at the training
    resolution, upsampled by bicubic interpolation, as GT bicubic (\cref{sec:supp_beyond}).
\end{itemize}

\item \textbf{Views and observations.}
\begin{itemize}
    \item $v$: Target view.
    \item $t$: Requested rendering time in scene time.
    \item $\hat I(v,t)$: Image rendered at view $v$ and time $t$.
    We write $\hat I$ when both arguments are clear.
    \item $I$: Captured training image corresponding to $\hat I$.
\end{itemize}

\item \textbf{Explicit 4D Gaussians.}
\begin{itemize}
    \item $\mathcal G_i$: Gaussian primitive with index $i$.
    \item $\mu_{t,i}$: Reference time of $\mathcal G_i$.
    \item $\Delta t_i$: Signed time offset from the reference time,
    $\Delta t_i=t-\mu_{t,i}$.
    \item $\bm{\mu}_{x,i}$: Spatial center of $\mathcal G_i$
    at its reference time $\mu_{t,i}$.
    \item $\mathbf v_i$: Velocity of $\mathcal G_i$ in the base model.
    \item $\bm{\mu}_{x,i}(t)$: Center of $\mathcal G_i$ on its base
    trajectory, $\bm{\mu}_{x,i}(t)=\bm{\mu}_{x,i}+\mathbf v_i\Delta t_i$.
    \item $\sigma_i$: Temporal standard deviation of $\mathcal G_i$.
    \item $\omega_i(t)$: Temporal opacity weight,
    $\omega_i(t)=\exp[-\Delta t_i^2/(2\sigma_i^2)]$.
    \item $\alpha_i,\ \alpha_i(t)$: Base and time-dependent opacities,
    with $\alpha_i(t)=\alpha_i\omega_i(t)$ in Eq.~\eqref{eq:ftgs}.
\end{itemize}

\item \textbf{Static implicit anchors and their decoded neural Gaussians.}
\begin{itemize}
    \item $a$: Static anchor index.
    \item $\mathbf x_a,\ \mathbf f_a$: Position and stored feature
    of anchor $a$.
    \item $\hat{\mathbf f}_a$: View-adaptive feature derived from
    $\mathbf f_a$ in the Scaffold-GS formulation.
    \item $\delta_{a,\mathrm{cam}},\ \mathbf d_{a,\mathrm{cam}}$:
    Distance and unit direction from the camera to anchor $a$,
    respectively.
    \item $N_g$: Number of neural Gaussians per anchor.
    \item $\mathrm{attr}_{a,n_g}$: Opacity, color, rotation, and scale of
        neural Gaussian $n_g$ at anchor $a$, where $n_g\in\{0,\ldots,N_g-1\}$.
    \item $F_{\mathrm{attr}}$: Shared attribute decoders in
    Eq.~\eqref{eq:anchor}. The decoders $F_q$, $F_s$, $F_c$, and
    $F_\alpha$ predict rotation, scale, color, and opacity, respectively
    (Fig.~\ref{fig:main_figure}(b)).
\end{itemize}


\item \textbf{Spatial magnification.}
\begin{itemize}
    \item $f$: Camera focal length in pixels.
    \item $z_{\mathcal G}$: Camera-space depth of the center
    of Gaussian $\mathcal G$.
    \item $\rho_{\mathcal G}$: Local projection scale of $\mathcal G$, $\rho_{\mathcal G}=f/z_{\mathcal G}$.
    \item $m_{\mathcal G}$: Spatial magnification of $\mathcal G$ in Eq.~\eqref{eq:magnification}, $m_{\mathcal G}=\rho_{\mathcal G}^{\mathrm{view}}/\rho_{\mathcal G}^{\mathrm{train}}$, where $\rho_{\mathcal G}^{\mathrm{train}}$ is the training reference scale (\cref{sec:supp_blend}).
    \item $m_{p_a}$: Spatial magnification of parent Gaussian $p_a$.
\end{itemize}

\item \textbf{Parent selection and child generation.}
\begin{itemize}
    \item $p_a,\ \mathbf g_{p_a}$: Index and attributes of a static parent Gaussian decoded from anchor $a$ and considered for densification in Eq.~\eqref{eq:child_generator}.
    \item $\mathbf c_{p_a}$: Descriptor of the neighborhood of parent $p_a$ (\cref{sec:supp_descriptor}).
    \item $G$: Child generator shared across densification levels.
    Its input is $[\mathbf g_{p_a},\mathbf f_a,\mathbf c_{p_a}]$
    in Eq.~\eqref{eq:child_generator} (Fig.~\ref{fig:main_figure}(d)).
    \item $q_{p_a}$: Split probability predicted by $G$ for parent $p_a$, supervised by the transferred densification labels (\cref{sec:supp_label_transfer}).
    \item $\beta_{p_a}$: Parent retention weight predicted by $G$ for parent $p_a$ in Eq.~\eqref{eq:spatial_blending}.
    \item $\tau^*$: Split threshold calibrated on the training views.
    Parent $p_a$ is selected when $q_{p_a}>\tau^*$ (\cref{sec:supp_tcal}).
    \item $p_{a,u},\ \mathbf g_{p_{a,u}}$: Index and attributes of the $u$th child generated from parent $p_a$ in Eq.~\eqref{eq:child_generator}, where $u\in\{1,2\}$.
    \item $\mathbf 1\{\cdot\}$: Indicator function.
\end{itemize}

\item \textbf{Densification levels and opacity blending.}
\begin{itemize}
    \item $\ell$: Densification level. Level $0$ is the frozen
    base level at $1\times$. Levels $1$ and $2$ correspond to one and
    two octaves of magnification, or $2\times$ and $4\times$,
    respectively (\cref{sec:spatial_lod} and Alg.~\ref{alg:render}).
    \item $w_\ell(m_{p_a})$: Continuous blending weight for the transition
    to level $\ell$ at parent magnification $m_{p_a}$ (\cref{sec:supp_blend}).
    \item $\lambda_{p_a}$: Effective densification weight for parent $p_a$ at level $\ell$,
    $\lambda_{p_a}=\mathbf{1}\{q_{p_a}>\tau^*\}\,w_\ell(m_{p_a})$ in Eq.~\eqref{eq:spatial_blending}.
    \item $\alpha_{p_a},\ \alpha_{p_{a,u}}$: Opacities of parent $p_a$ and its $u$th child before blending.
    \item $\hat{\alpha}_{p_a},\ \hat{\alpha}_{p_{a,u}}$: Rendering opacities of parent $p_a$ and its $u$th child after blending
in Eq.~\eqref{eq:spatial_blending}.
\end{itemize}

\item \textbf{Temporal sampling and relocation.}
\begin{itemize}
    \item $t_a,\ t_b$: Timestamps of two consecutive training frames, with $t_a<t_b$.
    \item $\mathbf g_i$: Attributes of a selected dynamic Gaussian $i$ (\cref{sec:supp_tlod_select,sec:supp_tlod_reloc}).
    \item $d_i$: Relocation direction of a selected Gaussian $i$, $d_i\in\{+1,-1\}$, forward for a vanishing Gaussian and backward for an appearing one.
    \item $R$: Temporal relocator, an MLP shared by all selected dynamic Gaussians. It predicts the displacement of Gaussian $i$ from $t_a$ to $t_b$ as $R(\mathbf g_i,d_i)$ regardless of $d_i$, and is trained on displacements fitted to dense correspondences between the training frames (\cref{sec:supp_tlod_reloc}).
    \item $\hat{\mathbf v}_i^{ab}$: Velocity of Gaussian $i$ over $(t_a,t_b)$, $\hat{\mathbf v}_i^{ab}=R(\mathbf g_i,d_i)/(t_b-t_a)$ (\cref{sec:temporal_lod}).
    \item $\widetilde{\bm{\mu}}_{x,i}(t),\
    \widetilde{\bm{\mu}}_{x,j}(t)$: Centers after relocation to
    $t\in(t_a,t_b)$. A vanishing Gaussian $i$ moves forward from
    $\bm{\mu}_{x,i}(t_a)$ by $+\hat{\mathbf v}_i^{ab}(t-t_a)$.
    An appearing Gaussian $j$ moves backward from
    $\bm{\mu}_{x,j}(t_b)$ by $-\hat{\mathbf v}_j^{ab}(t_b-t)$
    (Eq.~\eqref{eq:temporal_transport}).
    \item $h_{ab}(t)$: Opacity hand-over weight for appearing Gaussians.
    It increases from zero to one over a window of one captured frame centered
    at $(t_a+t_b)/2$. Vanishing Gaussians receive the complementary weight
    $1-h_{ab}(t)$ (\cref{sec:supp_tlod_handover}).
\end{itemize}

\end{itemize}

\section{Project Page}
\label{sec:supp_demo_video}
Video comparisons, interactive demonstrations of spatial and temporal LoD control, and quantitative results are available on our \href{https://cmlab-korea.github.io/STLoD-GS/}{project page}. The five main sections are described below.

\begin{enumerate}
    \item \textbf{Overview.} A short video introduces spatio-temporal
    level of detail (LoD) and shows how STLoD-GS generates finer detail
    at test time from a compact 4D Gaussian model.

    \item \textbf{Demo Videos.} Side-by-side videos compare STLoD-GS
    with baselines during continuous zoom-in and slow motion. For each
    scene, the $s$ and $t$ labels give the spatial and temporal scales
    at training and test time.

    \item \textbf{Method.} Select a panel in the paper figures
    to follow the construction of the hybrid 4D Gaussian model and
    the spatial and temporal branches of test-time densification.

    \item \textbf{Test-Time LoD Control.} Move the camera closer to see
    selected static Gaussians split into finer children. Scrub between
    training frames to see how dynamic Gaussians are relocated and
    how their opacities change during the hand-over.

    \item \textbf{Results.} Browse quantitative comparisons for joint
    spatio-temporal LoD, spatial-only LoD, temporal-only LoD, and
    rendering beyond the captured resolution.
\end{enumerate}

\section{Implementation Details}
\label{sec:supp_impl}
%
\subsection{\texorpdfstring{Hybrid Base and Initialization}{Hybrid Base and Initialization}}
\label{sec:supp_impl_base}
The explicit and implicit branches follow FreeTimeGS~\cite{wang2025freetimegs} and Scaffold-GS~\cite{lu2024scaffold}, respectively, and both are rendered in a single gsplat~\cite{ye2025gsplat} pass. FreeTimeGS is our reproduction, and we confirmed that it reproduces the results reported on the DyNeRF dataset~\cite{li2022neural}. The same reproduction serves as the explicit branch of \ours{} and as the FreeTimeGS baseline in all experiments. For a fair comparison, the storage budget of the base model (\cref{sec:supp_budget}) is set to the storage of FreeTimeGS, and to $1.5\times$ on DyNeRF. The initial points are triangulated from dense correspondences~\cite{edstedt2024roma} between the training cameras only, so the held-out test camera is never used for initialization. \ours{} is composited over the mean color of the training images in both training and rendering, which avoids dark artifacts in regions that no training camera sees.

\subsection{\texorpdfstring{Test-Time Densification Modules}{Test-Time Densification Modules}}
\label{sec:supp_impl_ttd}
The child generator $G$ and the temporal relocator $R$ are lightweight MLPs, each shared by all Gaussians it processes. Their architecture and hyperparameters are identical in every scene, and only their weights are trained per scene on the frozen base model using the training cameras and observed frames (\cref{sec:supp_spatial_ttd,sec:supp_temporal_lod}). At test time, both read only the stored model, and no external input such as dense correspondences is used. Together, they add 0.86\,MB to the model in half precision. \cref{table:supp_mlp} summarizes the two networks.

\begin{table}[t]
\centering
\scriptsize
\setlength{\tabcolsep}{3pt}
\renewcommand{\arraystretch}{1.1}
\begin{tabular}{@{}l >{\raggedright\arraybackslash}p{0.37\columnwidth} >{\raggedright\arraybackslash}p{0.37\columnwidth}@{}}
\toprule
 & Child generator $G$ & Temporal relocator $R$ \\
\midrule
Applied to & Static implicit Gaussians in magnified views & Selected dynamic Gaussians at unobserved times \\
Input & 158-d parent attributes, anchor feature, and encodings of siblings and neighbors (\cref{sec:supp_descriptor}) & 25-d stored attributes (\cref{sec:supp_tlod_reloc}) \\
Network & 3-layer MLP, width 384, ReLU, with a split head of width 32 & 4-layer MLP, width 256, SiLU \\
Output & $q_{p_a}$, $\beta_{p_a}$, and two children & Displacement over the interval \\
Supervision & Training frames via $2\times$ rendering and downsampling, and transferred labels (\cref{sec:supp_label_transfer}) & 3D displacements from dense correspondences (\cref{sec:supp_tlod_reloc}) \\
Loss & L1, D-SSIM, LPIPS, consistency, BCE & Weighted Huber \\
Optimization & Adam, 16K steps & Adam, 4K steps \\
Parameters & 225K (0.45\,MB) & 205K (0.41\,MB) \\
\bottomrule
\end{tabular}
\caption{\textbf{Test-time densification modules.} Both are trained per scene on the frozen base model with the same configuration in every scene. Sizes are in half precision.}
\label{table:supp_mlp}
\end{table}

\subsection{\texorpdfstring{Comparison Methods}{Comparison Methods}}
\label{sec:supp_impl_baselines}
All comparison methods are trained with their official code, default configurations, and official initialization, except FreeTimeGS, for which we use the reproduction in \cref{sec:supp_impl_base}. They are trained on the same training cameras and observed frames as \ours{} and evaluated on the same held-out camera. The storage of every method is measured in half precision.

\noindent\textbf{4DGS methods.} The implicit methods, 4DGS~\cite{wu20244d}, MoDec-GS~\cite{kwak2025modec}, LocalDyGS~\cite{wu2025localdygs}, and MoRel~\cite{kwak2026morel}, and the explicit methods, STG~\cite{li2024spacetime}, Ex4DGS~\cite{lee2024ex4dgs}, and FreeTimeGS, render a magnified view directly at the target resolution and an unobserved frame by querying their temporal representation at the requested time. ClipGStream~\cite{liang2026clipgstream}, compared for temporal LoD, is likewise trained on the observed frames only and rendered at the unobserved ones (\cref{sec:supp_clipgstream}).

\noindent\textbf{Store-and-Select.} Octree-GS~\cite{ren2024octree} and CLoD-GS~\cite{cheng2026clodgs} model static scenes and support spatial LoD only. We therefore train one model per frame on each 10-frame window of \cref{table:spatial}, and the reported storage is the sum over the frames.

\noindent\textbf{Render-then-Enhance.} FreeTimeGS and MoRel~\cite{kwak2026morel} render the test view at the observed resolution, and a $4\times$ SR model upsamples the result. All SR models use their official pretrained weights without fine-tuning. SwinIR~\cite{liang2021swinir} processes each frame independently. BasicVSR++~\cite{chan2022basicvsr++} is modified into a pseudo-online form that observes only one future frame, following the real-time constraint of novel view synthesis. TMP~\cite{zhang2024tmp} is an online model that uses only the current and past frames, and it is warmed up on the 10 preceding frames rendered by the same model. The reported storage is that of the base model plus the SR weights.

\subsection{\texorpdfstring{Training and Rendering Time}{Training and Rendering Time}}
\label{sec:supp_impl_time}
\cref{table:supp_time} reports the quality, the training time, and the rendering speed of \ours{} and the compared methods on the four scenes of SelfCap. Including all training stages for TTD, such as the auxiliary model for label transfer, the training time of \ours{} is comparable to the average of the implicit and explicit methods. Without magnification ($\times1$), \ours{} renders faster than all implicit methods and than all explicit methods except FreeTimeGS. The speed decreases under spatio-temporal magnification. Part of the decrease comes from the MLP inference for TTD, and part comes from the larger number of Gaussians in the view frustum, since the generated children and the relocated Gaussians are added to the base model. This cost is reasonable given the state-of-the-art quality of \ours{} under spatio-temporal LoD. \ours{} still renders in real time at 48\,FPS, and it is both faster and better in quality than FreeTimeGS and MoRel combined with per-frame (SwinIR) or pseudo-online (BasicVSR++) video super-resolution.

\begin{table*}[t]
\centering
\scriptsize
\setlength{\tabcolsep}{3.2pt}
\resizebox{\textwidth}{!}{
\begin{tabular}{ll cccc c ccc}
\toprule
 & & \multicolumn{4}{c}{Quality, \scen{4}{2}} & Training & \multicolumn{3}{c}{Rendering (FPS)} \\
\cmidrule(lr){3-6}\cmidrule(lr){8-10}
 & & & & & & & $\times1$ & Spatial only ($\times4$) & Spatio-temporal ($\times4$, $\times2$) \\
 & Method & PSNR$\uparrow$ & SSIM$\uparrow$ & LPIPS$\downarrow$ & tLP$\downarrow$ & (min) & \scen[\tfrac{1}{4}][\tfrac{1}{2}]{4}{2} & \scen[1][\tfrac{1}{2}]{4}{2} & \scen{4}{2} \\
\midrule
\multirow{7}{*}{(a)} & 4DGS~\cite{wu20244d}\,\venue{CVPR'24} & 22.17 & .828 & .309 & .0468 & 56.9 & 74 & 77 & 77 \\
 & MoDec-GS~\cite{kwak2025modec}\,\venue{CVPR'25} & 21.13 & .821 & .350 & .0570 & 106.4 & 48 & 48 & 48 \\
 & LocalDyGS~\cite{wu2025localdygs}\,\venue{ICCV'25} & 21.93 & .825 & .300 & .0399 & 64.2 & 175 & 237 & 240 \\
 & MoRel~\cite{kwak2026morel}\,\venue{CVPR'26} & 22.56 & .824 & .330 & .0563 & 235.0 & 65 & 68 & 67 \\
 & \quad + SwinIR~\cite{liang2021swinir}\,\venue{ICCVW'21} & 22.77 & .831 & .304 & .0543 & 235.0 & -- & 5 & 5 \\
 & \quad + BasicVSR++~\cite{chan2022basicvsr++}\,\venue{CVPR'22} & 22.77 & .831 & .295 & .0548 & 235.0 & -- & 4 & 4 \\
 & \quad + TMP~\cite{zhang2024tmp}\,\venue{TIP'24} & 22.29 & .805 & .319 & .0546 & 235.0 & -- & 45 & 45 \\
\midrule
\multirow{6}{*}{(b)} & STG~\cite{li2024spacetime}\,\venue{CVPR'24} & 23.27 & .836 & .277 & .0416 & 172.5 & 270 & 260 & 263 \\
 & Ex4DGS~\cite{lee2024ex4dgs}\,\venue{NeurIPS'24} & 18.45 & .775 & .472 & .0442 & 75.6 & 142 & 168 & 171 \\
 & FreeTimeGS~\cite{wang2025freetimegs}\,\venue{CVPR'25} & 23.42 & .839 & .281 & .0334 & 12.8 & 658 & 716 & 720 \\
 & \quad + SwinIR~\cite{liang2021swinir}\,\venue{ICCVW'21} & 23.64 & .845 & .253 & .0288 & 12.8 & -- & 5 & 5 \\
 & \quad + BasicVSR++~\cite{chan2022basicvsr++}\,\venue{CVPR'22} & \second{23.69} & .846 & .248 & .0301 & 12.8 & -- & 4 & 4 \\
 & \quad + TMP~\cite{zhang2024tmp}\,\venue{TIP'24} & 22.93 & .820 & .275 & .0300 & 12.8 & -- & 131 & 132 \\
\midrule
\multirow{2}{*}{(c)} & \ours{} w/o TTD & 23.58 & \best{.849} & \second{.246} & \best{.0276} & 26.1 & 311 & 390 & 392 \\
 & \ours{} & \best{23.87} & \second{.847} & \best{.236} & \second{.0280} & 101.7 & 291 & 62 & 48 \\
\bottomrule
\end{tabular}}
\vspace{-2mm}
\caption{\textbf{Quality, training time, and rendering speed} on SelfCap under \scen{4}{2} for (a) implicit, (b) explicit, and (c) hybrid 4DGS. Quality and rendering speed are averaged over the four scenes of SelfCap, and training time and rendering speed are measured on a single RTX 4090. SwinIR, BasicVSR++, and TMP upsample the renders of MoRel and FreeTimeGS by $4\times$.}
\label{table:supp_time}
\vspace{-3mm}
\end{table*}

\section{\texorpdfstring{Detailed Method Descriptions}{Detailed Method Descriptions}}
\label{sec:supp_method}

\subsection{\texorpdfstring{Hybrid 4DGS Representation}{Hybrid 4DGS Representation}}
\label{sec:supp_hybrid representation}

\subsubsection{\texorpdfstring{Region Partition}{Region Partition}}
\label{sec:supp_region_partition}
We label the initial points once before training and correct the static set once after a short warm-up, using only the training cameras and no pretrained segmentation or motion model.

\noindent\textbf{Background model.} For each training camera $c$, we take the per-pixel temporal median~\cite{laugraud2015simple} of the training frames sampled at a fixed interval, at half the training resolution, as a background image $\bar I_c$. Since moving content covers a pixel only in a minority of frames, $\bar I_c$ approximates the empty scene.

\noindent\textbf{Dynamic evidence.} Each initial point $i$ carries the time $t_i$ of the frame from which it is triangulated, which becomes the reference time $\mu_{t,i}$ if the point initializes a dynamic Gaussian. We project the point into each training camera $c$ in which it is visible and compare the observed color at its pixel with $\bar I_c$~\cite{cucchiara2003detecting}. The instantaneous residual $r_{ic}=\max_{\mathrm{RGB}}|I_c(t_i)-\bar I_c|$ is the difference at $t_i$, and the temporal residual $e_{ic}$ is the $0.9$-quantile of $\max_{\mathrm{RGB}}|I_c(t')-\bar I_c|$ over the background frames at times $t'$, which catches content that matches the background at $t_i$ but occupies or vacates the pixel at other times. The evidence $\gamma_i=\operatorname{median}_c\max(r_{ic},e_{ic})$ takes the median over the cameras to suppress occluders passing in front of a static point. A point is labeled dynamic if it is visible in at least three training cameras and $\gamma_i>0.1$, and the rest form the static branch. We keep the threshold low, since labeling static content as dynamic is the cheaper error. Dynamic Gaussians can represent static content, whereas anchors cannot move.

\noindent\textbf{Warm-up correction.} A slow mover that stays at a pixel for most of the clip enters $\bar I_c$ and leaves small residuals. After a warm-up of $5\%$ of the training iterations, we therefore re-examine every static point with the current hybrid model using two tests. (i) \textit{Lifetime coverage.} We render at $t_i$ how long the Gaussians drawing the point's pixel stay visible, measured by the fraction of the clip in which their temporal opacity weight $\omega$ in Eq.~\eqref{eq:ftgs} is at least $1/2$, where a static Gaussian covers the whole clip. We take the median over the training cameras, and a point with coverage below $1/2$ is drawn mostly by short-lived Gaussians and fails. (ii) \textit{Presence.} Over frames sampled across the clip, we check with the rendered depth, opacity, and color whether the surface observed at $t_i$ stays at the point's pixel, skipping frames in which the pixel is occluded. A frame counts as vacated if the depth increases beyond a tolerance, the rendered opacity falls below $1/2$, or the color differs by more than $0.1$. A point vacated in more than $10\%$ of the unoccluded frames (median over the cameras) fails. Static points that fail either test move to the dynamic branch and initialize explicit 4D Gaussians, and an anchor is removed when at least half of its points have moved. The correction is one-directional, so dynamic points are never moved back.

\subsubsection{\texorpdfstring{Storage Budget}{Storage Budget}}
\label{sec:supp_budget}
The storage of \ours{} is controlled by two hyperparameters, the number of dynamic Gaussians $N$ and the maximum number of static anchors $M$, which can be set independently to balance storage against quality. When the warm-up correction moves points to the dynamic branch, $M$ is reduced accordingly so that the budget is kept. For a fair comparison in \cref{table:main_st}, we set the storage budget and $N$ from FreeTimeGS, and $M$ follows from the remaining budget. The child generator and the temporal relocator are shared by all Gaussians of a scene and add a fixed size independent of $N$ and $M$ (\cref{table:supp_mlp}).

\subsection{\texorpdfstring{Spatial LoD: Test-Time Densification}{Spatial LoD: Test-Time Densification}}
\label{sec:supp_spatial_ttd}
At test time, spatial TTD runs per view on the static branch. For each static Gaussian decoded from the anchors, we compute its magnification $m_{\mathcal G}$ (Eq.~\eqref{eq:magnification}) and the blending weight of each level. Below the first level, the base model is rendered unchanged. Otherwise, the candidate parents of level $1$ are passed to $G$, which predicts their split probabilities, retention weights, and two children each. Parents with $q_{p_a}>\tau^*$ are blended with their children by Eq.~\eqref{eq:spatial_blending}, and the other parents are kept as they are. At higher magnification, the children of level $1$ become the parents of level $2$, and the same $G$ is applied again. The children are discarded after the view is rendered.

\subsubsection{\texorpdfstring{Candidate Parents and Generator Inputs}{Candidate Parents and Generator Inputs}}
\label{sec:supp_descriptor}
\noindent\textbf{Candidate parents.} A static Gaussian becomes a candidate parent at level $\ell$ if its opacity exceeds $0.02$ and its largest projected scale at that level spans at least one pixel.

\noindent\textbf{Parent attributes.} The input of $G$ is expressed relative to the parent, and neither world position nor time enters the network, so that one rule for splitting a Gaussian transfers across regions and levels. The parent attributes $\mathbf g_{p_a}$ are given in a canonical parent frame whose axes are sorted by scale and whose signs are fixed by a world reference vector. They include the color contrast against the neighboring anchors normalized by the local color variation, the local texture strength, luminance, opacity, the scale-normalized shape, the parent footprint and the local anchor spacing in $\log_2$ pixels at the target level, and the view direction in the parent frame. The anchor feature $\mathbf f_a$ enters through a learned linear projection.

\noindent\textbf{Neighborhood descriptor.} The descriptor $\mathbf c_{p_a}$ encodes two point sets with a shared encoder that applies an MLP to each point and aggregates the outputs with masked mean and max pooling. One set is the other Gaussians decoded from the same anchor, or the other children of the same parent for $\ell\ge2$, with their relative positions, relative colors, opacities, and size ratios. The other is the eight nearest anchors with their relative positions, relative colors, mean opacities, and visibility.

\subsubsection{\texorpdfstring{Densification Label Transfer}{Densification Label Transfer}}
\label{sec:supp_label_transfer}
\noindent\textbf{Auxiliary model.} To identify which coarse Gaussians to label for splitting, we train an auxiliary model with the same architecture as the hybrid model. We progressively increase the resolution from one quarter to one half of the training resolution and then to the full training resolution. We compare the last two stages to identify where the model uses additional neural Gaussians at the finer resolution. These Gaussians can come from newly added anchors or become active at existing anchors. Across scenes, the number of new anchors ranges from \(0.3\%\) to \(12\%\) of the coarse anchor count. In most scenes, refinement occurs primarily through additional neural Gaussians becoming active at existing anchors.

\noindent\textbf{Labels.} A coarse parent is a neural Gaussian rendered by the coarse model. We mark it as refined in a view if either of two conditions holds. First, the fine model renders a Gaussian from a newly added anchor whose growth record links that anchor to the coarse parent. Second, a neural Gaussian at an existing anchor becomes active in the fine model in that view. We assign each such Gaussian to the nearest active coarse Gaussian at the same anchor using the Mahalanobis distance in each candidate's local frame, and mark the matched parent as refined. A coarse parent receives label~$1$ if it is marked as refined in at least one selected view. It receives label~$0$ if it is rendered in at least one selected view but is never marked as refined. Parents that are never rendered in the selected views remain unlabeled.

\noindent\textbf{Transfer and training.} Each static Gaussian of the frozen model takes the label of the nearest coarse Gaussian within one voxel, and Gaussians without a labeled match are excluded from the split loss. We denote the share of label $1$ by $\eta$. The split head is trained with a class-balanced binary cross-entropy on these labels, and the children are trained to reproduce the training frames (\cref{sec:supp_impl_ttd}).

\subsubsection{\texorpdfstring{Split Threshold Calibration}{Split Threshold Calibration}}
\label{sec:supp_tcal}
The split threshold $\tau^*$ is set per scene from the training views only, in two steps. Neither step reads the held-out camera or any image above the training resolution.

\noindent\textbf{Candidate thresholds.} We render the frozen model with $G$ at $2\times$ magnification on every other training camera and every 60th training frame, and record for every level-$1$ candidate parent its split probability averaged over these views. The candidate thresholds $\tau(d)$ are the $(1-\eta/d)$-quantiles of these probabilities for $d\in\{1,1.25,1.5,2,3,4,6\}$, so a larger $d$ splits fewer parents, and $d=1$ matches the split ratio on the training views to the label ratio.

\noindent\textbf{Training-view check.} On all training cameras and every 10th training frame, we render at $2\times$, downsample the result to the training resolution, and compare it with the observed training image. We take the smallest $d$ whose PSNR drop relative to the rendering without spatial TTD is at most $0.05$\,dB, or $d=6$ if none qualifies, and set $\tau^*=\tau(d)$. In \cref{table:main_st}, $d=1$ on all scenes except NVIDIA.

\subsubsection{\texorpdfstring{Reference Scale and Level Blending}{Reference Scale and Level Blending}}
\label{sec:supp_blend}
\noindent\textbf{Reference scale.} The training reference scale $\rho_{\mathcal G}^{\mathrm{train}}$ is the projection scale $f/z_{\mathcal G}$ of the same Gaussian in a reference camera at the training resolution. In all quantitative evaluations, a camera is magnified by scaling its intrinsics at an unchanged pose, so the reference is the same camera at the training resolution and $m_{\mathcal G}$ equals the magnification factor for every Gaussian. For each free-viewpoint camera path shown on our \href{https://cmlab-korea.github.io/STLoD-GS/\#demos}{project page}, the reference is the first pose of the path, and $m_{\mathcal G}$ varies with depth as the camera moves.

\noindent\textbf{Level blending.} The weight $w_\ell$ of level $\ell$ is a smoothstep in $\log_2 m_{p_a}$ that is zero below $m_{p_a}=2^{\ell-0.75}$ and one above $m_{p_a}=2^{\ell-0.15}$, so the children of level $1$ fade in as the view approaches $2\times$ and those of level $2$ as it approaches $4\times$. Below the first transition, the rendering is identical to that of the frozen base model. The output of $G$ for $\beta_{p_a}$ is initialized to $\sigma(-3)\approx0.05$, so a selected parent is mostly replaced by its children unless $G$ learns to retain it.

\subsection{\texorpdfstring{Temporal LoD: Test-Time Relocation}{Temporal LoD: Test-Time Relocation}}
\label{sec:supp_temporal_lod}
Temporal TTD runs only when the requested time $t$ falls strictly between two consecutive training frames $t_a<t_b$, and the dynamic Gaussians are rendered unchanged at the training frames. For the interval, we select the vanishing and appearing Gaussians, predict their displacements over the interval with $R$, and move them to $t$ by Eq.~\eqref{eq:temporal_transport}. Their opacities are then handed over around the middle of the interval, while the unselected Gaussians follow their stored trajectories. Since the selection and the predictions depend only on the interval, they are computed once per interval.

\subsubsection{\texorpdfstring{Gaussian Selection}{Gaussian Selection}}
\label{sec:supp_tlod_select}
\noindent\textbf{Selection groups.} We select the dynamic Gaussians that their stored trajectories cannot carry across the interval, in three groups. (i) Short-lived Gaussians, whose temporal full width at half maximum, $2\sqrt{2\ln2}\,\sigma_i$, is shorter than the interval, are always selected. (ii) Medium-lived Gaussians, whose full width is shorter than $1.5$ intervals, are selected when their displacement over the interval projects to more than $4$ pixels (median over the training cameras). Both groups are restricted to Gaussians whose temporal center lies within half an interval of $(t_a,t_b)$. (iii) Long-lived Gaussians are selected when their temporal opacity crosses $25\%$ of its peak inside the interval and they pass the same motion test.

\noindent\textbf{Direction.} A selected Gaussian is vanishing if $\omega_i(t_b)<\omega_i(t_a)$ and appearing otherwise. The displacement in the motion test is the one predicted by $R$, so the selection reads only the stored model and the camera calibration.

\subsubsection{\texorpdfstring{Relocator Training with Dense Correspondences}{Relocator Training with Dense Correspondences}}
\label{sec:supp_tlod_reloc}
\noindent\textbf{Targets.} For each selected Gaussian and interval, we project its center at the anchoring endpoint into every training camera in which it is visible, sample the dense correspondences~\cite{edstedt2024roma} between the two endpoint frames at the projections, and estimate the 3D displacement that minimizes the multi-view reprojection error with two damped Gauss--Newton iterations. Each correspondence is weighted by its matching certainty and its forward-backward consistency, and correspondences with large residuals are rejected after the first iteration. A Gaussian supported by fewer than two cameras receives zero weight, and the weight of the others decreases with their remaining reprojection error.

\noindent\textbf{Input and output.} The input is a 25-dimensional vector of the stored attributes of the Gaussian, namely the normalized center at the anchoring endpoint, the stored velocity over the interval, the relocation direction, the temporal center and lifetime relative to the interval, the peak opacity and the temporal opacities at $t_a$ and $t_b$, the log-scale, rotation, base color, and the selection group. The output is the displacement over the interval. The correspondences are read only to build the targets, and the network and its training are described in \cref{sec:supp_impl_ttd}.

\subsubsection{\texorpdfstring{Opacity Hand-over}{Opacity Hand-over}}
\label{sec:supp_tlod_handover}
\noindent\textbf{Hand-over weight.} The vanishing set keeps its opacity at $t_a$ scaled by $1-h_{ab}(t)$, and the appearing set keeps its opacity at $t_b$ scaled by $h_{ab}(t)$. The weight $h_{ab}(t)$ rises linearly from zero to one over a window of one captured frame centered at $(t_a+t_b)/2$, so the two sets are never both fully visible and neither disappears before the other takes over.

\noindent\textbf{Opacity gain.} Since the two sets need not have the same total opacity, the short- and medium-lived groups are rescaled by a common gain, clamped to $[0.5,2]$, so that their total opacity follows the linear interpolation of their totals at $t_a$ and $t_b$.

\noindent\textbf{Continuity at training frames.} Since the relocation runs only strictly between two training frames, the rendering at the training frames is that of the base model. Within one captured frame of each training frame, the opacities of the selected Gaussians are blended toward the stored opacities at the requested time, so the rendering changes continuously as $t$ approaches a training frame.

\section{Dataset Specifications}
\label{sec:supp_datasets}

\subsection{Custom Multi-view Dataset}
\label{sec:supp_custom}
Public multi-view video datasets are captured at moderate resolution and contain few regions with fine texture, which leaves little room to evaluate spatial magnification. As a reference, we therefore additionally consider four custom scenes, Baseball, Broom, Cart, and Discussion, which combine moving people or objects with static regions rich in high-frequency detail. All participants consented to the capture and to the use of the data for research.

\subsection{Dataset Summary}
\label{sec:supp_dataset_specs}
\cref{table:supp_datasets} lists the capture specifications of all datasets. The scenes are Corgi, Dance, Hair, and Yoga on SelfCap, Coffee Martini, Cook Spinach, Cut Roasted Beef, Flame Salmon, Flame Steak, and Sear Steak on DyNeRF, Balloon1, Balloon2, Dynamic Face, Jumping, Playground, Skating, Truck, and Umbrella on NVIDIA, GZ and DG on VRU, and Baseball, Broom, Cart, and Discussion on the custom dataset. For every scene, one camera is held out as the test view, camera 0 on DyNeRF and VRU, camera 11 on SelfCap, and a fixed camera per scene on NVIDIA and the custom dataset. On VRU, the other official test cameras are not used at all. SelfCap is captured at 60\,fps, and we keep every second frame. In the main experiments, every method observes every second frame of the training cameras at one quarter of the original resolution and is evaluated at the original resolution.

\begin{table}[t]
\centering
\scriptsize
\setlength{\tabcolsep}{3.5pt}
\begin{tabular}{l c c c c c}
\toprule
Dataset & Scenes & Cameras & Resolution & FPS & Frames \\
\midrule
SelfCap~\cite{wang2025freetimegs} & 4 & 23 + 1 & $3840\times2160$ & 30 & 600 \\
DyNeRF~\cite{li2022neural} & 6 & 20 + 1$^{\dagger}$ & $2704\times2028$ & 30 & 300 \\
NVIDIA~\cite{yoon2020novel} & 8 & 11 + 1 & $1920\times1008^{\ddagger}$ & 30 & 96--204 \\
VRU~\cite{wu2025swift4d} & 2 & 30 + 1 & $1920\times1080$ & 25 & 250 \\
Custom & 4 & 23 + 1$^{\S}$ & $3840\times2160$ & 30 & 600 \\
\bottomrule
\end{tabular}
\caption{\textbf{Dataset specifications.} Cameras are given as training + test, and frames are counted per camera. $^{\dagger}$Up to three cameras are missing in some scenes. $^{\ddagger}$$1920\times1000$ on Dynamic Face and $1920\times920$ on Playground. $^{\S}$$22+1$ on Baseball and Broom.}
\label{table:supp_datasets}
\end{table}

\section{Further Results}
\label{sec:supp_further}

\begin{figure*}[p]
\centering
\setlength{\tabcolsep}{0pt}
\renewcommand{\arraystretch}{0}
\newlength{\qw}\setlength{\qw}{\dimexpr(\linewidth-20pt)/8\relax}
\newlength{\qh}\setlength{\qh}{\dimexpr(\linewidth-20pt)*398/3198\relax}
\begin{tabular}{@{}c@{\hspace{2pt}}c@{}}
 & {\scriptsize\setlength{\tabcolsep}{0pt}\begin{tabular}{@{}cccccccc@{}}\makebox[\qw]{4DGS~\cite{wu20244d}} & \makebox[\qw]{STG~\cite{li2024spacetime}} & \makebox[\qw]{Ex4DGS~\cite{lee2024ex4dgs}} & \makebox[\qw]{MoDec-GS~\cite{kwak2025modec}} & \makebox[\qw]{FreeTimeGS~\cite{wang2025freetimegs}} & \makebox[\qw]{LocalDyGS~\cite{wu2025localdygs}} & \makebox[\qw]{MoRel~\cite{kwak2026morel}} & \makebox[\qw]{\textbf{\ours{} (Ours)}}\end{tabular}}\\[2pt]
\rotatebox{90}{\makebox[\qh]{\shortstack{\tiny Skating\\[1pt]\scalebox{0.72}{\scen[2][8]{2}{1}}}}} & \includegraphics[width=\dimexpr\linewidth-20pt\relax]{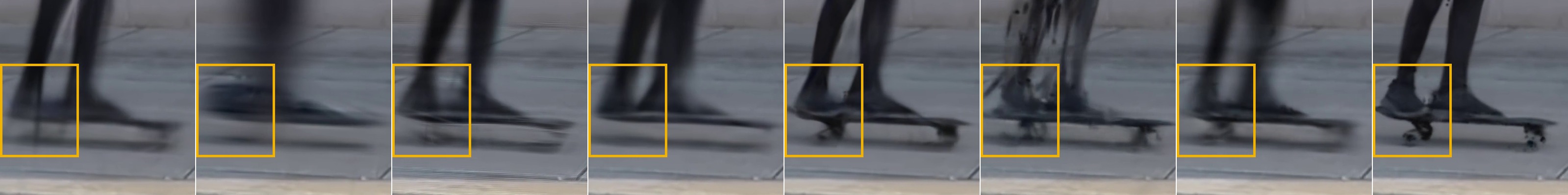}\\[1pt]
 & {\tiny\setlength{\tabcolsep}{0pt}\begin{tabular}{@{}cccccccc@{}}\makebox[\qw]{33.01\,/\,.085\,/\,21.9} & \makebox[\qw]{31.99\,/\,.093\,/\,20.4} & \makebox[\qw]{31.89\,/\,.109\,/\,50.3} & \makebox[\qw]{32.00\,/\,.084\,/\,34.9} & \makebox[\qw]{33.78\,/\,.081\,/\,32.7} & \makebox[\qw]{\second{33.98}\,/\,\second{.064}\,/\,82.9} & \makebox[\qw]{31.42\,/\,.080\,/\,116.0} & \makebox[\qw]{\best{34.05}\,/\,\best{.058}\,/\,52.1}\end{tabular}}\\[3pt]
\rotatebox{90}{\makebox[\qh]{\shortstack{\tiny Truck\\[1pt]\scalebox{0.72}{\scen[1.5][8]{2}{1}}}}} & \includegraphics[width=\dimexpr\linewidth-20pt\relax]{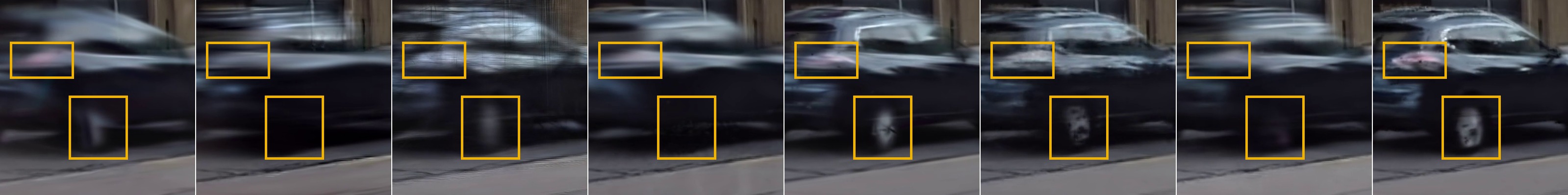}\\[1pt]
 & {\tiny\setlength{\tabcolsep}{0pt}\begin{tabular}{@{}cccccccc@{}}\makebox[\qw]{28.35\,/\,.112\,/\,26.4} & \makebox[\qw]{28.15\,/\,.113\,/\,43.5} & \makebox[\qw]{25.25\,/\,.190\,/\,121.8} & \makebox[\qw]{27.04\,/\,.102\,/\,37.5} & \makebox[\qw]{28.18\,/\,.097\,/\,67.6} & \makebox[\qw]{\second{28.78}\,/\,\second{.062}\,/\,97.3} & \makebox[\qw]{26.83\,/\,.099\,/\,192.6} & \makebox[\qw]{\best{28.92}\,/\,\best{.057}\,/\,67.6}\end{tabular}}\\[3pt]
\rotatebox{90}{\makebox[\qh]{\shortstack{\tiny Playground\\[1pt]\scalebox{0.72}{\scen[1][8]{2}{1}}}}} & \includegraphics[width=\dimexpr\linewidth-20pt\relax]{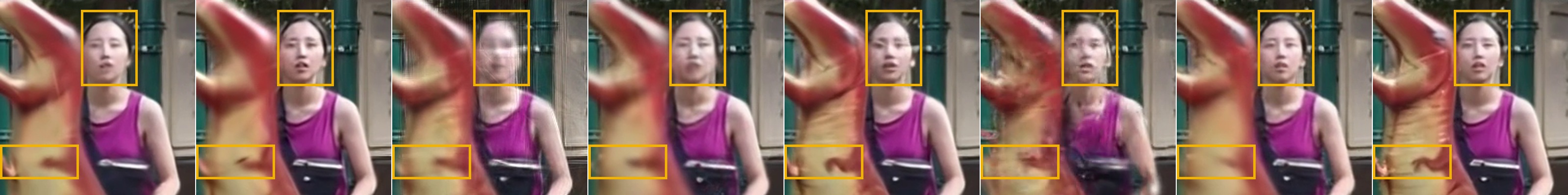}\\[1pt]
 & {\tiny\setlength{\tabcolsep}{0pt}\begin{tabular}{@{}cccccccc@{}}\makebox[\qw]{20.50\,/\,.158\,/\,31.6} & \makebox[\qw]{19.40\,/\,.145\,/\,72.4} & \makebox[\qw]{\second{20.86}\,/\,.186\,/\,129.5} & \makebox[\qw]{20.70\,/\,.127\,/\,45.0} & \makebox[\qw]{20.43\,/\,.176\,/\,66.4} & \makebox[\qw]{19.75\,/\,.132\,/\,95.5} & \makebox[\qw]{20.29\,/\,\second{.125}\,/\,231.2} & \makebox[\qw]{\best{21.46}\,/\,\best{.121}\,/\,66.4}\end{tabular}}\\[3pt]
\rotatebox{90}{\makebox[\qh]{\shortstack{\tiny Basketball\\[1pt]\scalebox{0.72}{\scen[1.25][8]{2}{1}}}}} & \includegraphics[width=\dimexpr\linewidth-20pt\relax]{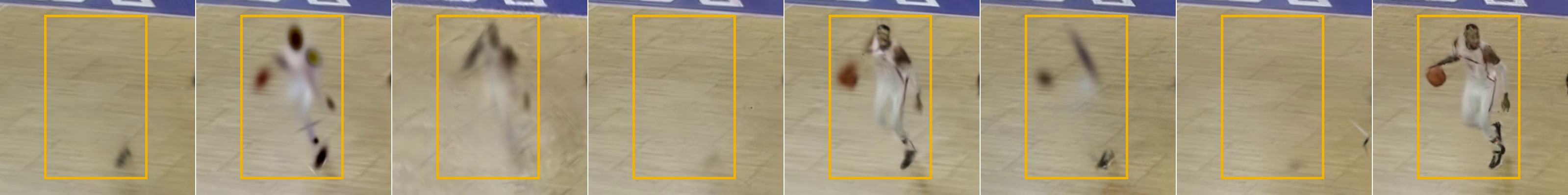}\\[1pt]
 & {\tiny\setlength{\tabcolsep}{0pt}\begin{tabular}{@{}cccccccc@{}}\makebox[\qw]{24.89\,/\,.146\,/\,35.2} & \makebox[\qw]{25.30\,/\,.136\,/\,54.7} & \makebox[\qw]{22.73\,/\,.265\,/\,229.2} & \makebox[\qw]{23.78\,/\,.147\,/\,31.0} & \makebox[\qw]{25.14\,/\,.139\,/\,38.4} & \makebox[\qw]{\second{25.64}\,/\,\second{.104}\,/\,57.0} & \makebox[\qw]{23.94\,/\,.126\,/\,87.3} & \makebox[\qw]{\best{26.12}\,/\,\best{.085}\,/\,82.2}\end{tabular}}\\[3pt]
\rotatebox{90}{\makebox[\qh]{\shortstack{\tiny Corgi\\[1pt]\scalebox{0.72}{\scen[\tfrac{1}{2}][8]{2}{1}}}}} & \includegraphics[width=\dimexpr\linewidth-20pt\relax]{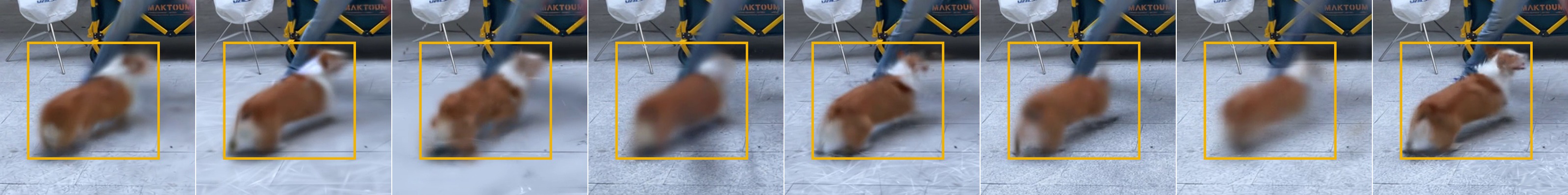}\\[1pt]
 & {\tiny\setlength{\tabcolsep}{0pt}\begin{tabular}{@{}cccccccc@{}}\makebox[\qw]{22.38\,/\,.346\,/\,50.1} & \makebox[\qw]{24.28\,/\,.403\,/\,144.1} & \makebox[\qw]{23.28\,/\,.421\,/\,161.6} & \makebox[\qw]{23.24\,/\,.284\,/\,40.7} & \makebox[\qw]{24.23\,/\,.380\,/\,117.7} & \makebox[\qw]{\second{24.67}\,/\,\best{.209}\,/\,115.0} & \makebox[\qw]{23.19\,/\,.293\,/\,111.9} & \makebox[\qw]{\best{25.33}\,/\,\second{.235}\,/\,117.7}\end{tabular}}\\[3pt]
\rotatebox{90}{\makebox[\qh]{\shortstack{\tiny Bike\\[1pt]\scalebox{0.72}{\scen[1.25][8]{2}{1}}}}} & \includegraphics[width=\dimexpr\linewidth-20pt\relax]{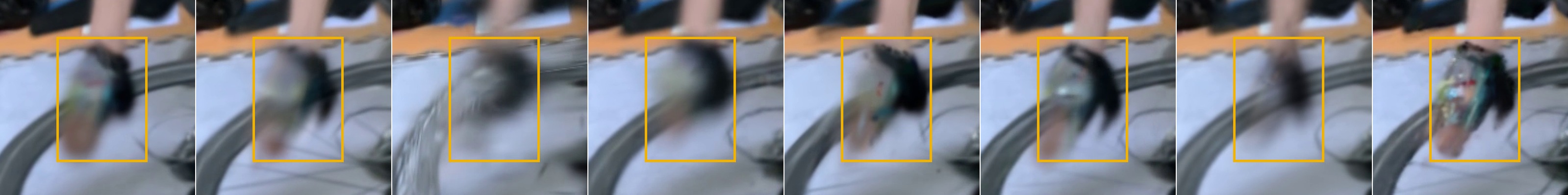}\\[1pt]
 & {\tiny\setlength{\tabcolsep}{0pt}\begin{tabular}{@{}cccccccc@{}}\makebox[\qw]{\second{27.54}\,/\,.087\,/\,31.1} & \makebox[\qw]{27.35\,/\,.133\,/\,100.8} & \makebox[\qw]{26.10\,/\,.156\,/\,93.4} & \makebox[\qw]{\best{27.73}\,/\,.075\,/\,35.0} & \makebox[\qw]{27.07\,/\,.123\,/\,107.8} & \makebox[\qw]{27.03\,/\,\second{.072}\,/\,112.0} & \makebox[\qw]{27.30\,/\,.082\,/\,83.9} & \makebox[\qw]{27.52\,/\,\best{.064}\,/\,107.8}\end{tabular}}\\[3pt]
\rotatebox{90}{\makebox[\qh]{\shortstack{\tiny Broom\\[1pt]\scalebox{0.72}{\scen[4]{2}{1}}}}} & \includegraphics[width=\dimexpr\linewidth-20pt\relax]{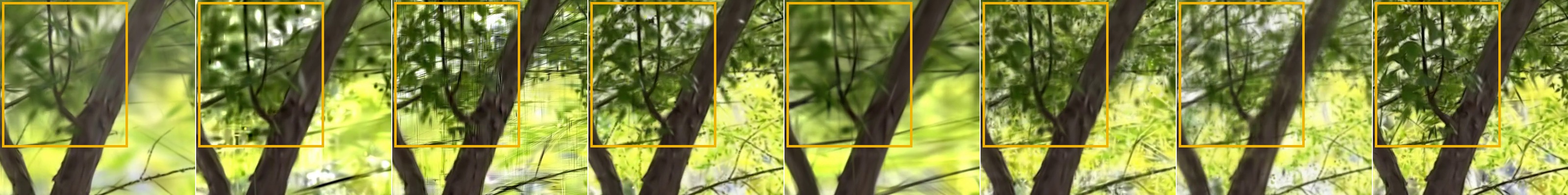}\\[1pt]
 & {\tiny\setlength{\tabcolsep}{0pt}\begin{tabular}{@{}cccccccc@{}}\makebox[\qw]{\second{21.82}\,/\,.275\,/\,53.4} & \makebox[\qw]{20.84\,/\,.352\,/\,144.5} & \makebox[\qw]{20.11\,/\,.320\,/\,838.6} & \makebox[\qw]{\best{21.84}\,/\,\second{.172}\,/\,51.2} & \makebox[\qw]{20.94\,/\,.364\,/\,76.8} & \makebox[\qw]{21.26\,/\,.176\,/\,130.9} & \makebox[\qw]{21.46\,/\,.306\,/\,317.9} & \makebox[\qw]{\best{21.84}\,/\,\best{.152}\,/\,101.2}\end{tabular}}\\[3pt]
\rotatebox{90}{\makebox[\qh]{\shortstack{\tiny Broom\\[1pt]\scalebox{0.72}{\scen[1.5][8]{2}{1}}}}} & \includegraphics[width=\dimexpr\linewidth-20pt\relax]{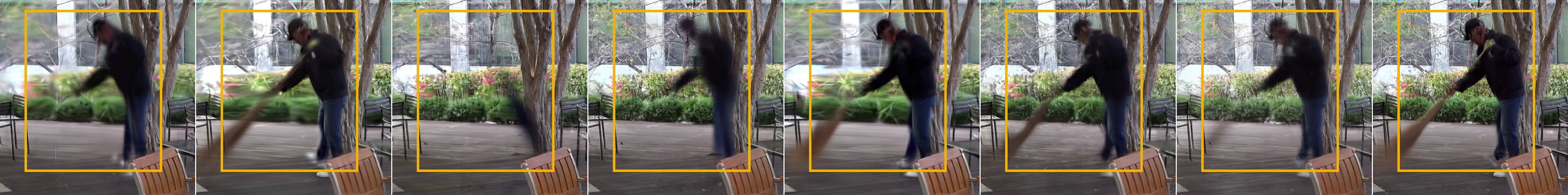}\\[1pt]
 & {\tiny\setlength{\tabcolsep}{0pt}\begin{tabular}{@{}cccccccc@{}}\makebox[\qw]{\second{21.82}\,/\,.275\,/\,53.4} & \makebox[\qw]{20.84\,/\,.352\,/\,144.5} & \makebox[\qw]{20.11\,/\,.320\,/\,838.6} & \makebox[\qw]{\best{21.84}\,/\,\second{.172}\,/\,51.2} & \makebox[\qw]{21.20\,/\,.355\,/\,101.2} & \makebox[\qw]{21.26\,/\,.176\,/\,130.9} & \makebox[\qw]{21.46\,/\,.306\,/\,317.9} & \makebox[\qw]{\best{21.84}\,/\,\best{.152}\,/\,101.2}\end{tabular}}\\[3pt]
\rotatebox{90}{\makebox[\qh]{\shortstack{\tiny Bartender\\[1pt]\scalebox{0.72}{\scen[1.5][8]{2}{1}}}}} & \includegraphics[width=\dimexpr\linewidth-20pt\relax]{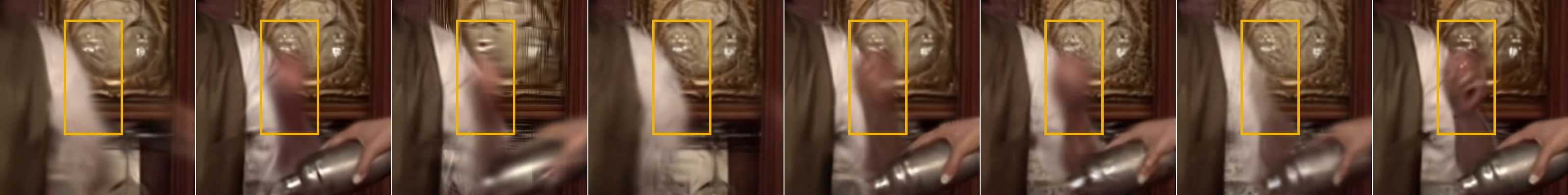}\\[1pt]
 & {\tiny\setlength{\tabcolsep}{0pt}\begin{tabular}{@{}cccccccc@{}}\makebox[\qw]{30.41\,/\,.084\,/\,25.6} & \makebox[\qw]{32.48\,/\,.054\,/\,59.0} & \makebox[\qw]{30.99\,/\,.096\,/\,91.2} & \makebox[\qw]{29.85\,/\,.073\,/\,28.3} & \makebox[\qw]{\second{33.33}\,/\,.055\,/\,43.0} & \makebox[\qw]{32.69\,/\,\second{.051}\,/\,55.7} & \makebox[\qw]{31.51\,/\,.060\,/\,78.7} & \makebox[\qw]{\best{33.69}\,/\,\best{.046}\,/\,42.9}\end{tabular}}\\[3pt]
\end{tabular}
\vspace{-2mm}
\caption{\textbf{Subjective quality comparison} on Skating, Truck, Playground, Basketball, Corgi, Bike, Broom, and Bartender. Numbers below each crop give the PSNR\,/\,LPIPS of each model over 60 frames of the held-out view at the observed resolution and its storage in MB. The corresponding video comparisons are available on our \href{https://cmlab-korea.github.io/STLoD-GS/\#demos}{project page}.}
\label{fig:supp_qual}
\end{figure*}

\subsection{Spatio-temporal LoD}
\label{sec:supp_main_detail}
\cref{table:supp_main_detail} details \cref{table:main_st} by evaluating the same models on all frames of the test view both at the observed resolution and at $4\times$ zoom. Without zoom, \ours{} and \ours{} w/o TTD coincide except on NVIDIA, since spatial TTD acts only on magnified views, and the remaining difference comes from temporal TTD on the unobserved frames. \ours{} obtains the best PSNR, SSIM, and LPIPS over all 24 scenes both without and with zoom, and the best tLP at $4\times$ zoom.

\begin{table*}[t]
\centering\scriptsize\setlength{\tabcolsep}{2.6pt}
\resizebox{\textwidth}{!}{
\begin{tabular}{lll cc cc cc cc cc cc}
\toprule
 & & & \multicolumn{2}{c}{SelfCap (4)} & \multicolumn{2}{c}{DyNeRF (6)} & \multicolumn{2}{c}{NVIDIA (8)} & \multicolumn{2}{c}{VRU (2)} & \multicolumn{2}{c}{Custom (4)} & \multicolumn{2}{c}{All (24)} \\
\cmidrule(lr){4-5} \cmidrule(lr){6-7} \cmidrule(lr){8-9} \cmidrule(lr){10-11} \cmidrule(lr){12-13} \cmidrule(lr){14-15}
 & Method & Zoom & Spatial & tLP$\downarrow$ & Spatial & tLP$\downarrow$ & Spatial & tLP$\downarrow$ & Spatial & tLP$\downarrow$ & Spatial & tLP$\downarrow$ & Spatial & tLP$\downarrow$ \\
\midrule
(a) & \multirow{2}{*}{4DGS~\cite{wu20244d}} & $1\times$ & 25.41/.874/.125 & -- & 31.82/.954/.045 & -- & 27.74/.897/.064 & -- & 25.65/.870/.120 & -- & 24.87/.831/.140 & -- & 27.72/.894/.087 & -- \\
 & & $4\times$ & 22.17/.828/.309 & .0468 & 28.08/.874/.241 & .0211 & 24.98/.758/.327 & .0334 & 24.89/.857/.333 & .0249 & 19.83/.629/.429 & .0141 & 24.42/.785/.320 & .0286 \\
\cmidrule(l){2-15}
 & \multirow{2}{*}{MoDec-GS~\cite{kwak2025modec}} & $1\times$ & 24.75/.879/.117 & -- & 27.70/.890/.170 & -- & 27.60/.900/.062 & -- & 24.56/.868/.120 & -- & 23.54/.848/.103 & -- & 26.22/.883/.110 & -- \\
 & & $4\times$ & 21.13/.821/.350 & .0570 & 24.85/.841/.333 & .0224 & 24.84/.759/.335 & .0397 & 24.71/.853/.322 & .0271 & 19.26/.633/.408 & .0146 & 23.28/.777/.348 & .0330 \\
\cmidrule(l){2-15}
 & \multirow{2}{*}{LocalDyGS~\cite{wu2025localdygs}} & $1\times$ & 25.00/\second{.890}/\second{.091} & -- & 32.65/.959/.042 & -- & 27.08/.886/.061 & -- & 25.55/.889/.072 & -- & 24.81/.841/\second{.094} & -- & 27.62/.897/.067 & -- \\
 & & $4\times$ & 21.93/.825/.300 & .0399 & 28.79/.875/.239 & \best{.0155} & 24.91/.752/.315 & .0542 & 25.64/.868/.270 & .0166 & 19.89/.627/.406 & .0105 & 24.61/.784/.305 & .0317 \\
\cmidrule(l){2-15}
 & \multirow{2}{*}{MoRel~\cite{kwak2026morel}} & $1\times$ & 25.28/.885/.115 & -- & 28.71/.946/.054 & -- & 27.08/.897/.062 & -- & 24.52/.882/.095 & -- & \second{24.95}/\second{.853}/.109 & -- & 26.62/.899/.079 & -- \\
 & & $4\times$ & 22.56/.824/.330 & .0563 & 27.13/.870/\best{.209} & .0208 & 24.76/.763/.320 & .0403 & 24.09/.865/.283 & .0252 & 20.07/.644/.411 & .0143 & 24.15/.789/.306 & .0325 \\
\midrule
(b) & \multirow{2}{*}{STG~\cite{li2024spacetime}} & $1\times$ & 25.41/.871/.143 & -- & 32.62/\second{.960}/.042 & -- & 26.80/.888/.073 & -- & 25.98/.885/.087 & -- & 24.21/.817/.153 & -- & 27.52/.891/.092 & -- \\
 & & $4\times$ & 23.27/.836/.277 & .0416 & 29.22/\best{.880}/.243 & .0209 & 24.53/.760/.330 & .0368 & 27.02/.874/.304 & .0169 & 19.67/.627/.417 & .0127 & 24.89/.790/.311 & .0280 \\
\cmidrule(l){2-15}
 & \multirow{2}{*}{Ex4DGS~\cite{lee2024ex4dgs}} & $1\times$ & 20.70/.797/.274 & -- & 31.84/.947/.063 & -- & 26.52/.850/.105 & -- & 23.20/.795/.197 & -- & 23.02/.766/.235 & -- & 26.02/.847/.152 & -- \\
 & & $4\times$ & 18.45/.775/.472 & .0442 & 27.30/.823/.283 & \second{.0182} & 22.59/.632/.415 & .0346 & 23.97/.820/.372 & .0115 & 18.25/.528/.471 & .0103 & 22.47/.702/.397 & .0261 \\
\cmidrule(l){2-15}
 & \multirow{2}{*}{FreeTimeGS~\cite{wang2025freetimegs}} & $1\times$ & \second{25.84}/.882/.129 & -- & \second{32.76}/\second{.960}/\second{.041} & -- & 28.16/\second{.906}/\second{.046} & -- & \second{26.68}/\second{.900}/\second{.058} & -- & 24.86/.830/.150 & -- & 28.25/\second{.902}/.077 & -- \\
 & & $4\times$ & 23.42/.839/.281 & .0334 & 28.92/.878/.244 & .0203 & \second{25.71}/\best{.772}/.290 & .0204 & 26.75/.885/.259 & .0058 & 19.89/.629/.433 & \second{.0100} & 25.25/\second{.795}/.298 & .0196 \\
\midrule
(c) & \multirow{2}{*}{\ours{} w/o TTD} & $1\times$ & \best{26.02}/\best{.904}/\best{.082} & -- & \best{33.45}/\best{.963}/\best{.036} & -- & \second{28.65}/\second{.906}/\best{.041} & -- & \best{27.74}/\best{.908}/\best{.039} & -- & \best{26.04}/\best{.867}/\best{.079} & -- & \second{28.90}/\best{.914}/\second{.053} & -- \\
 & & $4\times$ & \second{23.58}/\best{.849}/\second{.246} & \best{.0276} & \second{29.28}/\second{.879}/.233 & .0205 & 25.60/.768/\second{.287} & \second{.0201} & \best{28.81}/\best{.891}/\second{.256} & \best{.0048} & \second{20.58}/\best{.655}/\second{.390} & \best{.0099} & \second{25.61}/\best{.801}/\second{.281} & \second{.0185} \\
\cmidrule(l){2-15}
 & \multirow{2}{*}{\ours{} (Ours)} & $1\times$ & \best{26.02}/\best{.904}/\best{.082} & -- & \best{33.45}/\best{.963}/\best{.036} & -- & \best{28.82}/\best{.908}/\best{.041} & -- & \best{27.74}/\best{.908}/\best{.039} & -- & \best{26.04}/\best{.867}/\best{.079} & -- & \best{28.96}/\best{.914}/\best{.052} & -- \\
 & & $4\times$ & \best{23.87}/\second{.847}/\best{.236} & \second{.0280} & \best{29.35}/\best{.880}/\second{.219} & .0205 & \best{25.75}/\second{.771}/\best{.284} & \best{.0185} & \second{28.64}/\second{.888}/\best{.246} & \second{.0055} & \best{20.73}/\second{.654}/\best{.350} & .0101 & \best{25.74}/\best{.801}/\best{.268} & \best{.0181} \\
\bottomrule
\end{tabular}}
\vspace{-2mm}
\caption{\textbf{Spatio-temporal LoD without and with zoom} under \scen{4}{2}. The models of \cref{table:main_st} are evaluated on all frames of the test view at the observed resolution ($1\times$) and at $4\times$ zoom, for (a) implicit, (b) explicit, and (c) hybrid 4DGS. Spatial columns give PSNR$\uparrow$/SSIM$\uparrow$/LPIPS$\downarrow$ averaged over the scenes of a dataset, and tLP is measured at $4\times$ only.}
\label{table:supp_main_detail}
\vspace{-3mm}
\end{table*}

\subsection{Spatial LoD}
\label{sec:supp_main_spatial}
\cref{table:supp_spatial} extends the spatial LoD comparison of \cref{table:spatial} to all frames of SelfCap, VRU, and the custom dataset under \scen{4}{1}. Every method observes all frames at $s{:}1/4$ and is rendered at $4\times$ zoom of the held-out view. \ours{} obtains the best LPIPS on every dataset, and TTD lowers LPIPS over \ours{} w/o TTD on every dataset, most on the custom dataset (.392 to .356), whose zoomed views are dominated by high-frequency textures.
\begin{table}[t]
\centering
\scriptsize
\setlength{\tabcolsep}{2.5pt}
\resizebox{\columnwidth}{!}{
\begin{tabular}{ll ccc}
\toprule
 & Method & SelfCap (4) & VRU (2) & Custom (4) \\
\midrule
\multirow{4}{*}{(a)} & 4DGS~\cite{wu20244d} & 21.45/.817/.321 & 25.94/.867/.305 & 19.83/.628/.427 \\
 & MoDec-GS~\cite{kwak2025modec} & 21.11/.820/.339 & 23.82/.836/.332 & 19.93/.641/.404 \\
 & LocalDyGS~\cite{wu2025localdygs} & 21.54/.812/.315 & 26.43/.877/.257 & 20.04/.631/.402 \\
 & MoRel~\cite{kwak2026morel} & 22.34/.828/.319 & 24.81/.869/.289 & 20.16/.646/.405 \\
\midrule
\multirow{3}{*}{(b)} & STG~\cite{li2024spacetime} & 23.29/.834/.279 & 26.91/.877/.298 & 19.83/.634/.407 \\
 & Ex4DGS~\cite{lee2024ex4dgs} & 20.62/.794/.400 & 24.23/.816/.369 & 18.68/.543/.434 \\
 & FreeTimeGS~\cite{wang2025freetimegs} & 23.63/.839/.280 & 26.83/.890/.258 & 19.54/.616/.451 \\
\midrule
\multirow{2}{*}{(c)} & \ours{} w/o TTD & \second{23.69}/\best{.846}/\second{.249} & \best{29.36}/\best{.896}/\second{.251} & \second{20.59}/\best{.655}/\second{.392} \\
 & \ours{} (Ours) & \best{23.95}/\second{.845}/\best{.240} & \second{29.15}/\second{.893}/\best{.243} & \best{20.63}/\second{.653}/\best{.356} \\
\bottomrule
\end{tabular}}
\vspace{-2mm}
\caption{\textbf{Spatial LoD only} under \scen{4}{1}. Each cell gives PSNR$\uparrow$/SSIM$\uparrow$/LPIPS$\downarrow$ at $4\times$ zoom of the test view, averaged over the scenes of a dataset, for (a) implicit, (b) explicit, and (c) hybrid 4DGS. Every method observes all frames.}
\label{table:supp_spatial}
\vspace{-3mm}
\end{table}

\subsection{Temporal LoD}
\label{sec:supp_main_temporal}
\cref{table:supp_temporal} isolates the temporal axis under \scen{1}{4}. Every method observes every fourth frame of the training cameras and is evaluated without zoom, at the training resolution, on the remaining frames of the held-out view, which no method observes. It complements the NVIDIA results of \cref{table:temporal} with SelfCap, DyNeRF, and VRU. \ours{} obtains the best LPIPS on every dataset.
\begin{table}[t]
\centering
\scriptsize
\setlength{\tabcolsep}{2pt}
\resizebox{\columnwidth}{!}{
\begin{tabular}{ll ccc}
\toprule
 & Method & SelfCap (4) & DyNeRF (6) & VRU (2) \\
\midrule
\multirow{4}{*}{(a)} & 4DGS~\cite{wu20244d} & 24.52/.859/.185 & 29.07/.932/.094 & 24.52/.862/.167 \\
 & MoDec-GS~\cite{kwak2025modec} & 22.84/.872/.177 & 26.64/.917/.131 & 24.10/.866/.150 \\
 & LocalDyGS~\cite{wu2025localdygs} & 22.35/.862/.167 & 31.25/.945/.083 & 23.55/.861/.132 \\
 & MoRel~\cite{kwak2026morel} & 24.73/\second{.884}/.163 & 28.93/.942/.083 & 23.12/.873/.147 \\
\midrule
\multirow{2}{*}{(b)} & Ex4DGS~\cite{lee2024ex4dgs} & 22.24/.823/.260 & 31.42/.942/.092 & 24.22/.829/.215 \\
 & FreeTimeGS~\cite{wang2025freetimegs} & 25.07/.851/.214 & 32.00/\second{.952}/\second{.079} & 25.08/.856/.145 \\
\midrule
\multirow{2}{*}{(c)} & \ours{} w/o TTD & \best{25.33}/\best{.886}/\second{.135} & \best{32.38}/\best{.954}/\best{.071} & \second{25.74}/\second{.881}/\second{.090} \\
 & \ours{} (Ours) & \second{25.29}/\best{.886}/\best{.134} & \second{32.37}/\best{.954}/\best{.071} & \best{25.75}/\best{.882}/\best{.087} \\
\bottomrule
\end{tabular}}
\vspace{-2mm}
\caption{\textbf{Temporal LoD only} under \scen{1}{4}. Each cell gives PSNR$\uparrow$/SSIM$\uparrow$/LPIPS$\downarrow$ on the unobserved frames of the test view at the training resolution, averaged over the scenes of a dataset, for (a) implicit, (b) explicit, and (c) hybrid 4DGS.}
\label{table:supp_temporal}
\vspace{-3mm}
\end{table}

\subsubsection{\texorpdfstring{Memorization of Observed Timestamps}{Memorization of Observed Timestamps}}
\label{sec:supp_clipgstream}
\begin{figure}[t]
\centering
\setlength{\tabcolsep}{0.5pt}
\renewcommand{\arraystretch}{0.6}
\begin{tabular}{@{}cccc@{}}
\multicolumn{2}{c}{\footnotesize Observed ($t{=}20$)} & \multicolumn{2}{c}{\footnotesize Unobserved ($t{=}21$)} \\
\includegraphics[width=0.23\columnwidth]{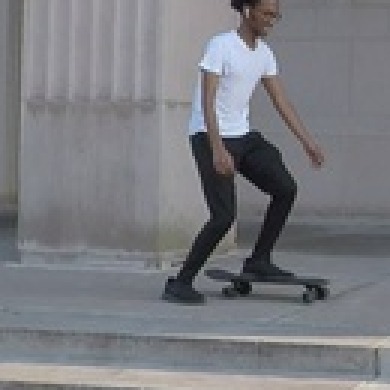} & \includegraphics[width=0.23\columnwidth]{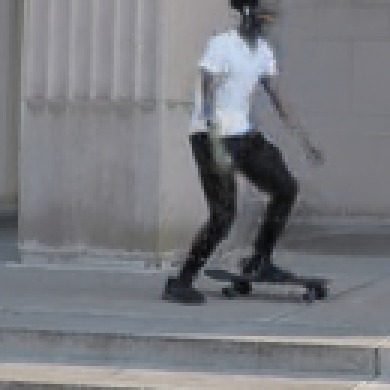} & \includegraphics[width=0.23\columnwidth]{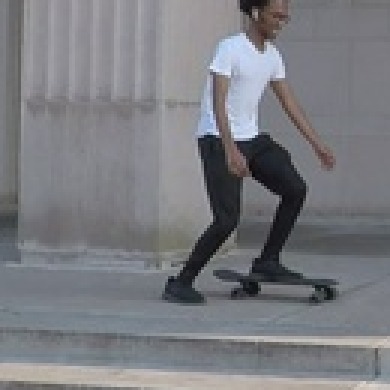} & \includegraphics[width=0.23\columnwidth]{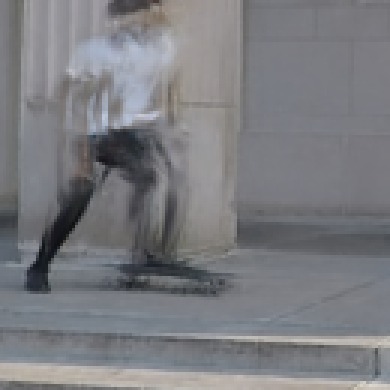} \\
\scriptsize GT & \scriptsize ClipGStream & \scriptsize GT & \scriptsize ClipGStream \\
\end{tabular}
\vspace{-2mm}
\caption{\textbf{Behavior of ClipGStream~\cite{liang2026clipgstream} at unobserved frames} under \scen{1}{2} on NVIDIA Skating. The test view at an observed frame and at the following unobserved frame, cropped around the skater.}
\label{fig:supp_clipgstream}
\end{figure}

A method can render the observed frames well and still fail between them if it memorizes the observed timestamps instead of modeling motion. ClipGStream~\cite{liang2026clipgstream} shows this behavior. It is trained on the observed frames under \scen{1}{2} with its official recipe. It renders the observed frames on par with the other methods, but at unobserved frames the moving actor collapses into a translucent blur of overlapping poses (\cref{fig:supp_clipgstream}). Over the eight NVIDIA scenes, its PSNR is 28.0 dB on the observed frames and 20.18 dB on the unobserved ones, as in \cref{table:temporal}. The same behavior appears with both its hash-grid and K-planes dynamic modules, which indicates that it memorizes the observed timestamps rather than interpolating between them.


\subsection{\texorpdfstring{Qualitative Results}{Qualitative Results}}
\label{sec:supp_qual}
\cref{fig:supp_qual} compares all eight methods using individual frames from the videos on our \href{https://cmlab-korea.github.io/STLoD-GS/\#demos}{project page}. Most of these zoomed and slowed views have no ground truth. \ours{} keeps static textures such as the foliage sharp, and it renders the face, the running dog, the ball, and the glove with clear detail where the baselines blur them or leave ghosted copies.

\subsection{\texorpdfstring{Generalization to Additional Datasets}{Generalization to Additional Datasets}}
\label{sec:supp_additional}
We further evaluate \ours{} on two datasets that are not used in the main paper, the multi-view Panoptic Sports dataset (H.~Joo et al., Panoptic Studio, ICCV 2015; J.~Luiten et al., Dynamic 3D Gaussians, 3DV 2024) and the monocular DyCheck dataset (H.~Gao et al., Monocular Dynamic View Synthesis: A Reality Check, NeurIPS 2022).

\subsubsection{\texorpdfstring{Panoptic Sports}{Panoptic Sports}}
\label{sec:supp_panoptic}
We use six sequences of the CMU Panoptic Sports dataset, Basketball, Boxes, Football, Juggle, Softball, and Tennis. Every method is trained on all 150 frames of 27 cameras at one third of the captured $1920{\times}1080$ resolution, that is, at $s{:}1/3$ ($640{\times}360$), and is evaluated on the four official test cameras. Without zoom, PSNR, SSIM, and LPIPS are measured on the last 60 frames. At $2\times$ and $4\times$ zoom, where no reference exists, we report MUSIQ~\cite{ke2021musiq} and NIQE~\cite{mittal2013making} as in \cref{table:beyond}. FreeTimeGS is trained to the same storage as \ours{}, and all methods use the same near plane. Since the cameras of this dataset lie on a dome around the actors, the initial points near the cameras are removed by a distance quantile instead of a fixed radius, which leaves the other datasets unchanged, and the number of dynamic Gaussians of \ours{} is halved.

As shown in \cref{table:supp_panoptic}, \ours{} obtains the best PSNR and LPIPS on every sequence and the best MUSIQ and NIQE at both zoom factors, while FreeTimeGS has a slightly higher SSIM. Spatial TTD raises MUSIQ from 49.13 to 50.71 at $2\times$ and from 31.38 to 34.64 at $4\times$, and adds 0.86\,MB to the stored model. Video comparisons for Softball and Basketball at $2\times$ zoom and $8\times$ slow motion are available on our \href{https://cmlab-korea.github.io/STLoD-GS/\#demos}{project page}.

\begin{table}[t]
\centering
\scriptsize
\setlength{\tabcolsep}{2pt}
\resizebox{\columnwidth}{!}{
\begin{tabular}{ll ccc cc cc c}
\toprule
 & & \multicolumn{3}{c}{$1\times$} & \multicolumn{2}{c}{$2\times$} & \multicolumn{2}{c}{$4\times$} & \\
 & & \multicolumn{3}{c}{\scen[\tfrac{1}{3}]{3}{1}} & \multicolumn{2}{c}{\scen[\tfrac{2}{3}]{3}{1}} & \multicolumn{2}{c}{\scen[\tfrac{4}{3}]{3}{1}} & \\
\cmidrule(lr){3-5}\cmidrule(lr){6-7}\cmidrule(lr){8-9}
 & Method & PSNR$\uparrow$ & SSIM$\uparrow$ & LPIPS$\downarrow$ & MUSIQ$\uparrow$ & NIQE$\downarrow$ & MUSIQ$\uparrow$ & NIQE$\downarrow$ & MB$\downarrow$ \\
\midrule
\multirow{4}{*}{(a)} & 4DGS~\cite{wu20244d} & 27.97 & .928 & .097 & 44.28 & 8.41 & 29.77 & 10.67 & 21.2 \\
 & MoDec-GS~\cite{kwak2025modec} & 27.33 & .928 & .098 & 41.08 & 8.71 & 28.41 & 10.65 & 25.8 \\
 & LocalDyGS~\cite{wu2025localdygs} & \second{29.15} & .925 & .097 & 48.11 & 7.60 & 30.65 & 9.31 & 54.5 \\
 & MoRel~\cite{kwak2026morel} & 28.59 & .935 & .091 & 41.23 & 8.66 & 27.86 & 10.90 & 20.0 \\
\midrule
\multirow{3}{*}{(b)} & STG~\cite{li2024spacetime} & 24.64 & .905 & .161 & 45.32 & 8.82 & 30.09 & 10.67 & 22.9 \\
 & Ex4DGS~\cite{lee2024ex4dgs} & 24.23 & .875 & .227 & 39.83 & 8.40 & \second{31.66} & 10.68 & 43.8 \\
 & FreeTimeGS~\cite{wang2025freetimegs} & 29.02 & \best{.940} & \second{.076} & 47.69 & 7.92 & 29.64 & 9.94 & 45.4 \\
\midrule
\multirow{2}{*}{(c)} & \ours{} w/o TTD & \best{30.15} & \second{.936} & \best{.066} & \second{49.13} & \second{7.03} & 31.38 & \second{9.14} & 44.5 \\
 & \ours{} (Ours) & \best{30.15} & \second{.936} & \best{.066} & \best{50.71} & \best{6.89} & \best{34.64} & \best{8.64} & 45.4 \\
\bottomrule
\end{tabular}}
\vspace{-2mm}
\caption{\textbf{Panoptic Sports}, trained at one third of the captured resolution on all frames, averaged over six sequences and four test cameras. $1\times$ is the test view at the training resolution, and $2\times$ and $4\times$ are zoomed views without a reference. FreeTimeGS is trained to the same storage as \ours{}. (a) implicit, (b) explicit, and (c) hybrid 4DGS.}
\label{table:supp_panoptic}
\vspace{-3mm}
\end{table}

\subsubsection{\texorpdfstring{DyCheck}{DyCheck}}
\label{sec:supp_dycheck}
To verify that \ours{} extends to monocular videos, we use the official train and test split of DyCheck, which trains on a single moving camera, and report the masked metrics mPSNR, mSSIM, and mLPIPS, computed within its co-visibility mask. As in \cref{table:main_st}, every method observes every second frame at $s{:}1/4$, and all frames of the held-out cameras are evaluated at $1\times$, $2\times$, and $4\times$. Since 3D correspondences are hard to find in a monocular video, we obtain the velocities for training $R$ from the LiDAR depth provided by the dataset.

As shown in \cref{table:supp_dycheck}, \ours{} works robustly on monocular videos and consistently outperforms the compared methods at every scale. A video comparison for Paper Windmill with zoom and $8\times$ slow motion is available on our \href{https://cmlab-korea.github.io/STLoD-GS/\#demos}{project page}.

\begin{table*}[t]
\centering
\scriptsize
\setlength{\tabcolsep}{2.5pt}
\resizebox{\textwidth}{!}{
\begin{tabular}{ll ccccc ccccc ccccc c}
\toprule
 & & \multicolumn{5}{c}{$1\times$, \scen[\tfrac{1}{4}]{4}{2}} & \multicolumn{5}{c}{$2\times$, \scen[\tfrac{1}{2}]{4}{2}} & \multicolumn{5}{c}{$4\times$, \scen{4}{2}} & \\
\cmidrule(lr){3-7}\cmidrule(lr){8-12}\cmidrule(lr){13-17}
 & Method & mPSNR$\uparrow$ & mSSIM$\uparrow$ & mLPIPS$\downarrow$ & tOF$\downarrow$ & tLP$\downarrow$ & mPSNR$\uparrow$ & mSSIM$\uparrow$ & mLPIPS$\downarrow$ & tOF$\downarrow$ & tLP$\downarrow$ & mPSNR$\uparrow$ & mSSIM$\uparrow$ & mLPIPS$\downarrow$ & tOF$\downarrow$ & tLP$\downarrow$ & MB$\downarrow$ \\
\midrule
\multirow{4}{*}{(a)} & 4DGS~\cite{wu20244d} & 15.88 & .438 & \second{.274} & .372 & \best{.0060} & 15.41 & .375 & .431 & .846 & .0080 & 15.11 & .384 & .598 & 1.821 & .0176 & 45.0 \\
 & MoDec-GS~\cite{kwak2025modec} & 16.19 & .477 & .322 & .354 & .0126 & 15.78 & \second{.414} & .510 & .771 & .0192 & 15.43 & .414 & .661 & 1.601 & .0389 & 9.5 \\
 & LocalDyGS~\cite{wu2025localdygs} & \second{16.70} & \second{.490} & .279 & .427 & .0527 & 16.19 & .410 & .426 & .841 & .0760 & 15.84 & .404 & .612 & 1.738 & .0798 & 102.3 \\
 & MoRel~\cite{kwak2026morel} & 16.60 & .439 & .340 & .358 & .0123 & 16.16 & .385 & .519 & .780 & .0172 & 15.79 & .397 & .675 & 1.620 & .0351 & 47.5 \\
\midrule
(b) & FreeTimeGS~\cite{wang2025freetimegs} & 13.68 & .362 & .385 & .328 & .0213 & 13.21 & .321 & .536 & .740 & .0290 & 13.05 & .344 & .682 & 1.571 & .0239 & 38.4 \\
\midrule
\multirow{2}{*}{(c)} & \ours{} w/o TTD & \best{17.70} & \best{.551} & \best{.235} & \second{.285} & \second{.0062} & \second{17.02} & \best{.459} & \best{.401} & \second{.628} & \best{.0068} & \second{16.62} & \best{.438} & \second{.580} & \second{1.337} & \second{.0158} & 26.3 \\
 & \ours{} (Ours) & \best{17.70} & \best{.551} & \best{.235} & \best{.279} & .0066 & \best{17.12} & \best{.459} & \second{.407} & \best{.610} & \second{.0070} & \best{16.67} & \second{.434} & \best{.563} & \best{1.313} & \best{.0156} & 27.1 \\
\bottomrule
\end{tabular}}
\vspace{-2mm}
\caption{\textbf{DyCheck}, monocular, trained at $s{:}1/4$ and $t{:}1/2$ on the moving camera and averaged over seven scenes and all frames of the held-out cameras. mPSNR, mSSIM, and mLPIPS are computed within the co-visibility mask. (a) implicit, (b) explicit, and (c) hybrid 4DGS.}
\label{table:supp_dycheck}
\end{table*}

\subsection{\texorpdfstring{LoD Control at Arbitrary Spatial and Temporal Scales}{LoD Control at Arbitrary Spatial and Temporal Scales}}
\label{sec:supp_arbitrary}
\newsavebox{\arbTierA}\newsavebox{\arbTierB}
\begin{table*}[t]
\centering
\setlength{\tabcolsep}{2pt}
\sbox{\arbTierA}{\scriptsize \begin{tabular}{ll ccccccc ccccccc ccccccc}
\toprule
 & & \multicolumn{14}{c}{Spatial only} & \multicolumn{7}{c}{Temporal only} \\
\cmidrule(lr){3-16}\cmidrule(lr){17-23}
 & & \multicolumn{7}{c}{\scen[0.64][\tfrac{1}{2}]{4}{2}} & \multicolumn{7}{c}{\scen[0.78][\tfrac{1}{2}]{4}{2}} & \multicolumn{7}{c}{\scen[\tfrac{1}{4}][\tfrac{2}{3}]{4}{2}} \\
\cmidrule(lr){3-9}\cmidrule(lr){10-16}\cmidrule(lr){17-23}
 & Method & PSNR$\uparrow$ & SSIM$\uparrow$ & LPIPS$\downarrow$ & MUSIQ$\uparrow$ & NIQE$\downarrow$ & tOF$\downarrow$ & tLP$\downarrow$ & PSNR$\uparrow$ & SSIM$\uparrow$ & LPIPS$\downarrow$ & MUSIQ$\uparrow$ & NIQE$\downarrow$ & tOF$\downarrow$ & tLP$\downarrow$ & PSNR$\uparrow$ & SSIM$\uparrow$ & LPIPS$\downarrow$ & MUSIQ$\uparrow$ & NIQE$\downarrow$ & tOF$\downarrow$ & tLP$\downarrow$ \\
\midrule
\multirow{4}{*}{(a)} & 4DGS~\cite{wu20244d} & 26.15 & .837 & .238 & 47.82 & 5.504 & 1.545 & .0219 & 26.04 & .831 & .254 & 40.30 & 6.050 & 2.178 & .0273 & 27.44 & .890 & .093 & 68.78 & 4.344 & .285 & .0088 \\
 & MoDec-GS~\cite{kwak2025modec} & 25.38 & .837 & .248 & 45.00 & 5.756 & 1.692 & .0258 & 25.28 & .831 & .263 & 37.41 & 6.288 & 2.376 & .0320 & 26.60 & .888 & .099 & 65.58 & 4.409 & .301 & .0108 \\
 & LocalDyGS~\cite{wu2025localdygs} & 26.50 & .845 & \second{.215} & 47.09 & 5.340 & 1.157 & .0152 & 26.38 & .838 & .232 & 38.75 & 5.879 & 1.647 & .0188 & 27.34 & .892 & \second{.076} & 68.68 & \best{4.005} & .397 & .0114 \\
 & MoRel~\cite{kwak2026morel} & 25.20 & .838 & .237 & 45.28 & 5.538 & 1.509 & .0279 & 25.11 & .832 & .252 & 37.30 & 6.094 & 2.053 & .0341 & 26.35 & .892 & .087 & 67.63 & 4.216 & .289 & .0115 \\
\midrule
\multirow{3}{*}{(b)} & STG~\cite{li2024spacetime} & 26.05 & .835 & .243 & 46.32 & 5.605 & 1.588 & .0192 & 25.94 & .829 & .260 & 39.19 & 6.154 & 2.184 & .0238 & 27.21 & .886 & .100 & 68.11 & 4.485 & .331 & .0089 \\
 & Ex4DGS$^\dagger$~\cite{lee2024ex4dgs} & 24.22 & .768 & .297 & \second{47.88} & \best{5.074} & 1.559 & .0166 & 23.92 & .752 & .343 & \best{45.12} & \best{5.284} & 2.245 & .0203 & 26.03 & .848 & .151 & 62.34 & 4.664 & .332 & .0082 \\
 & FreeTimeGS~\cite{wang2025freetimegs} & 26.81 & .845 & .236 & 46.62 & 5.876 & .996 & .0130 & 26.68 & .838 & .252 & 38.87 & 6.356 & \second{1.415} & .0157 & 28.14 & .900 & .082 & 70.00 & 4.345 & .219 & \best{.0055} \\
\midrule
\multirow{2}{*}{(c)} & \ours{} w/o TTD & \second{27.07} & \best{.853} & \second{.215} & 47.28 & 5.607 & \second{.935} & \best{.0124} & \second{26.93} & \best{.845} & \second{.231} & 38.32 & 6.149 & \best{1.341} & \best{.0150} & \second{28.59} & \second{.908} & \best{.060} & \best{70.35} & \second{4.192} & \second{.210} & \second{.0057} \\
 & \ours{} (Ours) & \best{27.17} & \second{.852} & \best{.206} & \best{48.94} & \second{5.293} & \best{.932} & \second{.0125} & \best{27.01} & \second{.843} & \best{.221} & \second{40.84} & \second{5.625} & \best{1.341} & \second{.0151} & \best{28.64} & \best{.909} & \best{.060} & \second{70.34} & \second{4.192} & \best{.195} & \second{.0057} \\
\bottomrule
\end{tabular}}
\sbox{\arbTierB}{\scriptsize \begin{tabular}{ll ccccccc ccccccc}
\toprule
 & & \multicolumn{14}{c}{Spatio-temporal} \\
\cmidrule(lr){3-16}
 & & \multicolumn{7}{c}{\scen[0.64][\tfrac{2}{3}]{4}{2}} & \multicolumn{7}{c}{\scen[0.78][\tfrac{2}{3}]{4}{2}} \\
\cmidrule(lr){3-9}\cmidrule(lr){10-16}
 & Method & PSNR$\uparrow$ & SSIM$\uparrow$ & LPIPS$\downarrow$ & MUSIQ$\uparrow$ & NIQE$\downarrow$ & tOF$\downarrow$ & tLP$\downarrow$ & PSNR$\uparrow$ & SSIM$\uparrow$ & LPIPS$\downarrow$ & MUSIQ$\uparrow$ & NIQE$\downarrow$ & tOF$\downarrow$ & tLP$\downarrow$ \\
\midrule
\multirow{4}{*}{(a)} & 4DGS~\cite{wu20244d} & 26.01 & .836 & .238 & 47.76 & 5.502 & 2.234 & .0230 & 25.90 & .830 & .254 & 40.22 & 6.049 & 3.131 & .0289 \\
 & MoDec-GS~\cite{kwak2025modec} & 25.33 & .837 & .248 & 44.97 & 5.755 & 2.419 & .0281 & 25.23 & .831 & .263 & 37.38 & 6.289 & 3.409 & .0347 \\
 & LocalDyGS~\cite{wu2025localdygs} & 25.92 & .837 & .224 & 45.95 & 5.318 & 3.239 & .0221 & 25.81 & .831 & .240 & 37.81 & 5.874 & 4.563 & .0241 \\
 & MoRel~\cite{kwak2026morel} & 25.12 & .838 & .237 & 45.21 & 5.537 & 2.194 & .0313 & 25.03 & .831 & .252 & 37.22 & 6.094 & 3.054 & .0378 \\
\midrule
\multirow{3}{*}{(b)} & STG~\cite{li2024spacetime} & 25.91 & .834 & .244 & 46.25 & 5.607 & 2.486 & .0223 & 25.80 & .828 & .260 & 39.10 & 6.155 & 3.461 & .0271 \\
 & Ex4DGS$^\dagger$~\cite{lee2024ex4dgs} & 24.16 & .766 & .299 & \second{47.84} & \best{5.081} & 2.575 & .0194 & 23.87 & .751 & .344 & \best{45.14} & \best{5.289} & 3.729 & .0237 \\
 & FreeTimeGS~\cite{wang2025freetimegs} & 26.63 & \second{.843} & .238 & 46.40 & 5.868 & 1.707 & \second{.0139} & 26.51 & .836 & .253 & 38.70 & 6.354 & 2.488 & .0168 \\
\midrule
\multirow{2}{*}{(c)} & \ours{} w/o TTD & \second{26.88} & \best{.850} & \second{.216} & 47.00 & 5.599 & \second{1.636} & \best{.0135} & \second{26.75} & \best{.842} & \second{.232} & 38.12 & 6.149 & \second{2.392} & \second{.0163} \\
 & \ours{} (Ours) & \best{27.03} & \best{.850} & \best{.207} & \best{48.58} & \second{5.285} & \best{1.569} & \best{.0135} & \best{26.87} & \second{.841} & \best{.222} & \second{40.58} & \second{5.624} & \best{2.294} & \best{.0162} \\
\bottomrule
\end{tabular}}
\resizebox{\textwidth}{!}{\usebox{\arbTierA}}

\vspace{2mm}

\resizebox{\dimexpr\numexpr\textwidth*\wd\arbTierB/\wd\arbTierA\relax sp\relax}{!}{\usebox{\arbTierB}}
\vspace{-2mm}
\caption{\textbf{LoD control at arbitrary scales}, averaged over all 24 scenes. The models of \cref{table:main_st} are rendered without retraining. MUSIQ and NIQE are computed on all output frames. $^\dagger$Many Gaussians of Ex4DGS converge poorly into needle-like shapes, which gives the worst full-reference scores. Their high-frequency artifacts, however, raise its no-reference scores. (a) implicit, (b) explicit, and (c) hybrid 4DGS.}
\label{table:supp_arbitrary}
\vspace{-3mm}
\end{table*}

The evaluations in the main paper render at power-of-two multiples of the observed resolution and frame rate, but the LoD control of \ours{} is not tied to these scales. Spatial TTD does not choose one level for the whole view from a fixed zoom factor. Each static Gaussian computes its own magnification $m_{\mathcal G}$ from the ratio of its projection scale in the current view to that at the training resolution (Eq.~\eqref{eq:magnification}), and decides independently whether it is split and how strongly its children are blended (\cref{sec:supp_blend}). The rendering therefore changes smoothly with the magnification, without jumps at powers of two. Temporal TTD likewise relocates the Gaussians to any time between two observed frames, since the transport and the hand-over weight are continuous in time (\cref{sec:supp_temporal_lod}).

To verify this, we render the models of \cref{table:main_st}, trained at $s{:}\tfrac{1}{4}$ and $t{:}\tfrac{1}{2}$, without retraining at the spatial scales \scen[0.64][\tfrac{1}{2}]{4}{2} and \scen[0.78][\tfrac{1}{2}]{4}{2}, at the temporal scale \scen[\tfrac{1}{4}][\tfrac{2}{3}]{4}{2}, and at both combined, i.e., \scen[0.64][\tfrac{2}{3}]{4}{2} and \scen[0.78][\tfrac{2}{3}]{4}{2}. Since no frame is captured at these resolutions, we report full-reference metrics against the captured test view downsampled to the rendered resolution by area averaging (OpenCV INTER\_AREA), together with no-reference metrics. At $t{:}\tfrac{2}{3}$, half of the reference frames are unobserved. As shown in \cref{table:supp_arbitrary}, \ours{} obtains the best PSNR and LPIPS at every scale, so its advantage at the powers of two carries over to arbitrary scales. Ex4DGS sometimes obtains favorable MUSIQ and NIQE scores despite the worst PSNR, SSIM, and LPIPS. These metrics judge the perceptual quality of a single image without a reference, so they also reward high-frequency content that does not match the scene, and they should be read together with the full-reference metrics. Spatial TTD lowers LPIPS at both $s{:}0.64$ and $s{:}0.78$, and the gains of the two modules add up when both scales change together.

\section{Further Ablation Studies}
\label{sec:supp_ablation}
\subsection{Recursive Application of the Child Generator}
\label{sec:supp_recursive}
The child generator $G$ decides whether to split each parent with a learned probability, and each level is activated by the magnification of the view. Applying the same $G$ recursively beyond level 2, without retraining, gives renderings identical to those with two levels under \scen{4}{2} ($4\times$ zoom) evaluated in this paper, since no further level is activated at this magnification.

\begin{table}[t]
\centering
\scriptsize
\setlength{\tabcolsep}{2pt}
\resizebox{\columnwidth}{!}{
\begin{tabular}{l ccc ccc c}
\toprule
 & \multicolumn{3}{c}{SelfCap (4)} & \multicolumn{3}{c}{NVIDIA (4)} & \\
\cmidrule(lr){2-4}\cmidrule(lr){5-7}
Variant & PSNR$\uparrow$ & SSIM$\uparrow$ & LPIPS$\downarrow$ & PSNR$\uparrow$ & SSIM$\uparrow$ & LPIPS$\downarrow$ & MB$\downarrow$ \\
\midrule
w/o TTD & 23.79 & \best{.819} & .357 & 23.24 & .714 & .452 & 52.0 \\
Level 2 (Ours) & \best{23.99} & .816 & .331 & \best{23.31} & \best{.715} & .452 & 52.9 \\
Level 2 $\to$ 3, recursive & 23.95 & .815 & .326 & \best{23.31} & \best{.715} & .452 & 52.9 \\
Level 3, trained & 23.85 & .803 & \best{.314} & 23.25 & .712 & \best{.446} & 53.8 \\
\bottomrule
\end{tabular}}
\vspace{-2mm}
\caption{\textbf{Deeper spatial hierarchy} under \scen{8}{2}. The test view at $s{:}1$ ($8\times$ zoom) is compared with the captured ground truth over all frames and averaged over the scenes of each dataset. MB is the mean storage over both datasets.}
\label{table:supp_recursive}
\vspace{-3mm}
\end{table}

To test a deeper hierarchy, we lower the training resolution by one octave and train on SelfCap and NVIDIA under \scen{8}{2}, so that rendering at $s{:}1$, an $8\times$ zoom over the training resolution, activates level 3. All variants of a scene share the same base and temporal module and differ only in the generator. We compare our model with a maximum level of two, the same generator applied recursively up to level 3, and a generator trained from the start up to level 3 with its own head and split probability for each level. \cref{table:supp_recursive} shows that the recursive application creates level-3 children but leaves the quality nearly unchanged. Training level 3 from the start lowers LPIPS further, most on SelfCap, at the cost of a slightly lower PSNR and SSIM and about 0.9\,MB of extra storage. A third level is thus not harmful and can improve the perceptual quality at large zoom factors. We use two levels, since they already render stably at every magnification evaluated in this paper with fewer Gaussians, and a third level remains a design option for applications that zoom far beyond the supervised range.

\subsection{Spatial LoD}
\label{sec:supp_ablation_spatial}
In \cref{table:supp_spatial}, \ours{} w/o TTD and \ours{} differ only by spatial TTD, since every frame is observed. Spatial TTD consistently lowers LPIPS while keeping PSNR and SSIM nearly unchanged, and the gain is the largest on the custom dataset, whose zoomed views are dominated by high-frequency textures.

\subsection{Temporal LoD}
\label{sec:supp_ablation_temporal}
In \cref{table:supp_temporal}, \ours{} w/o TTD and \ours{} differ only by temporal TTD, since the views are not zoomed. On SelfCap, DyNeRF, and VRU, temporal TTD leaves the results nearly unchanged, since few Gaussians are selected and their displacements are small. Its effect is clear on NVIDIA, where the Gaussians move more between the observed frames, and it improves both PSNR and tOF (\cref{table:temporal}).


\subsection{Beyond the Observed Resolution}
\label{sec:supp_beyond}
In this experiment, every method is trained at the observed resolution on a 60-frame window of six scenes, Broom and Cart (custom), Corgi and Dance (SelfCap), and GZ and DG (VRU), and the held-out camera is rendered on the same frames at \scen[2]{1}{1} and \scen[4]{1}{1}. The observed resolution is half the captured resolution on the custom and SelfCap scenes and the captured resolution on VRU, so the $4\times$ zoom renders beyond the captured resolution. The bicubic reference upsamples the frame of the held-out camera at the training resolution by bicubic interpolation.

In addition to MUSIQ and NIQE, we evaluate the zoomed views of \cref{table:beyond} with CLIP-IQA~\cite{wang2023clipiqa}, and \ours{} again scores higher than FreeTimeGS and MoRel at both zoom factors.

\begin{figure*}[t]
\centering
\setlength{\tabcolsep}{0.5pt}
\renewcommand{\arraystretch}{0.4}
\begin{tabular}{ccccc}
\includegraphics[width=0.192\textwidth]{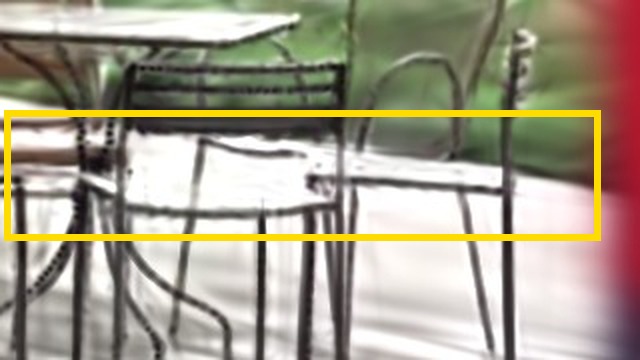} & \includegraphics[width=0.192\textwidth]{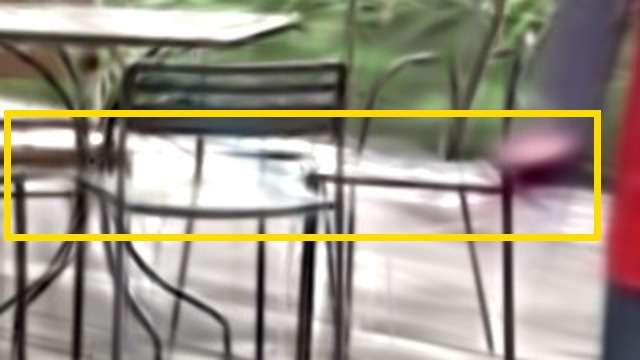} & \includegraphics[width=0.192\textwidth]{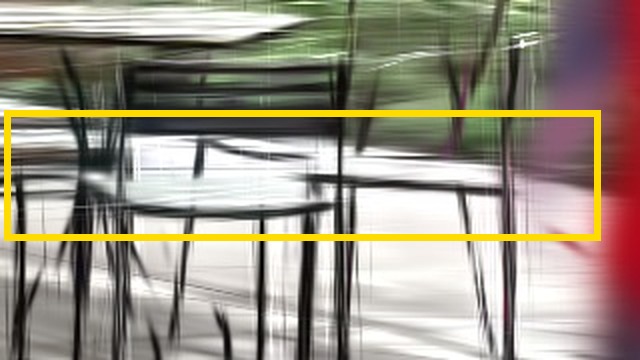} & \includegraphics[width=0.192\textwidth]{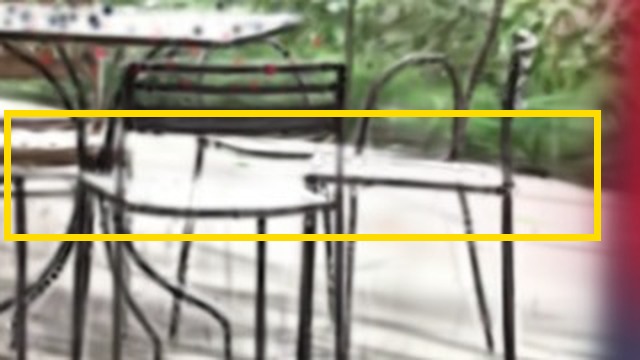} & \includegraphics[width=0.192\textwidth]{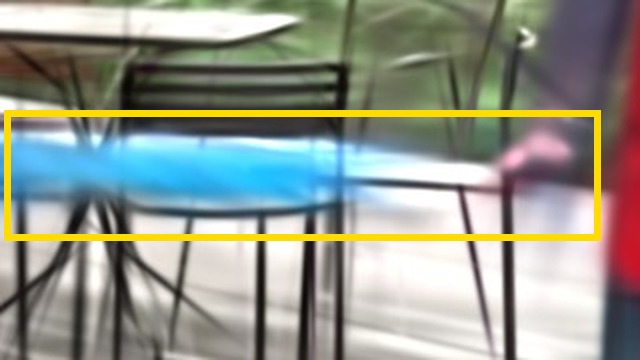} \\
{\scriptsize 4DGS} & {\scriptsize STG} & {\scriptsize Ex4DGS} & {\scriptsize MoDec-GS} & {\scriptsize FreeTimeGS} \\[3pt]
\includegraphics[width=0.192\textwidth]{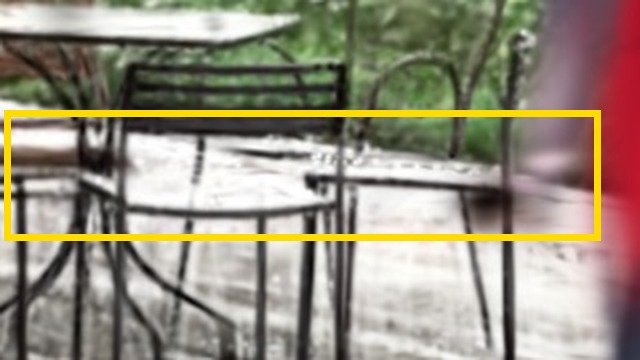} & \includegraphics[width=0.192\textwidth]{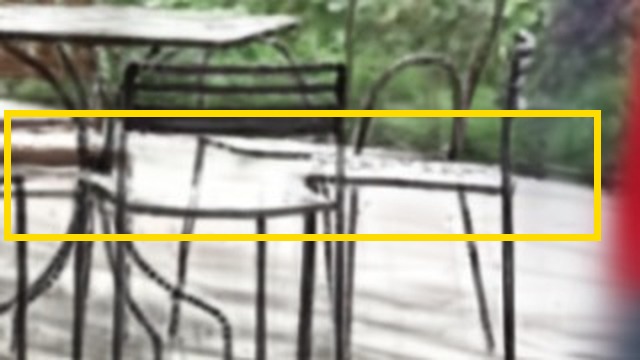} & \includegraphics[width=0.192\textwidth]{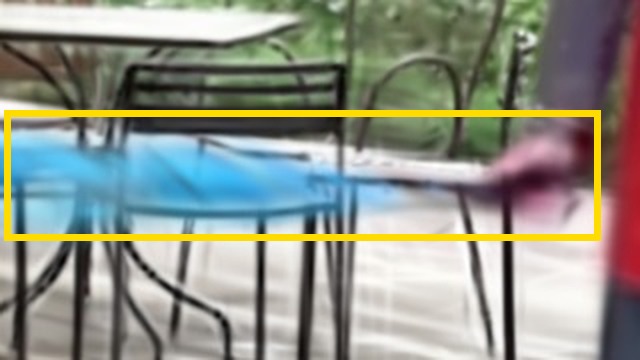} & \includegraphics[width=0.192\textwidth]{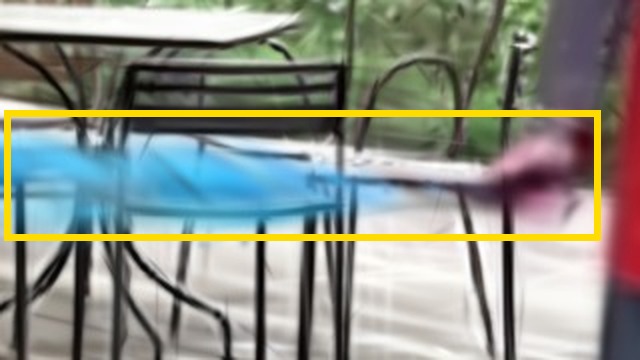} & \includegraphics[width=0.192\textwidth]{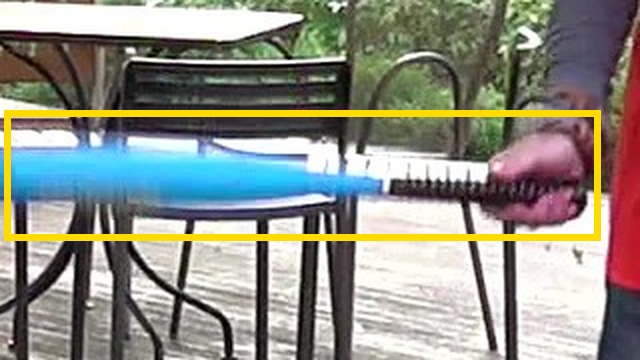} \\
{\scriptsize LocalDyGS} & {\scriptsize MoRel} & {\scriptsize Ours w/o TTD} & {\scriptsize Ours} & {\scriptsize GT} \\
\end{tabular}
\vspace{-2mm}
\caption{\textbf{Limitation on fully dynamic objects.} Baseball (Custom) under \scen{4}{2}, $4\times$ zoom of the test view at an unobserved frame. Static regions are refined by spatial TTD, but the moving bat (yellow box) is represented by explicit Gaussians only and stays blurry.}
\label{fig:supp_limit_bat}
\end{figure*}

\section{Observations on Temporal Metrics}
\label{sec:supp_temporal_metrics}
To measure temporal LoD control, we adopt tOF and tLP~\cite{chu2020learning}, which TecoGAN introduced for video super-resolution. tOF compares the optical flow between consecutive rendered frames with that of the ground truth, and tLP compares the LPIPS between consecutive frames with that of the ground truth. In 4D reconstruction, we observe two cases in which either metric alone misjudges temporal quality, so we read both together with the spatial metrics.

\subsection{tOF under Large Textured Motion}
\label{sec:supp_tof_nvidia}
\cref{table:supp_tof_balloon} compares MoRel~\cite{kwak2026morel} and \ours{} on Balloon1 (NVIDIA) under \scen{4}{2}. \ours{} is clearly better in PSNR, LPIPS, and tLP, whereas MoRel obtains a much lower tOF. \cref{fig:supp_tof_balloon} shows why. When the striped balloon moves fast, MoRel renders it blurred, and the blurred texture yields a smooth optical flow that is close to the ground truth flow. \ours{} keeps the stripes sharp, so even small position errors of the sharp edges between consecutive frames change the estimated flow and raise tOF. Rendering a highly textured object blurry can therefore lower tOF, and we report tLP rather than tOF in \cref{table:main_st}.
\begin{table}[h]
\centering
\scriptsize
\setlength{\tabcolsep}{4pt}
\begin{tabular}{l cc cc}
\toprule
 & \multicolumn{2}{c}{Spatial} & \multicolumn{2}{c}{Temporal} \\
\cmidrule(lr){2-3}\cmidrule(lr){4-5}
Method & PSNR$\uparrow$ & LPIPS$\downarrow$ & tOF$\downarrow$ & tLP$\downarrow$ \\
\midrule
MoRel~\cite{kwak2026morel} & 25.10 & .435 & \best{10.31} & .111 \\
\ours{} (Ours) & \best{25.87} & \best{.317} & 16.73 & \best{.039} \\
\bottomrule
\end{tabular}
\vspace{-2mm}
\caption{\textbf{Balloon1 (NVIDIA)} under \scen{4}{2}, over the whole test sequence at $4\times$ zoom.}
\label{table:supp_tof_balloon}
\vspace{-3mm}
\end{table}

\begin{figure}[h]
\centering
\setlength{\tabcolsep}{0.5pt}
\renewcommand{\arraystretch}{0.6}
\begin{tabular}{@{}c@{\hspace{2pt}}ccc@{}}
 & \footnotesize GT & \footnotesize MoRel & \footnotesize Ours \\
\rotatebox{90}{\scriptsize\,\,$t{=}146$} & \includegraphics[width=0.31\columnwidth]{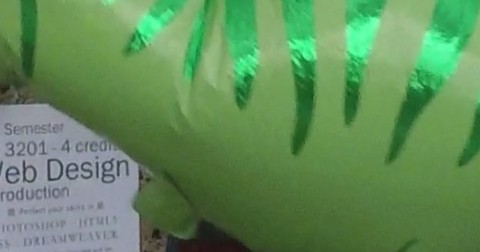} & \includegraphics[width=0.31\columnwidth]{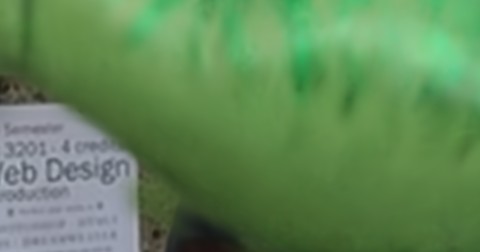} & \includegraphics[width=0.31\columnwidth]{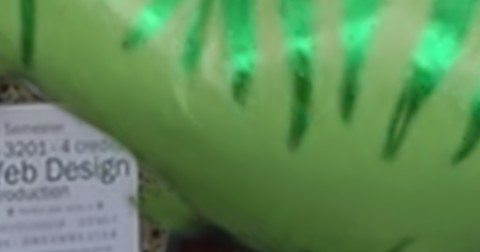} \\
\rotatebox{90}{\scriptsize\,\,$t{=}147$} & \includegraphics[width=0.31\columnwidth]{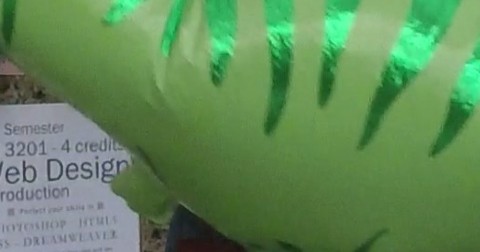} & \includegraphics[width=0.31\columnwidth]{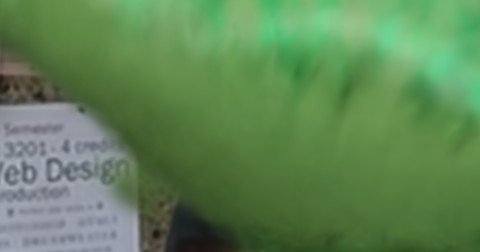} & \includegraphics[width=0.31\columnwidth]{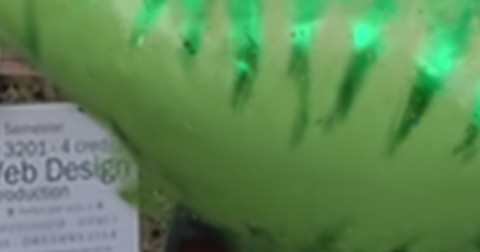} \\
\end{tabular}
\vspace{-2mm}
\caption{\textbf{Balloon1 (NVIDIA)} under \scen{4}{2} at two consecutive frames of the test view. MoRel~\cite{kwak2026morel} blurs the fast-moving striped balloon, which lowers its tOF, while \ours{} keeps the stripes sharp.}
\label{fig:supp_tof_balloon}
\end{figure}

\subsection{tLP under Noisy Ground Truth}
\label{sec:supp_tlp_dynerf}
\begin{figure}[h]
\centering
\setlength{\tabcolsep}{0.5pt}
\renewcommand{\arraystretch}{0.4}
\begin{tabular}{cccc}
{\scriptsize GT} & {\scriptsize LocalDyGS} & {\scriptsize Ex4DGS} & {\scriptsize Ours} \\
\includegraphics[width=0.235\columnwidth]{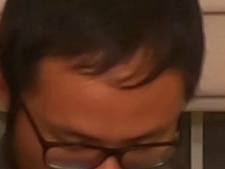} & \includegraphics[width=0.235\columnwidth]{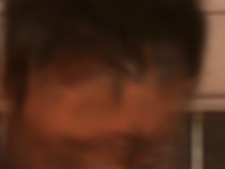} & \includegraphics[width=0.235\columnwidth]{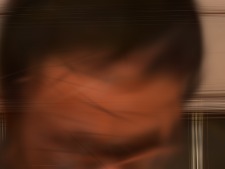} & \includegraphics[width=0.235\columnwidth]{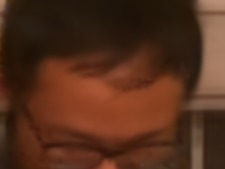} \\
{\tiny PSNR/tLP} & {\tiny 23.81/.0361} & {\tiny 27.64/.0225} & {\tiny 30.35/.0412} \\[2pt]
\includegraphics[width=0.235\columnwidth]{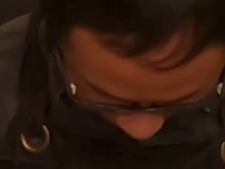} & \includegraphics[width=0.235\columnwidth]{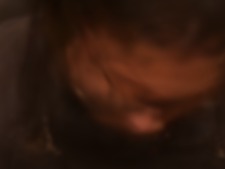} & \includegraphics[width=0.235\columnwidth]{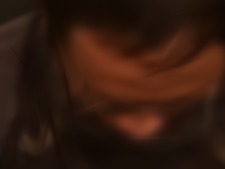} & \includegraphics[width=0.235\columnwidth]{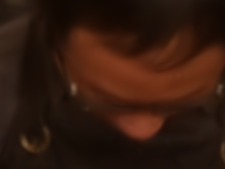} \\
{\tiny PSNR/tLP} & {\tiny 27.50/.0952} & {\tiny 31.59/.0258} & {\tiny 34.41/.0295} \\[2pt]
\includegraphics[width=0.235\columnwidth]{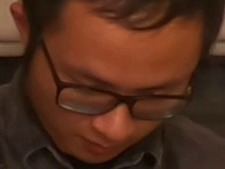} & \includegraphics[width=0.235\columnwidth]{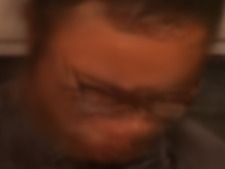} & \includegraphics[width=0.235\columnwidth]{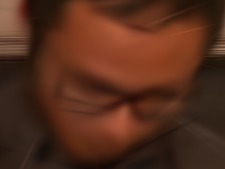} & \includegraphics[width=0.235\columnwidth]{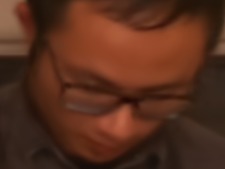} \\
{\tiny PSNR/tLP} & {\tiny 26.09/.0552} & {\tiny 28.38/.0325} & {\tiny 28.50/.0378} \\[2pt]
\end{tabular}
\vspace{-2mm}
\caption{\textbf{LocalDyGS and Ex4DGS on DyNeRF} under \scen{4}{2}. $4\times$ zoom crops of the test view at unobserved frames of Cut Roasted Beef (frames 257 and 95) and Cook Spinach (frame 187), with the PSNR and tLP of each crop. LocalDyGS and Ex4DGS blur the face and glasses, yet often obtain a lower tLP than ours.}
\label{fig:supp_tlp_dynerf}
\end{figure}

LocalDyGS~\cite{wu2025localdygs} and Ex4DGS~\cite{lee2024ex4dgs} obtain the two lowest DyNeRF tLP in \cref{table:main_st}, although their LPIPS is worse than ours. tLP~\cite{chu2020learning} compares only the amount of LPIPS change between consecutive frames with that of the ground truth, not where the change occurs. The DyNeRF ground truth carries capture noise, so it changes from frame to frame even on static pixels, whereas stable reconstructions such as FreeTimeGS and ours change much less. LocalDyGS and Ex4DGS flicker on faces and hands, and the amount of this flicker happens to match that of the noise. \cref{fig:supp_tlp_dynerf} shows that their renders are nevertheless clearly blurrier on the face and glasses, although they often obtain a lower tLP than ours. On the other datasets, this coincidence does not occur and their tLP is not competitive. We therefore read tLP together with the spatial metrics.

\section{Limitations}
\label{sec:supp_limitations}
\noindent For computational efficiency and independent control over spatial and temporal magnification, \ours{} performs spatial and temporal refinement separately. Spatial densification generates child Gaussians only from static anchors. When a user zooms in on a moving object, the renderer uses its explicit 4D Gaussians, which limits the spatial detail it can resolve at high magnification.

\cref{fig:supp_limit_bat} shows this case on Baseball (Custom) under \scen{4}{2}, at a frame unobserved in training. The swinging bat is a fully dynamic object represented only by explicit 4D Gaussians, so spatial TTD never refines it. At $4\times$ zoom, most baselines lose the bat or blur it heavily. \ours{} renders the static chairs behind the bat sharply, but it cannot recover the grip texture of the moving bat, which remains as blurry as in FreeTimeGS. Since spatial TTD does not act on the bat, \ours{} renders it no sharper than \ours{} w/o TTD. Extending test-time densification to dynamic Gaussians, for example by splitting explicit Gaussians along their motion, is left for future work.

\end{document}